\documentclass[acmsmall,natbib=false,nonacm]{acmart}

\AtBeginDocument{%
  }

\usepackage{wasysym}
\usepackage{tikz}
\usepackage{rotating} 
\usepackage{adjustbox}
\usepackage{booktabs}
\usepackage{tabularx}
\usepackage{anyfontsize}
\usepackage{subcaption}
\usepackage{bbm}
\usetikzlibrary{positioning,calc}
\usepackage{makecell}
\usepackage{multirow}
\usepackage{pdflscape}
\usepackage{ragged2e}
\usepackage{array}
\usepackage[normalem]{ulem}
\usepackage[dvipsnames]{xcolor}
\usepackage{ragged2e}
\usepackage[most]{tcolorbox}
\usepackage{array}
\usepackage{tikz}
\usepackage{xcolor}
\usepackage{placeins}

\DeclareRobustCommand{\coveragecircle}[1]{%
\begin{tikzpicture}[baseline=-0.45ex, scale=0.13]
    \pgfmathsetmacro{\endangle}{90-3.6*(#1)}

    \ifdim#1pt=100pt
        \fill[black] (0,0) circle (1);
    \else
        \ifdim#1pt>0pt
            \fill[black]
            (0,0) -- (90:1)
            arc[start angle=90,
                end angle=\endangle,
                radius=1]
            -- cycle;
        \fi
    \fi

    \draw[line width=0.5pt] (0,0) circle (1);
\end{tikzpicture}%
}

\newcolumntype{L}[1]{>{\raggedright\arraybackslash}p{#1}}
\newcolumntype{C}[1]{>{\centering\arraybackslash}p{#1}}

\newtcolorbox{discussionbox}{
  colback=gray!10,
  colframe=gray!50,
  boxrule=0.5pt,
  arc=2pt,
  left=4pt,
  right=4pt,
  top=4pt,
  bottom=4pt,
  breakable
}

\newtcolorbox{frameworknote}{
    colback=blue!4,
    colframe=blue!35!black,
    boxrule=0.5pt,
    arc=1mm,
    left=1.5mm,
    right=1.5mm,
    top=1mm,
    bottom=1mm,
    before skip=4pt,
    after skip=4pt
}

\newcolumntype{L}[1]{>{\RaggedRight\arraybackslash}p{#1}}

\setcopyright{none}
\copyrightyear{2026}
\acmYear{2026}

\RequirePackage[
  datamodel=acmdatamodel,
  style=acmnumeric,
  ]{biblatex}

\begin{document}

\title{Certified Robustness for Deep Reinforcement Learning: A Survey}

\author{Zhongrui Zhao}
\authornote{Equal contribution.}
\orcid{0009-0006-4192-2986}
\affiliation{
  \institution{James Cook University}
  \city{Townsville}
  \country{Australia}
}
\affiliation{
  \institution{Western Sydney University}
  \city{Sydney}
  \country{Australia}
}
\email{zhongrui.zhao@my.jcu.edu.au}

\author{Yanan Cai}
\authornotemark[1]
\orcid{0009-0001-7063-5170}
\affiliation{
  \institution{James Cook University}
  \city{Townsville}
  \country{Australia}
}
\affiliation{
  \institution{Western Sydney University}
  \city{Sydney}
  \country{Australia}
}
\email{yanan.cai@my.jcu.edu.au}

\author{Zhigang Lu}
\authornote{Corresponding author. This paper was partially done when Zhigang was a lecturer at James Cook University, Australia.}
\orcid{0000-0001-5102-6217}
\affiliation{
  \institution{Western Sydney University}
  \city{Sydney}
  \country{Australia}
}
\email{z.lu@westernsydney.edu.au}

\author{Ickjai Lee}
\orcid{0000-0002-6886-6201}
\affiliation{
  \institution{James Cook University}
  \city{Cairns}
  \country{Australia}
}
\email{ickjai.lee@jcu.edu.au}

\author{Longkun Guo}
\orcid{0000-0003-2891-4253}
\affiliation{
  \institution{Fuzhou University}
  \city{Fuzhou}
  \country{China}
}
\email{longkun.guo@gmail.com}

\author{Shuchao Pang}
\orcid{0000-0002-5668-833X}
\affiliation{
  \institution{Nanjing University of Science and Technology}
  \city{Nanjing}
  \country{China}
}
\email{pangshuchao@njust.edu.cn}

\author{Minhui Xue}
\orcid{0000-0002-9172-4252}
\affiliation{
  \institution{CSIRO}
  \city{Adelaide}
  \country{Australia}
}
\affiliation{
  \institution{Responsible AI Research (RAIR) Centre, Adelaide University}
  \city{Adelaide}
  \country{Australia}
}
\email{jason.xue@data61.csiro.au}

\author{Quan Z. Sheng}
\orcid{0000-0002-3326-4147}
\affiliation{
  \institution{Beijing Normal-Hong Kong Baptist University}
  \city{Zhuhai}
  \country{China}
}
\email{michaelsheng@bnbu.edu.cn}


\renewcommand{\shortauthors}{Zhao et al.}

\begin{abstract}
Deep Reinforcement Learning (DRL) plays a crucial role in Artificial Intelligence (AI) and has made remarkable advances in solving sequential decision-making problems. Robustness is essential for DRL agents in defending against environmental or adversarial noise that causes misleading signals. Certified robustness represents a more powerful method, as it offers a theoretical guarantee that ensures reliability across all possible perturbations within a predefined bound, 
while empirical methods provide evidence only for evaluated attack instances and do not guarantee robustness against all admissible perturbations.
Existing surveys on robust DRL either treat certification only in passing or conflate it with empirical robustness, leaving the field without a dedicated taxonomy or analysis. This motivates us to conduct a comprehensive survey that focuses exclusively on certified robustness in DRL. 
Particularly, we propose the first systematic taxonomy of certified robustness strategies in DRL, organizing methods by their certification mechanisms and analyzing their characteristics, strengths, limitations, and applicability; establish the first systematic taxonomy of certification criteria, organizing them by strictness and targets and analyzing their characteristics, limitations, and trade-offs to guide selection; and identify five major challenges and outline five corresponding future research directions.
\end{abstract}

\ccsdesc[500]{General and reference~Surveys and overviews}
\ccsdesc[500]{Computing methodologies~Reinforcement learning}
\ccsdesc[500]{Theory of computation~Reinforcement learning}
\keywords{Certified robustness; Deep reinforcement learning; Robust methodologies}


\maketitle

\section{Introduction}
In the area of Artificial Intelligence (AI), Deep Reinforcement Learning (DRL) has emerged as a rapidly advancing technique for solving sequential decision-making problems~\cite{landers2023deep}. Nowadays, DRL has been successfully applied to many fields, including stock trading~\cite{hambly2023recent,fan2025automatic}, recommender systems~\cite{chen2023deep,li2025graphdrl}, autonomous driving~\cite{chen2022interpretable,shi2024deepad}, cybersecurity~\cite{nguyen2023deep,hossain2025deep}, and manufacturing control~\cite{nian2020review,li2023deep}.
Generally, DRL represents an innovative integration of Reinforcement Learning (RL) and Deep Neural Networks (DNNs), which are more effective in handling both discrete and continuous environments
than classic RL models~\cite{mnih2013playing}.

Thanks to its decision-making capability, DRL is utilized to drive an agent, acting as an autonomous entity that acquires optimal policies by interacting with its environment~\cite{chen2022interpretable,nian2020review}. Standard DRL agents typically operate in a Markov Decision Process (MDP), defined by a state space $\mathcal{S}$, an action space $\mathcal{A}$, a transition function $P$, and a reward function $R$~\cite{van2016deep}. Given a state at time step $t$, the agent uses a policy $\pi_\theta(a_t \mid s_t)$ parameterized by a DNN 
to select an action, and the environment then produces the next state $s_{t+1}$ and reward $r_t$ according to $P$ and $R$~\cite{van2016deep}. Repeating this interaction over a time horizon yields a trajectory $\tau=(z_0,\ldots,z_{H-1})$, where $z_t=(s_t,a_t,r_t,s_{t+1})$, which serves as the basic training signal for updating $\theta$~\cite{van2016deep}. In multi-agent settings, each agent receives its own state and exchanges messages with others, and these messages also influence action selection and the resulting trajectories~\cite{sun2023certifiably}.

\begin{figure}[ht]
    \centering
    \Description{Noise drives DRL-powered agents in real-world applications to take incorrect actions.} \includegraphics[width=1\textwidth]{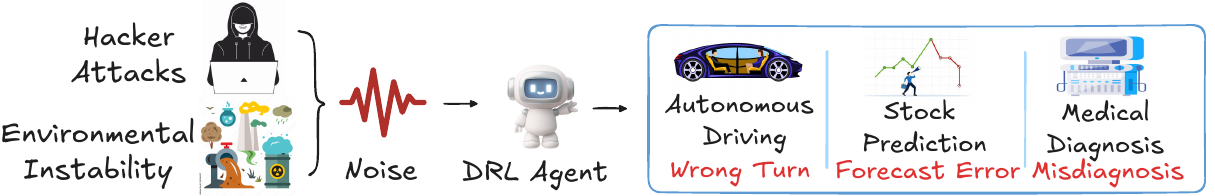}
      \caption{Noise drives DRL-powered agents in real-world applications to take incorrect actions.}
    \label{fig:high-level}
\end{figure}

However, as DRL agents have been deployed in real-world systems~\cite{chen2023deep, kiran2022deep}, recent studies have shown that DRL is vulnerable to environmental and adversarial noise~\cite{xu2022trustworthy}. 
Fig.~\ref{fig:high-level} illustrates, at a high level, how such perturbations can cause DRL agents to make incorrect decisions and suffer severe performance degradation. 
In this survey, we group noise according to which component of the DRL pipeline it affects: state perturbations, message perturbations, state-action pair perturbations, reward perturbations, and trajectory perturbations.
State perturbations affect the agent's observations, for example, when an autonomous vehicle relies on sensors to perceive its surroundings but an attacker manipulates the perceived traffic light from red to green, which can easily lead to a collision~\cite{lutjens2020certified, zhang2020robust}. Message perturbations arise in multi-agent systems, where the messages exchanged among agents may be corrupted, delayed, or lost, causing them to coordinate on suboptimal or unsafe behaviors~\cite{sun2023certifiably}. Perturbations of state-action pairs, rewards, or entire trajectories typically occur in logged or replay data and can severely degrade the learned policy~\cite{banihashem2023defense, bharti2022provable, wu2022copa}. For instance, changing the recorded gender information of patients in a medical database may cause a 
DRL-based diagnosis system trained on these data to make incorrect treatment decisions. We will return to these noise types in more detail in Sec.~\ref{sec:noise}.

To defend against such noise, it is natural to improve the robustness of DRL agents~\cite{moos2022robust,zhang2020robust}.
Here, robustness refers to the ability of a learning model or agent to maintain its performance and stability when subjected to various perturbations. Broadly speaking, robustness methods fall into two categories: \emph{empirical robustness}, whose effectiveness is validated through experimental simulation~\cite{liu2023robustness, DBLP:conf/atal/PattanaikTLBC18, wang2022policy}, and \emph{certified robustness}, which  
assesses performance via theoretical guarantees~\cite{cohen2019certified, lutjens2020certified, mu2023certified}.
Under the empirical robustness paradigm, designing effective defenses requires substantial effort, as new forms of noise continuously give rise to new empirical defenses, which in turn trigger even stronger adaptive attacks and fuel an endless race between attacks and defenses~\cite{gleave2020adversarial, hussenot2020copycat}. 
To break out of this cycle, a more principled and potentially more effective method is to establish robustness guarantees at the theoretical level against attacks that are modeled formally by specifying the attackers' capabilities~\cite{zhang2020robust}.

\begin{figure}[!tb]
    \centering
    \Description{An example of certified robustness in DRL: the pink part illustrates action certification, while the blue part illustrates cumulative reward certification.}
    \includegraphics[width=1\textwidth]{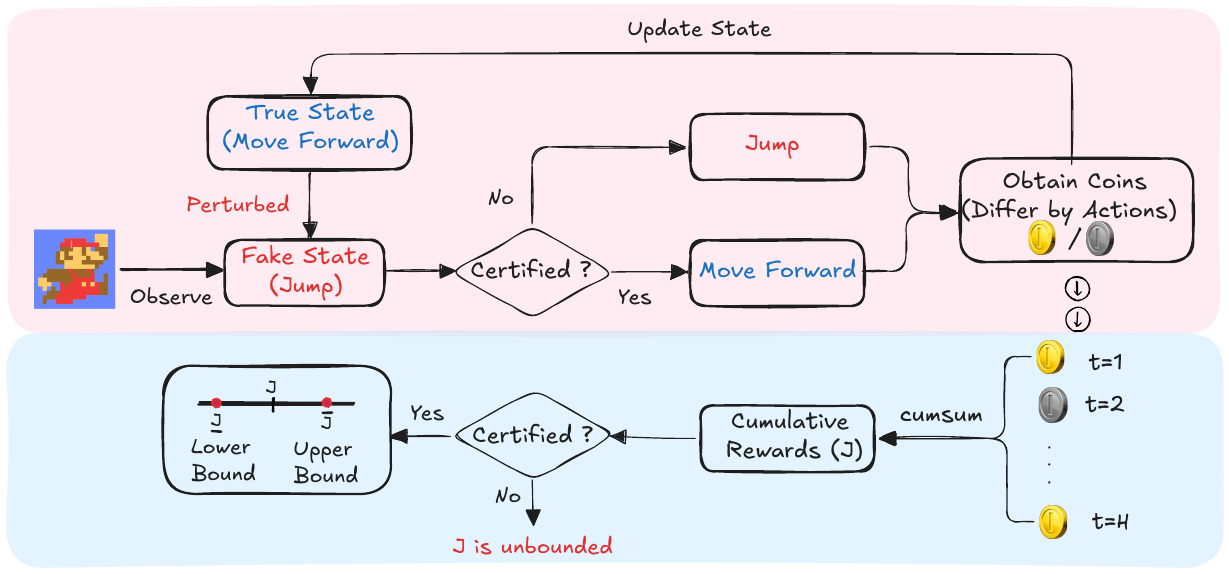}
      \caption{An example of certified robustness in DRL: the pink part illustrates action certification, while the blue part illustrates cumulative reward certification.}
    \label{fig:introduction}
\end{figure}

Certified robustness provides such guarantees. Formally, it is flexible and can be applied to different components of a DRL system, such as the actions chosen by an agent at each state and the cumulative rewards collected over a sequence of actions~\cite{wu2022crop,zhang2020robust}. A common method is to bound the cumulative reward~\cite{lutjens2020certified} or to guarantee that the selected action remains unchanged under perturbations~\cite{sun2024breaking}. As illustrated in Fig.~\ref{fig:introduction}, if the agent (`Mario') continues to take the correct action (`Move Forward') under a perturbed observation (`Fake State'), then the underlying DRL model is certifiably robust at that state. When such per-state guarantees are too weak or fail to hold because of their inherent limitations (e.g., when the action gap is smaller than the confidence interval), one can instead certify the model via cumulative rewards. In particular, if bounds $[\underline{J},\overline{J}]$ on the cumulative reward $J$ can be computed from the sequence of collected rewards (`Coins'), 
the DRL model is also considered certifiably robust.

\begin{figure}[th!]
    \centering
    \begin{subfigure}{0.4\linewidth}
        \centering
        \includegraphics[width=0.9\linewidth]{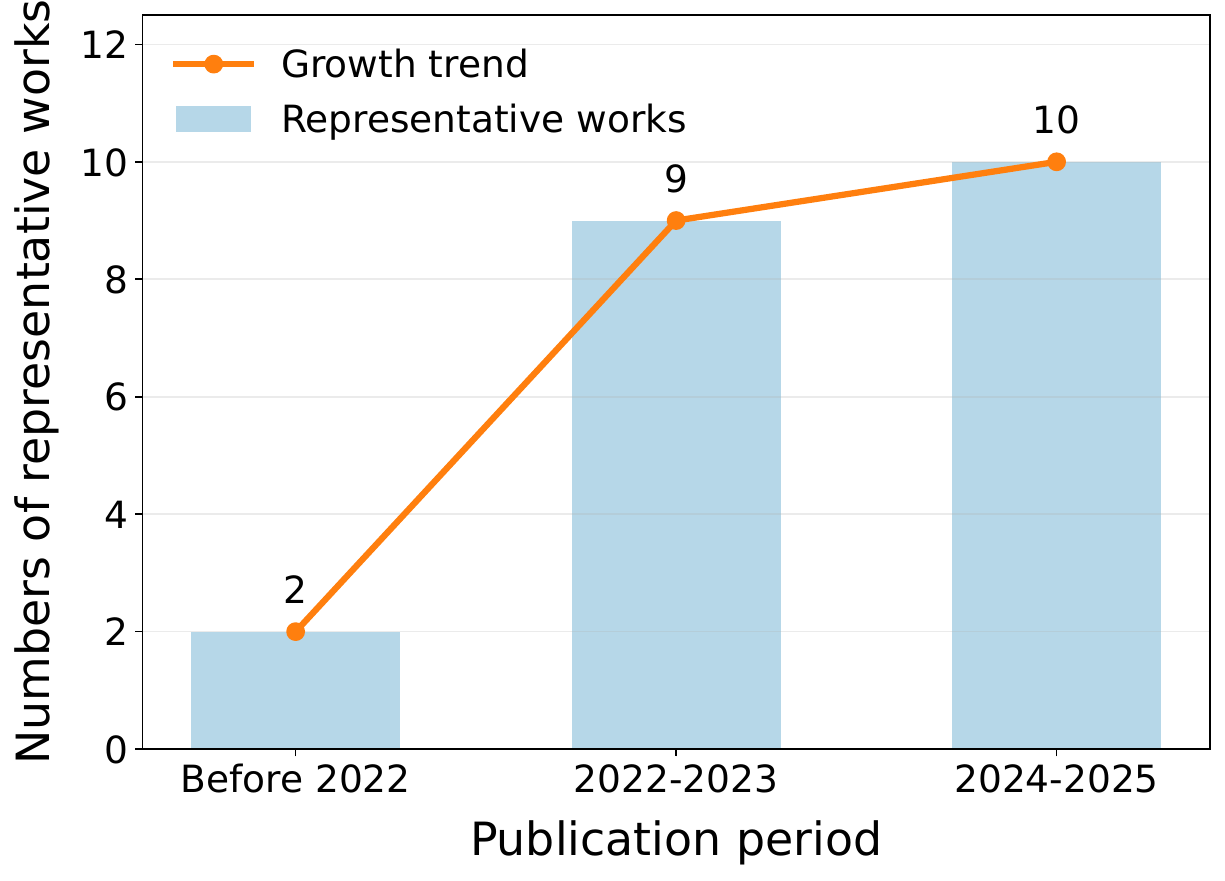}
        \caption{Growth of certified robustness studies in DRL.}
        \label{fig:growth_representative}
    \end{subfigure}
    \hfill
    \begin{subfigure}{0.59\linewidth}
        \centering
        \includegraphics[width=0.9\linewidth]{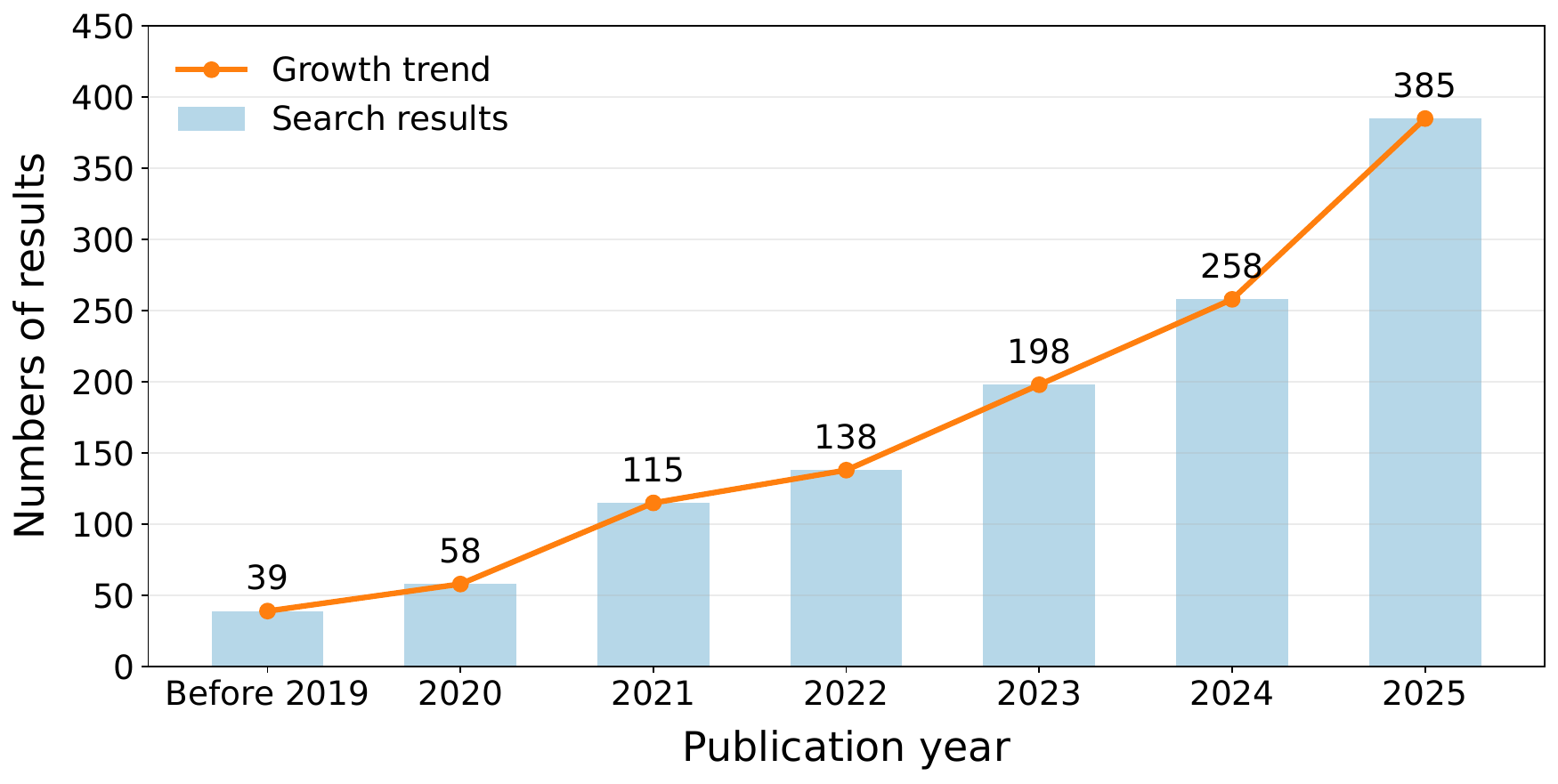}
        \caption{Growth based on Google Scholar search results for `certified robustness' and `reinforcement learning'.}
        \label{fig:growth_scholar}
    \end{subfigure}
    \caption{Growth of certified robustness studies in DRL.}
    \label{fig:growth}
\end{figure}

Given its importance to DRL reliability, certified robustness has attracted increasing research attention across different action spaces~\cite{mu2023certified,yang2024certifiably}, agent settings~\cite{wu2022crop,sun2023certifiably}, and perturbation targets~\cite{banihashem2023defense,wu2022copa}. As shown in Fig.~\ref{fig:growth}, this growth can be observed from two perspectives: the increasing number of representative studies and the upward trend in Google Scholar results for `certified robustness' and `reinforcement learning', particularly since 2022. 
Note that we also include relevant preprints when no peer-reviewed version is available to provide timely and comprehensive coverage of recent advances.
However, no existing survey systematically studies this topic; instead, certified robustness in DRL is usually covered only as part of broader surveys that lack high-level categories and in-depth analysis.
To fill this gap, we present a dedicated survey of certified robustness in DRL,
structured around two complementary taxonomies:
(1) a taxonomy of strategies for constructing certified robustness of DRL models. This taxonomy covers the core ideas of certifiably robust DRL algorithms and the ways in which they derive formal robustness certificates under perturbation budgets (the maximum allowable modification applied to the perturbation target). Relying on this taxonomy, we also observe subtle relationships between strategies and noise, as methods within the same category consistently address similar types of noise. For example, smoothing-based strategies are typically used to mitigate the impact of state perturbations~\cite{liu2025multilevel,wu2022crop}. Hence, the taxonomy of strategies not only provides a structured categorization but also helps researchers gain deeper insights into the relationships between existing strategies and noise.
(2) a taxonomy of criteria for certified robustness in DRL. This taxonomy focuses on the different forms that robustness certificates can take. Since DRL involves various components, such as cumulative rewards, per-state actions, and Q-networks, researchers can define different criteria based on which component is certified.
The main contributions of this survey can be outlined as follows:
\begin{itemize}
    \item We propose the first systematic taxonomy of strategies for certified robustness in DRL. The taxonomy organizes existing methods according to the main mechanisms used to achieve and certify robustness, and systematically analyzes the characteristics, strengths, limitations, and applicability of different strategies.
        
    \item We propose the first systematic taxonomy of existing criteria for certified robustness in DRL. The taxonomy organizes existing criteria according to their certification strictness and targets, and systematically analyzes the characteristics, limitations, and trade-offs of different criteria, providing guidance for selecting suitable criteria according to different robustness requirements.

    \item We identify five major challenges concerning the theoretical limitations of existing certificates, practical barriers to policy deployment, and the limited exploration of emerging certification scenarios, and outline five corresponding future research directions, each with a concrete starting point.
\end{itemize}

Our survey is organized as follows. Sec.~\ref{sec:related} compares our survey with existing surveys including certified robustness in DRL. Sec.~\ref{sec:pre} introduces the basic concepts of DRL and the noise types considered in this survey.
Then, Sec.~\ref{sec:taxonomy} presents two complementary taxonomies, focusing on strategies to defend against noise (Sec.~\ref{sec:app}) and criteria to certify robustness based on these strategies (Sec.~\ref{sec:criteria}).
In Sec.~\ref{sec:metrics}, we summarize the experimental foundations used in existing certified robustness DRL papers, covering commonly used metrics, benchmark environments, and baseline DRL methods. In Sec.~\ref{sec:out_scope}, we clarify the boundary of this survey by discussing related works that fall beyond our scope.
In Sec.~\ref{sec:future}, we discuss open research challenges and suggest future research directions on this topic.

\section{Related work}\label{sec:related}
Existing surveys have discussed topics related to certified robustness in DRL, including trustworthy RL, robust RL, security and privacy in DRL, and DRL verification~\cite{xu2022trustworthy,mo2024security,moos2022robust,landers2023deep}. These surveys provide useful background, but none of them treats certified robustness in DRL as the central topic. Instead, certified robustness is usually discussed as part of broader topics. In contrast, our survey focuses specifically on formal robustness guarantees for DRL agents under predefined perturbation budgets, and systematically reviews the corresponding methods, criteria, perturbation targets, benchmarks, and limitations.

Xu et al.~\cite{xu2022trustworthy} provide a broad survey of trustworthy RL, in which robustness is discussed together with safety and generalization. Sec.~2.3 of \cite{xu2022trustworthy} categorizes robust training and testing methods, but most of the reviewed methods focus on empirical robustness, with only a limited subset overlapping with certified robustness in DRL.  Specifically, the relaxation-based methods in Sec.~2.3.2 of \cite{xu2022trustworthy} derive lower bounds on accumulated rewards or upper bounds on performance degradation, while the robust testing methods in Sec.~2.3.6 of \cite{xu2022trustworthy} include certified lower bounds on Q-values. Some regularization-based methods in Sec.~2.3.3 of \cite{xu2022trustworthy} also use smoothness-related techniques, although they do not generally provide explicit certificates. In terms of perturbation targets, the survey discusses state, reward, and transition perturbations and mentions COPA~\cite{wu2022copa} for trajectory poisoning, but it does not cover message or state-action-pair perturbations~\cite{xu2022trustworthy}. Sec.~2.4 of \cite{xu2022trustworthy} summarizes commonly used environments and applications for robust RL, but does not systematically review baseline models or evaluation metrics for certified robustness. The future research directions of \cite{xu2022trustworthy} note general challenges such as limited attack constraints and the complexity of modeling dynamic environments, but do not systematically analyze the method-specific assumptions, bound tightness, or applicability limitations of existing certified robustness methods.

Mo et al.~\cite{mo2024security} survey security and privacy issues in DRL, with a primary focus on attacks, countermeasures, and privacy-preserving techniques. Sec.~4.1.2 of \cite{mo2024security} introduces several certified robustness methods, including CARRL~\cite{lutjens2020certified}, SA-MDP~\cite{zhang2020robust}, AME~\cite{sun2023certifiably}, and COPA~\cite{wu2022copa}. However, these methods are presented individually rather than organized through a systematic taxonomy or comparative analysis~\cite{mo2024security}. Sec.~4.1.2 of \cite{mo2024security} also discusses some certification guarantees without distinguishing them as separate criteria. However, several certification criteria are absent from the discussion in \cite{mo2024security}, including Q-value upper bounds, percentile bounds, probability bounds, certified action bounds, and certified action sets. In contrast, its coverage of perturbation targets in \cite{mo2024security} is comprehensive. Secs.~3.1 and~3.2 of \cite{mo2024security} examine attacks on single-agent and multi-agent DRL, while Sec.~4.1.2 of \cite{mo2024security}  presents the corresponding certified defenses. Together, these sections address state, message, state-action-pair, reward, transition, and trajectory perturbations. Tab.~3 in \cite{mo2024security} reports the environments used by existing defense methods, whereas certification metrics, base models, baselines, and computational overhead are not systematically compared. Sec.~6 of \cite{mo2024security} acknowledges the high computational cost of certified robustness and its restricted applicability to particular architectures and perturbations. Nevertheless, most of the other open issues concern the broader security and privacy of DRL rather than limitations associated with individual certification methods.

Moos et al.~\cite{moos2022robust} focus on robust RL and organize the literature in Sec.~3 into transition robust, disturbance robust, action robust, and observation robust designs~\cite{moos2022robust}. Most of these methods address empirical robustness or general worst-case optimization rather than certified robustness~\cite{moos2022robust}. Sec.~3.4 of \cite{moos2022robust} discusses certified robustness only through SA-MDP~\cite{zhang2020robust} and CARRL~\cite{lutjens2020certified}, which use convex-relaxation-based bounds for state or observation perturbations and provide an upper bound on performance degradation and certified lower and upper bounds on Q-values. Although the broader taxonomy considers several sources of uncertainty, certified guarantees in \cite{moos2022robust} are limited to state or observation perturbations. Certification against message, state-action-pair, reward, transition, and trajectory perturbations is not discussed~\cite{moos2022robust}. The experiments for SA-MDP~\cite{zhang2020robust} and CARRL~\cite{lutjens2020certified} are briefly reported when the individual methods are introduced, but the survey does not systematically summarize certified robustness environments, evaluation metrics, base models, baselines, or certification overhead~\cite{moos2022robust}. Sec.~3.4 of \cite{moos2022robust} notes that direct manipulation of observations may be an unrealistic attacker assumption, that SA-MDP~\cite{zhang2020robust} may retain a large gap between local and global optima, and that CARRL~\cite{lutjens2020certified} becomes increasingly conservative as the perturbation budget grows. However, these observations are not developed into a systematic comparison of certification assumptions, bound tightness, or applicability across DRL settings.

Landers et al.~\cite{landers2023deep} survey DRL verification methods that determine whether a system satisfies desired properties or produce counterexamples when those properties are violated. Certified robustness is mainly discussed in Sec.~6.1 of \cite{landers2023deep}, with its scope limited to bounded input or state perturbations. Message, state-action-pair, reward, transition, and training-trajectory perturbations are therefore absent from \cite{landers2023deep}. Sec.~6.1 of \cite{landers2023deep} describes certification through abstract domains, interval-based over-approximation, and randomized smoothing, while policy smoothing is also cited as a strategy to robustness certification. However, it does not examine duality-based certification, deterministic Lipschitz methods, explicit optimization formulation, voting-based certification, or other heuristic-based strategies. Regarding certification criteria, \cite{landers2023deep} includes a lower bound on cumulative reward, a per-state perturbation radius, and a set of possible actions under a fixed perturbation budget. Cumulative reward upper bounds, percentile bounds, probability bounds, Q-value lower and upper bounds, certified action bounds, and perturbation-number criteria are not considered. Sec.~6.4 of \cite{landers2023deep} lists several environments, tasks, and specifications used for robustness verification, but does not systematically summarize certification-specific metrics, base DRL models, comparative baselines, or certification overhead. Sec.~6.1 of \cite{landers2023deep} identifies a trade-off between the loose cumulative reward bounds produced by global smoothing and the exhaustive trajectory traversal required by local smoothing. Nevertheless, it does not provide a broader comparison of restrictive certification assumptions, architecture dependencies, applicability across perturbation targets and DRL settings, or method-specific computational costs.

Overall, existing surveys~\cite{xu2022trustworthy,mo2024security,moos2022robust,landers2023deep} still lack a comprehensive and certification-centered discussion of certified robustness in DRL. They either discuss certified robustness under broader topics or provide only descriptive summaries of selected certified methods. Moreover, since certified robustness constitutes only a small part of these broader surveys, their coverage of certification-specific benchmarks, such as metrics for evaluating certified robustness, and limitations of existing certification methods is particularly limited, as summarized in Tab.~\ref{tab:survey_comparison}. In contrast, our survey focuses specifically on certified robustness in DRL. We not only provide a taxonomy and in-depth analysis of certification methodologies, but also examine the theoretical criteria behind these guarantees. In addition, our survey provides a more comprehensive analysis of certified perturbation targets, certification benchmarks with dedicated metrics for assessing certified robustness, and key limitations arising from robustness certification, such as restrictive assumptions and loose bounds.

\begin{table}[!tb]
\centering
\caption{Comparison of surveys related to certified robustness in DRL (an empty circle indicates no coverage, a fully filled circle indicates complete coverage, and the black portion of each partially filled circle represents the coverage proportion of the corresponding dimension).
}
\begin{tabular}{lccccc}
\toprule
\textbf{Ref.}
& \textbf{Methodology}
& \textbf{Criteria}
& \textbf{Noise}
& \textbf{Benchmark}
& \textbf{Weakness} \\
\midrule

Xu et al.~\cite{xu2022trustworthy}
& \coveragecircle{12.5}
& \coveragecircle{30}
& \coveragecircle{33.3}
& \coveragecircle{25}
& \coveragecircle{22.2} \\

Mo et al.~\cite{mo2024security}
& \coveragecircle{37.5}
& \coveragecircle{50}
& \coveragecircle{50}
& \coveragecircle{25}
& \coveragecircle{33.3} \\

Moos et al.~\cite{moos2022robust}
& \coveragecircle{12.5}
& \coveragecircle{30}
& \coveragecircle{16.7}
& \coveragecircle{0}
& \coveragecircle{33.3} \\

Landers et al.~\cite{landers2023deep}
& \coveragecircle{37.5}
& \coveragecircle{30}
& \coveragecircle{16.7}
& \coveragecircle{25}
& \coveragecircle{22.2} \\

\hline
\textbf{Our Survey}
& \coveragecircle{100}
& \coveragecircle{100}
& \coveragecircle{100}
& \coveragecircle{100}
& \coveragecircle{100} \\
\bottomrule
\end{tabular}
\label{tab:survey_comparison}
\end{table}

\section{Preliminaries} \label{sec:pre}
To make the subsequent sections easier to follow, we first introduce the foundational concepts relevant to our survey, including classic RL, DRL, certified robustness in DRL, and the different types of noise considered in this work. To avoid ambiguity, we use a unified notation convention throughout this survey as shown in Tab.~\ref{tab:notation} and Tab.~\ref{tab:notation_cont}.

\begingroup
\newcommand{\notationgroup}[1]{%
  \midrule[0.3pt]
  \multicolumn{2}{@{}l@{}}{\textbf{#1}}\\[1.5pt]}

\begin{table}[!htbp]
\centering
\caption{Notations.}
\label{tab:notation}
\scriptsize
\setlength{\tabcolsep}{4pt}
\renewcommand{\arraystretch}{1.04}
\begin{tabular}{@{}>{\raggedright\arraybackslash}p{.30\linewidth}
                   >{\raggedright\arraybackslash}p{\dimexpr.70\linewidth-2\tabcolsep\relax}@{}}
\toprule
\textbf{Symbol} & \textbf{Meaning} \\
\notationgroup{Reinforcement learning, policies and returns}
$\mathcal{M}$ & Markov decision process $(\mathcal S,\mathcal A,P,R,\gamma)$ \\
$\mathcal S,\mathcal A$, $\Delta(\mathcal S),\Delta(\mathcal A)$ & State and action spaces and their respective sets of probability distributions \\
$s,a,s_t,a_t,t$ & State and action, their time-indexed versions and time step \\
$P, R,r_t$ & Transition kernel, reward function and realized reward \\
$\gamma,H$ & Discount factor and time horizon \\
$z_t,\tau$ & Transition $(s_t,a_t,r_t,s_{t+1})$ and trajectory of transitions \\
$\mathbb R,\Pr,\mathbb E,\mathbbm{1}\{\cdot\}$ & Real numbers, probability, expectation and indicator function \\
$\pi,\pi',\pi^*$ & Nominal policy, comparison or perturbed policy, and robust policy \\
$a_\pi(s)$, $g(s,a)$ & Action selected by $\pi$ with fixed tie-breaking and score assigned to $a$ \\
$a^*,a'$ & Selected action and alternative action \\
$\operatorname{margin}(g^\pi,s)$ & Gap between the two highest action scores at $s$ \\
$V^\pi,Q^\pi,Q$ & State and action values under $\pi$, and generic action value \\
$Q_\theta,\widetilde Q_\theta,\underline Q_\theta$ & Learned action value, its smoothed value and its certified lower bound \\
$Q^*,Q^{\widetilde\pi_k},\widetilde\pi_k$ & Optimal action value and action value of the $k$th robust policy $\widetilde\pi_k$ \\
$\mathcal D,\widetilde{\mathcal D},\triangle$ & Clean and perturbed datasets and their symmetric difference \\
$J(\tau), J(\pi)$ & Discounted trajectory return and expected return of policy $\pi$ \\
$J,\widetilde J,J_\epsilon(\pi')$ & Cumulative reward, smoothed return and perturbed return of $\pi'$ \\
$J_{\mathcal D},J_{\widetilde{\mathcal D}}$ & Returns of policies trained on $\mathcal D$ and $\widetilde{\mathcal D}$, respectively \\
$J^{\#},\hat{J}^{\#}$ & Return in the abstract domain and its sample mean, respectively \\
$J_0,\underline J,\overline J,\underline J_\epsilon(q)$ & Target return, lower and upper bounds, and $q$-quantile lower bound \\
$b,y, c,h_c(\tau)$ & Return cap $b$, threshold $y$ and indicator $h_c(\tau)$ of reaching return $c$ \\
$U$, $U_{\mathrm{RP}}$ & Upper bounds on return loss in general and under reward poisoning \\
$\underline V_t(s_t),\underline V_{t+1}(s_{t+1})$ & Worst-case expected returns from steps $t$ and $t+1$ \\

\notationgroup{Perturbations and reward poisoning}
$x,\widetilde x, \mathcal B(x,\epsilon)$ & Original target, perturbed target and admissible perturbation set \\
$p,\ell_p,\mathcal B_p(s,\epsilon)$ & Norm order, associated norm and radius-$\epsilon$ ball around $s$ \\
$\delta,\delta_t,\epsilon$ & Perturbation, perturbation at step $t$ and radius \\
$\nu(s),\nu^*,\widetilde V^{\pi\circ\nu^*}$ & Perturbed observation, worst-case mapping and resulting value \\
$s_{\mathrm{proj}},\epsilon_{\mathrm{eff}}$ & Projected state and residual perturbation size after projection \\
$\delta(s),\phi_i(s),\boldsymbol{\omega}_i,N_{\mathrm{basis}}$ & State perturbation rule, basis functions, coefficients and basis count \\
$d,\lambda_i$ & Dimension of the safe subspace and $i$th eigenvalue of the state covariance matrix \\
$K,K_t^{\mathrm{cert}},\mathcal A_K(s)$ & Attack budget, certified budget at $t$ and possible actions under $K$ \\
$\widetilde r_t,\widetilde z_t$ & Poisoned reward and corresponding transition \\
$R',\widetilde R,\kappa$ & Candidate reward, poisoned reward and target-policy return margin \\
$\pi^\dagger,\pi_D$, $\pi^\dagger\{s;a\}$ & Target policy, defense policy and target policy modified to take $a$ at $s$ \\
$\Theta^\kappa$ & State--action pairs for which the target-policy margin equals $\kappa$ \\
$\psi,\psi^\pi,\Psi,\psi_D$ & Generic and policy-specific occupancies, feasible set and defense occupancy \\
$\mathcal I^{\pi_D},\hat{\mathcal I},\mathcal I^{\pi^\dagger}$ & Poisoning effects on $\pi_D$ in the clean environment, on $\pi_D$ in the perturbed environment and on the target policy $\pi^\dagger$, respectively \\

\notationgroup{Trajectory poisoning and privacy guarantees}
$n_a(s_t),\Delta^{\mathrm{vote}}_{a,a'}$ & Vote count for $a$ at $s_t$ and tie-adjusted vote margin of $a$ over $a'$ \\
$h^{(i)}_{a,a'}$ & $i$th largest possible drop in the vote margin from changing one subpolicy \\
$W',W^*,W_{\max}$ & Original, candidate and maximum voting window lengths \\
$L_{a',a''}^{W^*,W'}$ & Poisoning threshold for a switch from window $W'$ to $W^*$ for actions $a'$ and $a''$ \\
$\mathcal O,I_a(s,\mathcal D)$ & Training output event and probability of selecting action $a$ at $s$ \\
$(\epsilon_{\mathrm{dp}},\delta_{\mathrm{dp}})$ & Privacy budget and additive slack in approximate differential privacy \\
$\mathcal K$ & Family of privacy transfer functions for action-selection probabilities \\
$F_{\epsilon_{\mathrm{dp}},\delta_{\mathrm{dp}}},F_{\epsilon_{\mathrm{dp}},\delta_{\mathrm{dp}}}^{-1}$ & Privacy transfer function and its inverse \\
$\beta_{\mathrm{rdp}},\alpha$ & R\'enyi orders in the return bound and in adaptive privacy composition \\
$\epsilon^{(t)}_{\mathrm{RDP}}(\alpha),\epsilon^{(1:t)}_{\mathrm{RDP}}(\alpha)$ & Per-update and cumulative R\'enyi differential privacy bounds \\
$(\varepsilon_{\mathrm{pac}},\delta_{\mathrm{pac}})$ & Error tolerance and failure probability in a PAC guarantee \\

\bottomrule
\end{tabular}
\end{table}

\begin{table}[!htbp]
\centering
\caption{Notations (continued from Tab.~\ref{tab:notation}).}
\label{tab:notation_cont}
\scriptsize
\setlength{\tabcolsep}{4pt}
\renewcommand{\arraystretch}{1.04}
\begin{tabular}{@{}>{\raggedright\arraybackslash}p{.30\linewidth}
                   >{\raggedright\arraybackslash}p{\dimexpr.70\linewidth-2\tabcolsep\relax}@{}}
\toprule
\textbf{Symbol} & \textbf{Meaning} \\
\notationgroup{Multi-agent interactions, smoothing and robustness certificates}
$i,o_i,a_i$ & Agent index, local observation and action \\
$m,m_{-i},\widetilde m_{-i}$ & Message, incoming messages for agent $i$ and their perturbed version \\
$Q_{\theta,i},\underline Q_{\theta,i}$ & Agent $i$'s action value and certified lower bound \\
$\mathcal A_{\mathrm{benign}}$ & Actions obtained from uncorrupted message subsets \\
$\xi,\sigma,\mathcal N,I,I_{d_s}$ & Gaussian noise, noise scale, normal law and identity matrices \\
$\Phi,\Phi^{-1}$ & Standard normal cumulative distribution function and its inverse \\
$q,q',q_-,q_+$ & Original and adjusted return quantile levels and shifted action levels \\
$\pi_\xi(s),\widetilde\pi_q(s)$ & Action at a noisy observation and its $q$-quantile \\
$a_1,a_2,V_{\min},V_{\max}$ & Top two actions by smoothed score and endpoints of the score range \\
$Q_{h,\theta}(s,a),\widetilde Q_{h,\theta}(s,a)$ & Greedy action indicator and its expectation under Gaussian noise \\
$\widetilde\pi_i,a_i^m,p_i$ & Smoothed policy, most frequent action and its selection probability \\
$H_{0,i},H_{1,i}$ & Null and alternative hypotheses for agent $i$ \\
$\mathcal F(\pi;\widetilde x), L$ & Certification objective under perturbation and Lipschitz constant \\
$\rho(s),\rho_t,\rho_i(s),I_{\mathrm{cert}}$ & State and step radii, agent-specific radius and certified agent set \\
$\zeta_\rho$ & Fraction of time steps with certified radius $\rho_t\geq c$ \\
$\delta_{\mathrm{conf}},\delta_E$ & Failure probabilities for certification and for each environment model step \\
$P_{\mathrm{nom}},P_{\mathrm{adv}},f,f^*,D_f$ & Nominal and adversarial trajectory laws, generator, conjugate and divergence \\
$\epsilon_D,\mathcal B_f, \nu_f,\eta$ & Divergence budget, ambiguity set and dual variables for the return bound \\
$f_\theta,g_{\mathrm{dual}}$, $p^*,d^*, \lambda_{\mathrm{dual}}$ & Primal and dual objectives, their optimal values and Lagrange multipliers \\

\notationgroup{Training, network structure and computational complexity}
$d_s,d_{\mathrm{net}},L_{\mathrm{net}},\ell$ & State dimension, network width, depth and layer index \\
$W_\ell,b^{(\ell)},\sigma_\ell$ & Weight matrix, bias vector and activation function of layer $\ell$ \\
$A^{(\ell)}_{j,:},\mathbf H^{(\ell)}_{:,j}$ & Layer $\ell$ coefficients and bias correction for the bound on $Q_\theta(s,a_j)$ \\
$z^{L_{\mathrm{net}}}$ & Feature vector used in the final linear map of the relaxed Q-network \\
$B,P_{\mathrm{net}}$ & Batch size and number of network parameters or connections \\
$N_{\mathrm{samples}},N_{\mathrm{agents}}$ & Numbers of Monte Carlo samples and agents \\
$\mathcal L,\nabla\mathcal L,C,\overline{\nabla\mathcal L},\widetilde{\nabla\mathcal L}$ & Loss, gradient, clipping threshold, clipped and noisy gradients. In the Q-value error bound, $C$ quantifies state uncertainty. \\
$D_{\mathrm{TV}},D_{\mathrm{KL}}$ & Total variation distance and Kullback--Leibler divergence \\
$\mathcal R_\pi(s;\theta),D_{\mathrm{disc}}$ & Adversarial policy regularizer and the discrepancy it maximizes \\
$\mathcal D_s,\mathcal R_{\mathrm{PPO}}, \overline{\mathcal R}_{\mathrm{PPO}},\kappa_{\mathrm{PPO}}$ & Sampled states, PPO penalty, its upper bound and regularization weight \\
$\mathcal L_{\mathrm{PPO}},\mathcal L_{\mathrm{SA\text{-}PPO}}$ & Standard and state-adversarial PPO losses \\
$\phi(s,a),\Delta\theta$ & State--action features for a linear Q-function and parameter change \\
$\mathcal Z_\ell(s_{t+1},\epsilon),\mathcal T_\ell(a_t)$ & Reachable feature enclosure and certified region for action $a_t$ \\
$F_{\mathrm{MoE}},\widetilde F_{\mathrm{MoE}}$ & Nominal and perturbed mixture-of-experts outputs \\
$\mathcal R(s),\mathbf w,w_i$ & Set of routing vectors, a routing vector and weight of expert $i$ \\
$B_i(s),D_r(s,\mathbf w)$ & Expert $i$'s deviation bound and deviation due to routing alone \\
$\lvert\mathcal S\rvert,\lvert\mathcal A\rvert,\lvert\mathcal S_b\rvert$ & Numbers of states, actions and belief states \\
$I_{\mathrm{dual}},I_{\mathrm{IP}}$ & Iterations of the dual and interior-point solvers \\
$N_{\mathrm{atk}},K_{\mathrm{adv}}$ & Attack-search iterations and adversarial optimization steps \\
$K_{\mathrm{sub}},N_{\mathrm{pol}}$ & Numbers of subpolicies and randomized policy instances \\
$R_{\mathrm{bs}},H_{\mathrm{diff}}$ & Binary-search range and number of diffusion steps \\
\bottomrule
\end{tabular}
\end{table}
\endgroup

\subsection{Reinforcement Learning}
\label{sec:rl}
\subsubsection{Classic Reinforcement Learning}
Classic RL is commonly modeled as a Markov Decision Process (MDP) $\mathcal{M}=(\mathcal{S},\mathcal{A},P,R,\gamma)$~\cite{sutton1998reinforcement}, where $\mathcal{S}$ is the state space, $\mathcal{A}$ is the action space, $P:\mathcal{S}\times\mathcal{A}\to\Delta(\mathcal{S})$ is the transition kernel, $R:\mathcal{S}\times\mathcal{A}\times\mathcal{S}\to\mathbb{R}$ is the reward function, and $\gamma\in[0,1]$ is the discount factor. At time step $t$, the agent observes $s_t\in\mathcal{S}$, selects $a_t\in\mathcal{A}$ according to a policy $\pi:\mathcal{S}\to\Delta(\mathcal{A})$, receives $r_t=R(s_t,a_t,s_{t+1})$, and transitions to $s_{t+1}\sim P(\cdot\mid s_t,a_t)$. The objective is to learn a policy that maximizes $J(\pi)=\mathbb{E}_{\tau\sim\pi}\left[\sum_{t=0}^{H-1}\gamma^t r_t\right],$ where $H$ denotes the time horizon and $\tau=(z_0,z_1,\ldots,z_{H-1})$ denotes a trajectory with $z_t=(s_t,a_t,r_t,s_{t+1})$. This formulation of $J(\pi)$ corresponds to a finite-horizon setting, in which the interaction terminates after a fixed number $H$ of steps. In an infinite-horizon setting, the interaction has no fixed terminal step, and the objective becomes $J(\pi)=\mathbb{E}_{\tau\sim\pi} \left[\sum_{t=0}^{\infty}\gamma^t r_t\right].$

In line with these basic components, the state value function and the action value function provide a formal mechanism for evaluating the long-term value of states and actions, which is key to guiding the agent toward optimal decision-making~\cite{sutton1998reinforcement}. Specifically, the \textit{state value function} $V^\pi(s)$ estimates the expected cumulative reward starting from state $s$ and is defined as $V^\pi(s)=\mathbb{E}_{\tau\sim\pi}\left[\sum_{t=0}^{H-1}\gamma^t r_t\mid s_0=s\right]$, whereas the \textit{action value function} $Q^\pi(s,a)$ estimates the expected cumulative reward of taking action $a\in\mathcal{A}$ in state $s\in\mathcal{S}$ and is defined as $Q^\pi(s,a)=\mathbb{E}_{\tau\sim\pi}\left[\sum_{t=0}^{H-1}\gamma^t r_t\mid s_0=s,a_0=a\right]$. Note that the two value functions are related, i.e., the state value function is the weighted average of all possible action value functions through $\pi$: $V^\pi(s)=\sum_{a\in\mathcal{A}}\pi(a\mid s)Q^\pi(s,a).$

\subsubsection{Deep Reinforcement Learning}
Classic RL struggles with continuous or high-dimensional tasks in real applications~\cite{mnih2015human, kiran2022deep, lillicrap2016continuous, deng2017deep}, as it relies on tabular representations to store discrete Q-values for each state-action pair~\cite{adamczyk2024boosting,park2025flow}. DRL overcomes this limitation by using deep neural networks (DNNs) as function approximators to estimate state-action values or policies~\cite{hinton2006reducing,mnih2013playing}.
For such DRL agents, certified robustness, as studied in this survey, concerns their ability to maintain stable behavior and performance before and after an attack. This form of certification is primarily addressed in model-free DRL~\cite{lutjens2020certified,zhang2020robust,wu2022crop}. General model-based DRL theory typically addresses either the performance discrepancy between a learned dynamics model and the true environment~\cite{janner2019trust} or the suboptimality of a learned policy relative to an optimal policy~\cite{agarwal2020model}, objectives that primarily concern model accuracy or policy optimality. Therefore, this survey mainly focuses on model-free DRL methods, which can be broadly divided into value-based and policy-based methods.

\textit{Value-Based DRL.}
The core of value-based methods is to learn value functions for action selection, and in practice, these methods mainly focus on approximating the action value function $Q^{\pi}(s,a)$ with neural networks~\cite{murphy2024reinforcement}. 
Q-learning-based DRL is a representative family of value-based methods and has been widely studied in various settings~\cite{nagarajan2026deep,park2026deep,yuan2026adaptive,vincent2025eau,wang2025path,zhang2025beta,zhang2025q,zhao2016deep}. 
These methods typically learn a parameterized Q-network $Q_{\theta}(s,a)$ by minimizing a temporal-difference loss and select actions according to the estimated Q-values.

\textit{Policy-Based DRL.}
The core of policy-based methods is to directly parameterize the policy $\pi_{\theta}(a\mid s)$ with neural networks and optimize it through gradient-based updates~\cite{sutton1999policy2}. 
Policy-gradient and actor-critic methods are two commonly used families of policy-based DRL~\cite{fan2025truncated,he2026distributions,hu2025reinforce++,ishfaq2025langevin,rahman2025ppo,shimizu2024adaptive,stamatelis2025multi,tan2025actor,yang2025dcpo}. 
Policy-gradient methods directly optimize the expected cumulative reward, whereas actor-critic methods combine a parameterized actor with a value-based critic to reduce variance and improve sample efficiency~\cite{sutton1999policy2}.

The distinction between value-based and policy-based strategies is relevant to certified robustness because some certification strategies are agnostic to the underlying DRL algorithm ~\cite{wu2022crop,wu2022copa}, whereas others depend on specific model structures~\cite{nie2024improve}. 
For example, randomized smoothing can generally be applied to both value-based and policy-based agents~\cite{wu2022crop}, while relaxation-based methods that derive bounds for Q-networks are mainly applicable to value-based DRL~\cite{lutjens2020certified}.

\subsection{Certified Robustness in Deep Reinforcement Learning}
Certified robustness in DRL provides theoretical guarantees that a policy remains reliable under all perturbations within a predefined budget~\cite{zhang2020robust}. Let $x$ denote a perturbation target, such as a state, message, reward, transition, trajectory, or training dataset, and let $\mathcal{B}(x,\epsilon)$ denote the perturbation set.
A unified robustness objective can be written as~\cite{mu2024reward,sun2022romax,sun2024beliefenriched,zhang2020robust,wu2022copa}
\begin{equation}
\max_{\pi}
\min_{\widetilde{x}\in\mathcal{B}(x,\epsilon)}
\mathcal{F}(\pi;\widetilde{x}),
\label{eq:unified_certified_objective}
\end{equation}
where $\mathcal{F}(\pi;\widetilde{x})$ denotes the certification objective of policy $\pi$ under the perturbed component $\widetilde{x}$. For certification of cumulative rewards, $\mathcal{F}$ is instantiated as the expected cumulative reward $J(\pi;\widetilde{x})$~\cite{mu2024reward}. For certification of action values, $\mathcal{F}$ can be instantiated as $Q^\pi(s,a;\widetilde{x})$~\cite{sun2022romax,sun2024beliefenriched}. It can also represent an action score derived from a policy~\cite{zhang2020robust}, or a voting mechanism~\cite{wu2022copa} when the objective is to certify action invariance.

In Eq.~\eqref{eq:unified_certified_objective}, the inner minimization represents the worst-case perturbation that causes the largest degradation of the certification objective, while the outer maximization seeks a policy with the best worst-case performance. For methods that certify an already trained policy, $\pi$ is held fixed, and the problem reduces to deriving a tractable bound on the inner worst-case objective~\cite{lutjens2020certified,mu2024reward,wu2022crop,zhang2020robust}. A certificate can then be obtained by proving a lower bound on $Q$~\cite{lutjens2020certified} or $J$~\cite{mu2024reward}, an upper bound on the invariance of the maximizing action under all admissible perturbations~\cite{wu2022crop}, or performance degradation~\cite{zhang2020robust}. Different methods instantiate this framework with different perturbation sets, certification objectives, and bounding tools.

Building on this framework, we consider three certification targets: cumulative rewards, per-state actions, and action value functions. First, cumulative rewards capture a policy's long-term performance over an episode. Certificates for this target can guarantee a bound on how much the policy return can decrease under perturbations~\cite{bharti2022provable,wu2022crop}. Second, per-state actions capture the policy's local decision behavior at state $s$. Certificates for this target guarantee that a selected action either remains unchanged or falls within a certain range under perturbations~\cite{wu2022crop,sun2023certifiably}. Third, action value functions quantify the expected long-term return of taking action $a$ in state $s$. Certificates for this target can guarantee a bound on how much $Q^\pi(s,a)$ can change under perturbations, thereby supporting robust action evaluation and selection~\cite{lutjens2020certified,sun2024beliefenriched}.

\subsection{Noise Types and Perturbation Targets in Deep Reinforcement Learning} \label{sec:noise}
\begin{figure}[!tb]
    \centering
    \Description{Impact of noise on different targets ($m$ is the message among multiple agents; $s$ is the state obtained from the environment; $z_t$ denotes a single transition tuple, and $\tau$ denotes a trajectory composed of multiple tuples; red symbols indicate perturbed information).}
    \includegraphics[width=\textwidth]{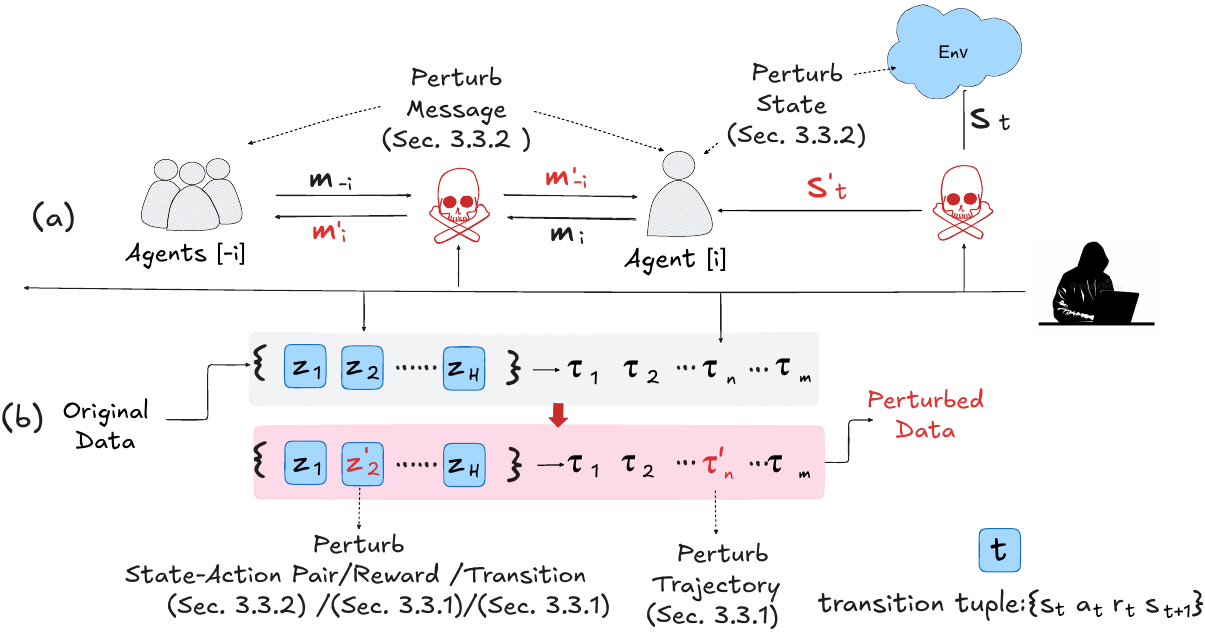}
    \caption{Impact of noise on different targets ($m$ is the message among multiple agents; $s$ is the state obtained from the environment; $z_t$ denotes a single transition tuple, and $\tau$ denotes a trajectory composed of multiple tuples; red symbols indicate perturbed information).}
    \label{fig:att2}
\end{figure}

In real-world deployments, DRL agents can be affected by many types of noise that act on different components of the system, depending on the specific DRL setting and deployment context, as shown in Fig.~\ref{fig:att2}. These perturbations can enter the DRL pipeline at different stages. 
Some perturbations are applied during training time~\cite{banihashem2023defense,wu2022copa,liu2025multilevel}, while others occur during test time~\cite{kumar2022policy,lutjens2020certified,nie2024improve,sun2024breaking,sun2024beliefenriched,wang2025camp,wu2022crop,yang2024certifiably,zhang2020robust,sun2022romax,sun2023certifiably,yuan2024shine,bharti2022provable}.

\subsubsection{Training-time Perturbations}
Training-time perturbations corrupt rewards, transitions, or trajectories before or during training, thereby affecting the learned policy~\cite{banihashem2023defense,wu2022copa,liu2025multilevel}.

\textbf{Reward Perturbations.}
Reward perturbations modify the reward signals in the training data to mislead the agent into learning an attacker-desired policy~\cite{banihashem2023defense}. 
As illustrated in Fig.~\ref{fig:att2}, a transition tuple
$z_t=(s_t,a_t,r_t,s_{t+1})$ may be changed into
$\widetilde{z}_t=(s_t,a_t,\widetilde{r}_t,s_{t+1})$.
A representative formulation constructs a poisoned reward function $\widetilde{R}$ from the original reward function $R$ so that an attacker-specified target policy $\pi^\dagger$ becomes preferable to all alternative policies.
The attacker seeks to minimize the magnitude of reward modification while ensuring that the target policy outperforms every competing policy by a prescribed margin $\kappa$:
\[
\min_{\widetilde{R}}\|\widetilde{R}-R\|_2
\quad
\text{s.t.}
\quad
J(\pi^\dagger;\widetilde{R})
\geq
J(\pi;\widetilde{R})+\kappa,
\quad
\forall \pi\in\Pi\setminus\{\pi^\dagger\}.
\]
Here, $\|\widetilde{R}-R\|_2$ measures the reward-poisoning magnitude, while $\kappa$ specifies the minimum return advantage required for the target policy.

\textbf{Transition and Trajectory Perturbations.}
Transition and trajectory perturbations affect the training dataset at different granularities~\cite{wu2022copa,liu2025multilevel}. A transition-level attacker modifies at most $K$ transition
tuples, whereas a trajectory-level attacker adds, removes, or modifies
at most $K$ complete trajectories. For a clean dataset $\mathcal{D}$
and a perturbed dataset $\widetilde{\mathcal{D}}$, the corresponding
cardinality constraint can be written as
$
|\mathcal{D}\triangle\widetilde{\mathcal{D}}|\le K,
$
where the elements of the dataset are interpreted as transitions or
trajectories depending on the threat model.

\subsubsection{Test-time Perturbations}
Test-time perturbations occur during policy execution after training. The deployed agent must make decisions under perturbed observations, communication messages, or trigger-activated inputs~\cite{wu2022crop,sun2023certifiably,yuan2024shine}.

\textbf{State Perturbations.}
State perturbations modify the agent's observation at test time,
$s'_t=s_t+\delta_t$, to induce incorrect value estimates or actions~\cite{kumar2022policy,lutjens2020certified,nie2024improve,sun2024breaking,sun2024beliefenriched,wang2025camp,wu2022crop,yang2024certifiably,zhang2020robust}.
Existing certification studies typically constrain either each
perturbation $\|\delta_t\|_p\le\epsilon$, or the perturbations over an
entire trajectory
$\|(\delta_0,\ldots,\delta_{H-1})\|_p\le\epsilon$.

\textbf{Message Perturbations.} Message perturbations arise in multi-agent DRL, where each agent makes decisions based not only on its own state but also on messages received from other agents~\cite{sun2022romax,sun2023certifiably}. 
For agent $i$, let $m_i$ denote the message sent by agent $i$, and let $m_{-i}$ denote the collection of messages received from the other agents. 
An attacker may perturb these messages into $\widetilde{m}_i$ or $\widetilde{m}_{-i}$, thereby changing the information available for action selection.
Such perturbations typically occur during the test phase and are commonly constrained either by a norm budget~\cite{sun2022romax},
$
\|\widetilde{m}_{-i}-m_{-i}\|_p \leq \epsilon,
$
or by a cardinality budget that allows at most $K$ messages to be arbitrarily corrupted~\cite{sun2023certifiably}.

\textbf{State-Action Pair Perturbations.}
State-action pair perturbations are commonly studied in backdoor settings~ \cite{yuan2024shine,bharti2022provable}, where the trigger-related behavior is learned during training but activated at test time.
During the test phase, an attacker can perturb the original state $s$ to activate the trigger and induce the agent to select an adversary-designated action~\cite{yuan2024shine}. For the sake of robustness analysis, some works impose constraints on the backdoor policy. For example, Bharti et al.~\cite{bharti2022provable} require the backdoor policy $\pi^{\dagger}$ to satisfy $L$-Lipschitz smoothness, i.e.,
$
\exists L \in \mathbb{R} \ \text{s.t.} \ \forall s,s'\in \mathcal{S}, \|\pi^{\dagger}(s)-\pi^{\dagger}(s')\|_1\leq L\|s-s'\|_2$.

\section{Taxonomy of Certified Robustness in DRL}\label{sec:taxonomy}

Certified robustness in DRL involves two fundamental questions: how to make a DRL model robust, and which properties of the model are formally certified. To systematically organize the existing literature, this section reviews certified robustness in DRL from two perspectives: the taxonomies of DRL certified robustness strategies and of DRL certified robustness criteria. First, the taxonomy of robustness strategies classifies existing methods according to the main mechanisms used to achieve and certify robustness. Second, the taxonomy of robustness criteria categorizes the resulting guarantees according to their strictness and certification targets. The two taxonomies are complementary rather than dependent on each other: the same robustness strategy may support different robustness criteria, while the same robustness criterion may be established using different robustness strategies. Together, our taxonomies provide a unified framework for understanding the assumptions, forms of guarantees, and practical applicability of existing certified robustness methods in DRL.

\subsection{Taxonomy of Certified Robustness Strategies in DRL}\label{sec:app}

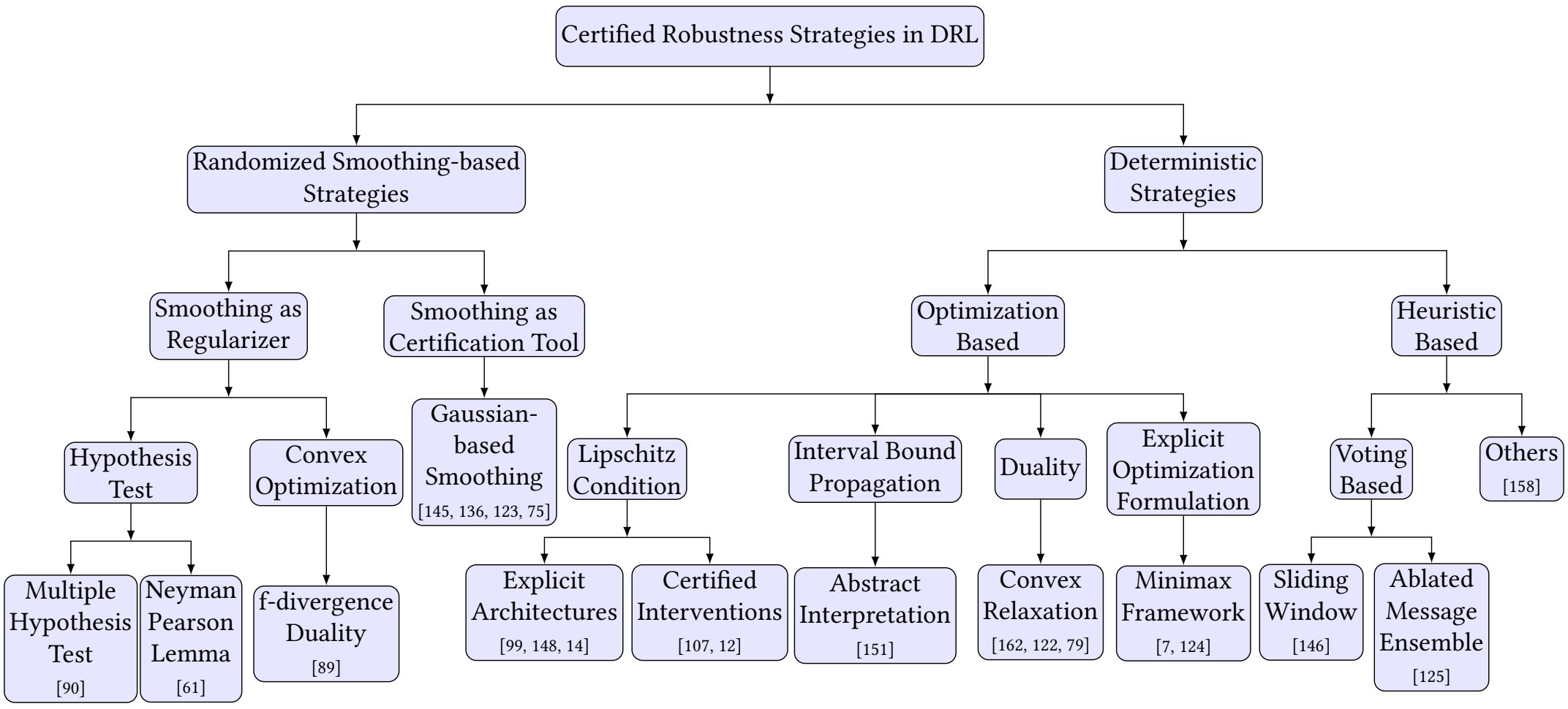
\begin{figure}[!tb]
\Description{Strategies}
\begin{center}
\begin{adjustbox}{center,scale=0.68} 
\begin{tikzpicture}[
  box/.style={
    draw,
    rounded corners,
    align=center,
    fill=blue!10,
    minimum width=1cm,
    minimum height=8mm,
    inner sep=2pt,
  },
  arr/.style={-latex}
]

\node[box] (root) {Certified Robustness Strategies in DRL};

\node[box] (sa) at ($(root.south) + (-55mm,-15mm)$) {Randomized Smoothing-based\\ Strategies};
\node[box] (nsa) at ($(root.south) + (55mm,-15mm)$) {Deterministic \\Strategies};
\draw[arr](root.south)--++(0,-5mm) coordinate (l1);
\draw[arr](l1)-|(sa.north);
\draw[arr](l1)-|(nsa.north);

\node[box] (oba) at ($(nsa.south)+(-26mm,-15mm)$) {Optimization\\ Based};
\node[box] (hb) at ($(nsa.south)+(35mm,-15mm)$) {Heuristic \\ Based};
\draw[arr](nsa.south)--++(0,-5mm) coordinate (l1);
\draw[arr](l1)-|(oba.north);
\draw[arr](l1)-|(hb.north);

\node[box] (lc) at ($(oba.south)+(-48mm,-15mm)$) {Lipschitz\\Condition};
\node[box] (ibp) at ($(oba.south)+(-15mm,-15mm)$) {Interval Bound\\ Propagation};
\node[box] (d) at ($(oba.south)+(7mm,-15mm)$) {Duality};
\node[box] (ca) at ($(oba.south)+(26mm,-15mm)$) {Explicit\\ Optimization\\ Formulation};

\draw[arr] (oba.south)--++(0,-5mm) coordinate (l1);
\draw[arr] (l1)-|(lc.north);
\draw[arr] (l1)-|(ibp.north);
\draw[arr] (l1)-|(d.north);
\draw[arr] (l1)-|(ca.north);

\node[box] (cr) at ($(d.south)+(-0mm,-15mm)$) {Convex\\Relaxation\\\scriptsize \cite{zhang2020robust,sun2022romax, lutjens2020certified}};
\draw[arr] (d.south)--(cr.north);

\node[box] (ai) at ($(ibp.south)+(-0mm,-15mm)$) {Abstract\\Interpretation\\\scriptsize\cite{yang2024certifiably}};
\draw[arr] (ibp.south)--(ai.north);

\node[box] (ea) at ($(lc.south)+(-11mm,-15mm)$) {Explicit\\Architectures\\\scriptsize\cite{nie2024improve,wu2025robust,bukharin2023robust}};
\node[box] (ci) at ($(lc.south)+(11mm,-15mm)$) {Certified\\Interventions\\\scriptsize\cite{pedley2025pruning,bharti2022provable}};
\draw[arr](lc.south)--++(0,-5mm) coordinate (l1);
\draw[arr](l1)-|(ea.north);
\draw[arr](l1)-|(ci.north);

\node[box] (mini) at ($(ca.south)+(-0mm,-13mm)$) {Minimax\\Framework\\\scriptsize\cite{banihashem2023defense, sun2024beliefenriched}};
\draw[arr](ca.south)--(mini.north);
\node[box] (os) at ($(sa.south) + (-17mm, -15mm)$) {Smoothing as \\ Regularizer};
\node[box] (sb) at ($(sa.south) + (17mm, -15mm)$) {Smoothing as\\ Certification Tool};
\draw[arr](sa.south)--++(0,-5mm) coordinate (l1);
\draw[arr](l1)-|(os.north);
\draw[arr](l1)-|(sb.north);

\node[box](vb) at ($(hb.south)+(-10mm, -15mm)$) {Voting\\ Based};
\node[box] (others) at ($(hb.south)+(10mm, -15mm)$) {Others\\\scriptsize\cite{yuan2024shine}}; 
\draw[arr](hb.south)--++(0,-5mm) coordinate (l1);
\draw[arr] (l1)-|(vb.north);
\draw[arr] (l1)-|(others.north);

\node[box] (ht) at ($(os.south)+(-13mm,-15mm)$) {Hypothesis\\Test};
\node[box] (co) at ($(os.south)+(13mm,-15mm)$) {Convex \\ Optimization};
\draw[arr](os.south)--++(0,-5mm) coordinate (l1);
\draw[arr](l1)-|(ht.north);
\draw[arr](l1)-|(co.north);

\node[box] (gn) at ($(sb.south)+(0mm, -14mm)$){Gaussian-\\based\\Smoothing\\\scriptsize\cite{wu2022crop,wang2025camp, sun2024breaking,liu2025multilevel}};
\draw[arr](sb.south)--(gn.north);

\node[box] (mht) at ($(ht.south)+(-8mm,-18mm)$){Multiple\\Hypothesis\\Test\\\scriptsize\cite{mu2023certified}};
\node[box] (npl) at ($(ht.south)+(8mm,-18mm)$){Neyman\\Pearson\\Lemma \\\scriptsize\cite{kumar2022policy}};
\draw[arr](ht.south)--++(0,-5mm) coordinate (l1);
\draw[arr](l1)-|(mht.north);
\draw[arr](l1)-|(npl.north);

\node[box] (cos) at ($(co.south)+(0mm,-17mm)$) {f-divergence \\ Duality\\ \scriptsize\cite{mu2024reward}};
\draw[arr](co.south)--(cos.north);

\node[box](sw) at ($(vb.south)+(-8mm,-15mm)$) {Sliding \\ Window\\\scriptsize\cite{wu2022copa}};
\node[box](ame) at ($(vb.south)+(8mm,-17mm)$) {Ablated \\Message\\ Ensemble\\\scriptsize\cite{sun2023certifiably}};
\draw[arr](vb.south)--++(0,-5mm) coordinate (l1);
\draw[arr](l1)-|(sw.north);
\draw[arr](l1)-|(ame.north);

\end{tikzpicture}
\end{adjustbox} 
\caption{Taxonomy of certified robustness strategies in DRL.}
\label{fig:tax_appoch}
\end{center}
\end{figure}

This section summarizes strategies used to achieve certified robustness in DRL against different types of noise mentioned in Sec.~\ref{sec:noise}.
In general, we categorize strategies into two groups, based on whether randomized smoothing is involved (this paradigm currently dominates certified robustness papers in DRL compared with other methods), randomized smoothing-based strategies and deterministic strategies, as illustrated in Fig.~\ref{fig:tax_appoch}.
This categorization is not merely descriptive but also decision-oriented: randomized smoothing-based strategies leverage stochasticity to achieve model-agnosticism and high scalability for high-dimensional inputs~\cite{wu2022crop}. In contrast, deterministic strategies operate without stochastic noise injection, providing relatively rigorous guarantees and enabling efficient inference, typically requiring strict architectural constraints~\cite{wu2022copa}.

\subsubsection{Randomized Smoothing-based Strategies}\label{sec:sa}
Randomized smoothing~\cite{cohen2019certified} was originally proposed to provide probabilistic certified robustness for classification. Given a base classifier and an input, it defines a smoothed classifier by adding Gaussian noise to the input multiple times and taking the most frequent predicted label as the final output~\cite{wu2022crop}.
Motivated by these successes, smoothing ideas have also been adapted to DRL against state perturbations~\cite{mu2024reward,wu2022crop,liu2025multilevel}, which mainly serve two roles: (1) as a regularizer during training to produce more stable policies and estimates, thereby supporting certified robustness in practice~\cite{mu2024reward}, and (2) as a main certification tool for obtaining robustness bounds by exploiting properties induced by random noise, such as Lipschitz continuity~\cite{wu2022crop} or differential privacy (DP)~\cite{liu2025multilevel}.

Under the unified formulation in Eq.~\eqref{eq:unified_certified_objective}, randomized smoothing-based strategies instantiate $x$ as a state or training dataset, and define $\mathcal{B}(x,\epsilon)$ using a norm or poisoning budget~\cite{wu2022crop,liu2025multilevel}. Depending on the certified property, $\mathcal{F}$ is instantiated as a Q-value or a cumulative reward, whose behavior over the admissible perturbation set is bounded using properties induced by randomized smoothing~\cite{wu2022copa,liu2025multilevel}.

\paragraph{\textbf{Smoothing as Regularizer}}
One line of work employs randomized smoothing primarily as a regularizer~\cite{mu2023certified,kumar2022policy,mu2024reward}, which smooths the policy or observations to stabilize gradients and influence measures, reduce statistical variance, and yield an analyzable object for subsequent certification.
This role of smoothing leads to two different certification routes, depending on the practical certification scenario.
When the goal is to provide a statistical guarantee, such as evaluating Unmanned Aerial Vehicle (UAV) coordination~\cite{alkahtani2026explainable,mu2023certified}, the final certificate is usually derived through hypothesis testing.
In contrast, when the goal is to obtain a direct worst-case lower bound for safety-critical awareness, such as in autonomous driving~\cite{he2024toward}, the certification problem is formulated as a worst-case optimization problem and addressed through convex optimization~\cite{mu2024reward}.
Thus, although smoothing plays the same role of producing a more stable and analyzable object, the final form of the certificate depends on whether the application requires a statistical guarantee or a direct worst-case performance bound.

\paragraph{Hypothesis Testing.}
Hypothesis testing provides a statistical framework for determining, from sampled observations, whether there is sufficient evidence to reject a null hypothesis~\cite{casella2024statistical}. Its applications to certified robustness follow two main templates: \emph{multiple-testing certification}, which simultaneously evaluates
robustness across multiple agents~\cite{mu2023certified}, and \emph{single-test certification},
which evaluates one robustness event at a time~\cite{kumar2022policy}.

Mu et al.~\cite{mu2023certified} instantiate the multiple-testing template in cooperative multi-agent reinforcement learning, where simultaneously certifying all agents creates a multiplicity problem. For each agent $i$, they test
$
H_{0,i}:p_i<0.5
\,\text{against}\,
H_{1,i}:p_i\geq0.5,
$
where
$
p_i
=
\Pr\!\left[
\widetilde{\pi}_i(o_i)=a_i^m
\right]
$
is the probability that the smoothed policy, given agent $i$'s local observation $o_i$, selects its most frequent action $a_i^m$. They compute a one-sided binomial-test $p$-value for each agent, adjust it using an agent-importance factor, and apply the Benjamini-Hochberg procedure to control the selective false discovery rate. This produces a certified-agent set $I_{\mathrm{cert}}$, from which the per-state system radius is computed as
$
\rho(s)
=
\min_{i\in I_{\mathrm{cert}}}
\rho_i(s).
$
A subsequent tree-search procedure uses these per-agent certificates to derive a lower bound on the global team reward.

Kumar et al.~\cite{kumar2022policy} instantiate the single-test template to certify cumulative reward under adaptive observation perturbations. Their theoretical foundation is the Neyman-Pearson lemma~\cite{neyman1992problem}, which states that the likelihood-ratio test is the most powerful test of two simple hypotheses at a fixed significance level. In randomized smoothing, this lemma characterizes the worst-case change in the probability of a smoothed prediction under a bounded perturbation~\cite{cohen2019certified}. Kumar et al.~\cite{kumar2022policy} extend it to adaptive sequential settings and inject Gaussian noise into the policy observation at every time step. For a candidate reward threshold $c$, they define the binary event
$
h_c(\tau)=\mathbbm{1}\!\left\{J(\tau)\geq c\right\},
$
thereby converting the question of whether the cumulative reward exceeds $c$ into a binary testing problem. Monte Carlo rollouts estimate the probability of this event under the smoothed policy, and the adaptive Neyman-Pearson lemma lower-bounds the corresponding probability under any norm-bounded adaptive attack. Applying this procedure across reward thresholds yields a certified lower bound on the cumulative reward.

\paragraph{Convex Optimization.}
Convex optimization certifies robustness by reformulating an intractable optimization over perturbation-induced trajectory distributions as a finite-dimensional convex dual problem. Mu et al.~\cite{mu2024reward} apply this method to certify the mean cumulative reward of a smoothed policy under adaptive state-observation perturbations. Let $P_{\mathrm{nom}}$ denote the nominal trajectory distribution induced by the policy with Gaussian noise injected into its observations, and let $P_{\mathrm{adv}}$ denote a trajectory distribution induced by an admissible adversary. They relax the perturbation-induced uncertainty set to an $f$-divergence ball
$\mathcal{B}_f(P_{\mathrm{nom}},\epsilon_D)=\left\{P_{\mathrm{adv}}:D_f(P_{\mathrm{adv}}\|P_{\mathrm{nom}})\leq\epsilon_D\right\}.$
Using $f$-divergence duality~\cite{csiszar1967information} and the generalized Donsker-Varadhan variational formula~\cite{ben2007old}, the worst-case expected return is transformed as
\[
\min\limits_{P_{\mathrm{adv}}\in\mathcal{B}_f(P_{\mathrm{nom}},\epsilon_D)}\mathbb{E}_{\tau\sim P_{\mathrm{adv}}}[J(\tau)]=\max\limits_{\nu_f>0,\,\eta\in\mathbb{R}}\left\{\nu_f\left[\eta-\mathbb{E}_{\tau\sim P_{\mathrm{nom}}}\left[f^*\left(\eta+\epsilon_D-\frac{J(\tau)}{\nu_f}\right)\right]\right]\right\},
\]
where $f^*(x)=\sup_{y>0}\{xy-f(y)\}$ is the convex conjugate of $f$. The expectation under $P_{\mathrm{nom}}$ is estimated from Gaussian-smoothed trajectories, and the sampling error is controlled through a concentration bound, yielding a high-confidence certified lower bound on the mean cumulative reward.

\paragraph{Summary of Smoothing as Regularizer}
Smoothing as a regularizer~\cite{mu2023certified,kumar2022policy,mu2024reward} supports two certification routes.
Hypothesis testing~\cite{mu2023certified,kumar2022policy} converts samples from the smoothed object into probabilistic guarantees, whereas convex optimization~\cite{mu2024reward} uses the smoothed objective to derive a direct worst-case performance bound. The certification route is therefore determined by whether the application requires statistical confidence or a worst-case guarantee.

\paragraph{\textbf{Smoothing as Certification Tool}} 
Existing smoothing-based certification strategies follow two main templates. 
The first adds Gaussian noise to test-time states and exploits the Lipschitz continuity of the smoothed action value function to derive a certified radius from the action gap~\cite{wu2022crop,wang2025camp,sun2024breaking}. 
The second uses differential-privacy-based randomized training to bound changes in model outputs caused by training-time data poisoning, thereby certifying per-state actions or cumulative rewards~\cite{liu2025multilevel}. 
Despite targeting different perturbation stages, both templates introduce controlled randomness to characterize how perturbations affect model outputs. 
Once this relationship is established, it can be converted into a certified perturbation budget under which a desired property, such as the selected action or cumulative reward, is guaranteed to be preserved~\cite{liu2025multilevel,salman2019provably}.

Wu et al.~\cite{wu2022crop} provide a representative example of the first template.
Given a Q-network $Q_{\theta}$, they define the smoothed action value function as
$
\widetilde{Q}_{\theta}(s,a)
=
\mathbb{E}_{\xi\sim\mathcal{N}(0,\sigma^2 I_{d_s})}
\left[
Q_{\theta}(s+\xi,a)
\right],
$
where $d_s$ is the dimension of the state and $Q_{\theta}(s,a)$ denotes the action value produced by the Q-network for state $s$ and action $a$.
Gaussian smoothing induces Lipschitz continuity for each fixed action $a$, thereby bounding how much the smoothed action value can change under an input perturbation.
Specifically, for all actions $a$, we have
$
\left|
\widetilde{Q}_{\theta}(s+\delta,a)
-
\widetilde{Q}_{\theta}(s,a)
\right|
\leq
L\|\delta\|_2.
$
Let $a^*=\arg\max_a\widetilde{Q}_{\theta}(s,a)$ denote the optimal action at the unperturbed state.
For any alternative action $a$, we have
\[
\widetilde{Q}_{\theta}(s+\delta,a^*)
-
\widetilde{Q}_{\theta}(s+\delta,a)
\geq
\widetilde{Q}_{\theta}(s,a^*)
-
\widetilde{Q}_{\theta}(s,a)
-
2L\|\delta\|_2.
\]
Therefore, if the original action gap satisfies
$
\widetilde{Q}_{\theta}(s,a^*)
-
\widetilde{Q}_{\theta}(s,a)
>
2L\|\delta\|_2,
$
the same optimal action $a^*$ remains unchanged under the perturbation.
Hence, the action gap and the Lipschitz constant jointly determine a certified radius within which no admissible state perturbation can alter the selected action.

Liu et al.~\cite{liu2025multilevel} provide a representative example of the second template. Their method adds Gaussian noise to the gradients during training to certify robustness against training-time data poisoning. Specifically, the noisy gradient is defined as
$
\widetilde{\nabla \mathcal{L}}
=
\overline{\nabla \mathcal{L}}
+
\mathcal{N}(0,\sigma^2 C^2 I),
$
where $\overline{\nabla \mathcal{L}}$ denotes the clipped gradient and $C$ is the clipping threshold. This randomized training procedure ensures that the training algorithm
$\mathsf{Alg}$ satisfies $(\epsilon_{\mathrm{dp}},\delta_{\mathrm{dp}})$-differential privacy:
\[
\Pr[\mathsf{Alg}(\mathcal{D})\in\mathcal{O}]
\leq
e^{\epsilon_{\mathrm{dp}}}
\Pr[\mathsf{Alg}(\widetilde{\mathcal{D}})\in\mathcal{O}]
+
\delta_{\mathrm{dp}},
\]
for any output event $\mathcal{O}$, where $\mathsf{Alg}$ maps a training dataset to a learned Q-network $Q_\theta$, and $\mathcal{D}$ and $\widetilde{\mathcal{D}}$ are neighboring clean and perturbed training datasets, respectively.
Based on this guarantee, the change in the inferred action score under dataset poisoning can be bounded. For $s\in\mathcal{S}$ and $a\in\mathcal{A}$, the inferred score is defined as
$
I_a(s,\mathcal{D})
=
\Pr_{Q_\theta\sim\mathsf{Alg}(\mathcal{D})}
\left[
a=\arg\max_{a'\in\mathcal{A}}Q_\theta(s,a')
\right].
$
Under the perturbed dataset, this score satisfies
\[
F_{\epsilon_{\mathrm{dp}},\delta_{\mathrm{dp}}}^{-1}
\left(I_a(s,\mathcal{D})\right)
\leq
I_a(s,\widetilde{\mathcal{D}})
\leq
F_{\epsilon_{\mathrm{dp}},\delta_{\mathrm{dp}}}
\left(I_a(s,\mathcal{D})\right),
\]
where
$
F_{\epsilon_{\mathrm{dp}},\delta_{\mathrm{dp}}}(x)
=
e^{\epsilon_{\mathrm{dp}}}x+\delta_{\mathrm{dp}}.
$
Therefore, the optimal action $a^*$ is certified to remain unchanged if
$
F_{\epsilon_{\mathrm{dp}},\delta_{\mathrm{dp}}}^{-1}
\left(I_{a^*}(s,\mathcal{D})\right)
>
\max_{a\neq a^*}
F_{\epsilon_{\mathrm{dp}},\delta_{\mathrm{dp}}}
\left(I_a(s,\mathcal{D})\right).
$

The remaining methods can be viewed as variations of Wu et al.~\cite{wu2022crop} along two main axes: how smoothing is used during learning and what output or action space is certified. Wang et al.~\cite{wang2025camp} retain the smoothed Q-value formulation and discrete action setting of Wu et al.~\cite{wu2022crop}, but further use the certified radius as an optimization objective during policy training. Sun et al.~\cite{sun2024breaking} extend the framework from discrete to both discrete and continuous action spaces. They also replace direct Q-value smoothing with hard action smoothing,
$
\widetilde{Q}_{h,\theta}(s,a)
=
\mathbb{E}_{\xi}
[
Q_{h,\theta}(s+\xi,a)
],
$
where
$
Q_{h,\theta}(s,a)
=
\mathbbm{1}\!\left\{a=\arg\max_{a'}Q_{\theta}(s,a')\right\}.
$
This binary formulation naturally bounds the smoothed output within $[0,1]$, reducing its dependence on the scale of the original Q-values and simplifying the certification process.

\paragraph{Summary of Smoothing as Certification Tool} Randomized smoothing functions as a certification tool that converts the unpredictable threat of noise into a computably certifiable radius. Within this radius, the agent's performance and decisions are mathematically guaranteed to remain unchanged, which meets the requirements for certified robustness.

\begin{discussionbox}
\paragraph{\textbf{Discussion for Randomized Smoothing-based Strategies}}
Taken together, the two roles of randomized smoothing reflect a trade-off between certification scalability and certificate tightness. When the certification target is long-horizon or distributional, smoothing is usually  used as a regularizer to stabilize policies, observations, or trajectory distributions. The final certificate is then derived through additional statistical or optimization methods, which can improve certificate tightness but are usually more scenario-specific. In contrast, when the policy network is treated as a general black-box model, smoothing can directly serve as the certification tool. The robustness induced by random noise can then be used to bound the effect of perturbations, making the method scalable to general networks and existing policies. However, such certificates may become conservative in long-horizon or multi-agent settings.
\end{discussionbox}

\subsubsection{Deterministic Strategies}
Beyond state randomized smoothing, deterministic strategies are preferred for certifying robustness against reward~\cite{banihashem2023defense} and trajectory~\cite{wu2022copa} perturbations due to limited effectiveness of randomized smoothing-based strategies. 
We categorize deterministic strategies  into \textit{optimization-based} methods and \textit{heuristic-based} methods according to whether the certificate is derived from an explicit worst-case optimization formulation or from data-dependent structural aggregation. 
When certification does not rely on an offline training dataset, \textit{optimization-based} methods are more suitable as they derive certificates from analytically certifiable properties, such as Lipschitz continuity or convex relaxations~\cite{banihashem2023defense,wu2022crop,mu2024reward}.
In contrast, when an offline training dataset is available, \textit{heuristic-based} methods can construct certified decision sources through partitioning, ablation, or aggregation~\cite{wu2022copa,sun2023certifiably}.

Under the unified formulation in Eq.~\eqref{eq:unified_certified_objective}, deterministic strategies instantiate $x$ as a state, message, reward function, or training dataset, while $\mathcal{B}(x,\epsilon)$ is defined by a norm, poisoning budget, or feasible adversarial set~\cite{lutjens2020certified,sun2023certifiably,banihashem2023defense,wu2022copa}. Depending on the certified property, $\mathcal{F}$ represents a Q-value, cumulative reward, or voting score~\cite{lutjens2020certified,zhang2020robust,wu2022copa}. Optimization-based methods directly solve, relax, or analytically bound the worst-case objective over $\mathcal{B}(x,\epsilon)$~\cite{banihashem2023defense,yang2024certifiably}, whereas heuristic-based methods use structural redundancy to prove that the action maximizing $\mathcal{F}$ remains unchanged under all admissible perturbations~\cite{wu2022copa,sun2023certifiably}.

\paragraph{\textbf{Optimization-based Strategies}}
While convex optimization techniques have been employed in randomized smoothing frameworks (e.g., Mu et al.~\cite{mu2024reward}) to analyze randomized policies, the methods discussed here adopt a direct certification paradigm. 
Instead of relying on noise injection to induce smoothness, these strategies rely on rigorous mathematical programming and structural analysis to explicitly bound worst-case performance without stochastic approximation. 
Based on how robustness certificates are derived, existing optimization-based methods~\cite{nie2024improve,wu2025robust,bukharin2023robust,pedley2025pruning,bharti2022provable,yang2024certifiably,zhang2020robust,sun2022romax,lutjens2020certified,banihashem2023defense,sun2024beliefenriched} can be broadly grouped into Lipschitz condition-based methods, interval bound propagation, duality-based methods, and explicit optimization formulation.

\paragraph{Lipschitz Condition.} Similar to the certification logic established in 
randomized smoothing  
(Sec.~\ref{sec:sa}), Lipschitz-based strategies~\cite{nie2024improve,wu2025robust,bukharin2023robust,pedley2025pruning,bharti2022provable} certify robustness by ensuring that the worst-case output deviation does not exceed the margin between the optimal action $a^*$ and any suboptimal action $a$. However, distinct from smoothing strategies that induce smoothness stochastically via noise injection, Lipschitz-based strategies strictly enforce or optimize a deterministic global Lipschitz constant $L$ through architectural constraints~\cite{nie2024improve,wu2025robust,bukharin2023robust} or structural interventions~\cite{pedley2025pruning,bharti2022provable}. Consequently, the certification condition relies on the same inequality derived previously: stability is guaranteed as long as the nominal action gap satisfies $g(s,a^*) - g(s,a) > 2L\epsilon$, where $g(s,a)$ denotes the relevant action score and $L$ is now the Lipschitz constant of the network. Current research applies this logic through two distinct paradigms: explicit architectures and certified interventions. The former directly derives robustness guarantees from explicit Lipschitz properties of the policy, network, or environment~\cite{nie2024improve,wu2025robust,bukharin2023robust}, whereas the latter uses Lipschitz continuity as one of the conditions for establishing guarantees on interventions~\cite{pedley2025pruning,bharti2022provable}.

Existing strategies of explicit architectures~\cite{nie2024improve,wu2025robust,bukharin2023robust} differ in the level at which Lipschitz continuity is enforced, leading to three categories: architecture-level, layer-level, and objective-level control.
\begin{itemize}
    \item \textbf{Architecture-level control.}
    Nie et al.~\cite{nie2024improve} propose SortRL, which applies the SortNet architecture~\cite{zhang2022rethinking} to the Q-value function. Its sorting operation is inherently $1$-Lipschitz under the $\ell_\infty$ norm. By constructing the entire policy network from components with controlled Lipschitz constants, SortRL obtains a structural upper bound on the global Lipschitz constant. This bound can then be substituted into the action-gap condition $g(s,a^*)-g(s,a)>2L\epsilon$ to compute a certified perturbation radius.

    \item \textbf{Layer-level control.}
    Wu et al.~\cite{wu2025robust} introduce the LipsNet architecture for
    robust behavior cloning. Rather than relying on an intrinsically
    Lipschitz network operation, LipsNet applies weight normalization to
    control the $\ell_\infty$-induced matrix norm of each network layer.
    Since the global Lipschitz constant is bounded by the composition of
    the layer-wise constants, this design yields an explicit upper bound
    on policy sensitivity and the resulting performance degradation under
    bounded state perturbations.

    \item \textbf{Objective-level control.}
    Bukharin et al.~\cite{bukharin2023robust} propose ERNIE, which promotes policy Lipschitz continuity through the training objective. ERNIE adds an adversarial regularizer that minimizes the worst-case discrepancy between policy outputs under clean and perturbed states:
    $\mathcal{R}_{\pi}(s;\theta)=\max_{\|\delta\|_p\leq\epsilon}D_{\mathrm{disc}}\big(\pi_{\theta}(s+\delta),\pi_{\theta}(s)\big),$ where $D_{\mathrm{disc}}$ denotes the chosen policy-output discrepancy. Minimizing this term encourages the learned policy to remain locally smooth with respect to its observations, rather than directly bounding the Lipschitz constant through the network architecture or layer norms.
\end{itemize}

Certified interventions~\cite{pedley2025pruning,bharti2022provable} directly or indirectly modify an existing policy and use Lipschitz properties to certify the resulting behavior. Here, an intervention refers to a deliberate operation performed at different structural levels of a DRL system, such as the policy network~\cite{pedley2025pruning} or its inputs~\cite{bharti2022provable}. Existing methods can be broadly categorized into internal interventions that modify policy parameters and external interventions that operate on policy inputs.
\begin{itemize}
    \item \textbf{Internal intervention.}
    Pedley et al.~\cite{pedley2025pruning} study element-wise pruning of an existing neural network and show that removing network weights acts as a monotone regularizer on a surrogate Lipschitz bound. Specifically, pruning reduces the network sensitivity $L$. Since a certified perturbation radius is determined by $\rho(s)=\frac{g(s,a^*)-g(s,a)}{2L},$ decreasing $L$ directly enlarges the certified radius without constructing a new policy architecture.

    \item \textbf{External intervention.}
    Bharti et al.~\cite{bharti2022provable} address backdoor policies through subspace sanitization. Assuming that the backdoored policy has a finite Lipschitz constant, they estimate a safe subspace using Singular Value Decomposition (SVD) and project potentially triggered states onto this subspace. Unlike pruning used in \cite{pedley2025pruning}, this intervention does not modify the network parameters or reduce $L$. Instead, it reduces the effective perturbation magnitude $\epsilon_{\mathrm{eff}}$, making it easier to preserve a positive action gap, i.e., $Q^\pi(s_{\mathrm{proj}},a^*)-Q^\pi(s_{\mathrm{proj}},a)> 0.$
\end{itemize}

\paragraph{Interval Bound Propagation.}
Interval Bound Propagation (IBP)~\cite{wang2022on} certifies robustness by assigning a lower and an upper bound to each input dimension and propagating these bounds through the neural network layer by layer to obtain bounds on every intermediate activation and output. 
Compared with tighter linear relaxations, IBP generally produces looser bounds but has lower computational cost~\cite{zhang2020robust}. Yang et al.~\cite{yang2024certifiably} propose CAROL, which applies IBP to certify robustness in DRL.
By abstracting the state space into hyperintervals (referred to as the `box domain'), this strategy efficiently calculates the worst-case bound by propagating perturbation intervals through a learned Gaussian probabilistic dynamics model. To make this intensive bound computation feasible within the iterative training loop, CAROL employs a single neural network outputting diagonal covariances instead of the computationally expensive ensembles typically used in standard model-based methods. This design enables the agent to compute a certified lower bound on the worst-case cumulative reward across an entire episode, rather than limiting the certification to a single step. Although IBP typically introduces larger over-approximation errors compared to complex linear relaxations, its computational efficiency makes it feasible to perform certification over continuous state spaces.

\paragraph{Duality-Based Strategies.}
Duality-based strategies certify robustness by relaxing the intractable verification of non-convex neural networks into a tractable convex optimization problem. Given a state $s$, a perturbation set $\mathcal{B}_\infty(s,\epsilon)$, and a neural network $f_\theta(x)$, robustness verification requires solving the worst-case output minimization problem:
$p^*=\min_{s'\in\mathcal{B}_\infty(s,\epsilon)}f_\theta(s')$.
Due to the non-convexity introduced by nonlinear activation functions, this optimization problem is generally difficult to solve directly~\cite{sun2022romax}. Convex relaxation therefore replaces the nonlinear activations with linear bounds. 
Lagrangian duality then yields $d^*=\max_{\lambda_{\mathrm{dual}}\geq 0}g_{\mathrm{dual}}(\lambda_{\mathrm{dual}})$. By weak duality, $f_\theta(s')\geq d^*$ for all $s'\in\mathcal{B}_\infty(s,\epsilon)$. Thus, $d^*$ provides a certified lower bound on the worst-case network output under bounded perturbations. Existing works~\cite{zhang2020robust,sun2022romax,lutjens2020certified} instantiate this framework in two main templates according to when the relaxed bound is used: training-time robust regularization and test-time certified action selection.

Zhang et al.~\cite{zhang2020robust} propose the SA-MDP framework, which provides a representative example of the training-time template. They introduce a state-adversarial policy regularizer that penalizes the worst-case discrepancy between the policy outputs at a clean state and its perturbed counterpart. Specifically, for each state $s$, the regularizer maximizes the KL divergence over all admissible perturbations:
$\mathcal{R}_{\mathrm{PPO}}(\theta)=\sum_{s\in\mathcal{D}_s}\max_{\widetilde{s}\in\mathcal{B}_p(s,\epsilon)}D_{\mathrm{KL}}\big(\pi_\theta(\cdot\mid s)\|\pi_\theta(\cdot\mid \widetilde{s})\big).$
Since the inner maximization is difficult to solve exactly, convex relaxation is used to compute a certified upper bound $\overline{\mathcal{R}}_{\mathrm{PPO}}(\theta)$. This bound is then added to the PPO training objective as a regularization term:
$\mathcal{L}_{\mathrm{SA\text{-}PPO}}(\theta)=\mathcal{L}_{\mathrm{PPO}}(\theta)+\kappa_{\mathrm{PPO}}\overline{\mathcal{R}}_{\mathrm{PPO}}(\theta),$
where $\mathcal{D}_s$ denotes the sampled states and $\kappa_{\mathrm{PPO}}$ controls the trade-off between policy optimization and robustness. Minimizing this objective encourages the policy to produce similar action distributions for clean and perturbed observations. Sun et al.~\cite{sun2022romax} extend this training-time convex-relaxation framework to multi-agent interactions by bounding the worst-case influence of other agents during policy learning.

L\"utjens et al.~\cite{lutjens2020certified} propose CARRL, which provides a representative example of the test-time template. Given a trained Q-network, they apply convex relaxation at test time to compute, for each action $a\in\mathcal{A}$, a certified lower bound on its state-action value over all admissible perturbed observations:
$\underline{Q}_{\theta}(s,a)\leq\min_{s'\in\mathcal{B}_{\infty}(s,\epsilon)}Q_{\theta}(s',a).$
The agent then selects the action with the largest certified lower bound,
$a^*=\arg\max_{a\in\mathcal{A}}\underline{Q}_{\theta}(s,a).$
Thus, rather than retraining the policy, the method performs certified action selection during execution by choosing the action with the highest guaranteed value under the worst-case state perturbation.

\paragraph{Explicit Optimization Formulation.}
An explicit optimization formulation explicitly characterizes the adversary's feasible choices and optimizes the policy against the resulting worst case. A general formulation is
$
    \pi^{*}
    =
    \arg\max_{\pi}
    \min_{\widetilde{x}\in\mathcal{B}(x,\epsilon)}
    \mathcal{F}(\pi;\widetilde{x}),
$
where $\mathcal{B}(x,\epsilon)$ specifies the admissible perturbation set and $\mathcal{F}(\pi;\widetilde{x})$ denotes the policy's performance under the perturbed component. By optimizing against the worst admissible realization, the resulting policy provides a performance guarantee under the assumed threat model. According to when the perturbation occurs, existing methods mainly address two settings: \emph{training-time reward poisoning} and \emph{test-time state perturbations}.

For training-time reward poisoning, Banihashem et al.~\cite{banihashem2023defense} consider a minimum-cost targeted attacker that modifies the true reward function $R$ into a poisoned reward function $\widetilde{R}$, such that a target policy $\pi^\dagger$ becomes uniquely optimal by a margin $\kappa>0$:
\[
    \widetilde{R}
    =
    \arg\min_{R'}
    \left\|R'-R\right\|_2\,\,
    \text{s.t.}\,\,
    J(\pi^\dagger;R')
    \geq
    J(\pi;R')+\kappa,
    \forall \pi\neq\pi^\dagger.
\]
Given only $\widetilde{R}$, the defender identifies the reward functions that could have produced the observed poisoning under this attack model and maximizes its worst-case return over these plausible true rewards. Specifically, let $\psi^\pi$ denote the discounted state-action occupancy measure of policy $\pi$, let $\Psi$ denote the set of feasible occupancy measures, and define
$
    \Theta^\kappa
    =
    \left\{
        (s,a):
        J(\pi^\dagger;\widetilde{R})
        -
        J(\pi^\dagger\{s;a\};\widetilde{R})
        =
        \kappa
    \right\},
$
where $\pi^\dagger\{s;a\}$ differs from $\pi^\dagger$ only by selecting action $a$ at state $s$. The defender then solves
\[
    \psi_D
    =
    \arg\max_{\psi\in\Psi} \left\langle\psi,\widetilde{R}\right\rangle  
    \text{s.t.}
    \left\langle
        \psi^{\pi^\dagger\{s;a\}}
        -
        \psi^{\pi^\dagger},
        \psi
    \right\rangle
    \geq 0,
    \forall (s,a)\in\Theta^\kappa.
\]
The defense policy is recovered from $\psi_D$ as
$
    \pi_D(a\mid s)
    =
    \frac{\psi_D(s,a)}
    {\sum_{a'\in\mathcal{A}}\psi_D(s,a')},
$
and satisfies
$
    J(\pi_D;R)
    \geq
    J(\pi_D;\widetilde{R}),
$
providing a certified lower bound on its return under the unknown true reward.

For test-time state perturbations, Sun et al.~\cite{sun2024beliefenriched} formulate the interaction as a two-player Stackelberg Markov game with asymmetric observations, where the attacker observes the true state while the agent observes only its perturbed version. Their pessimistic Q-learning strategy considers all possible true states consistent with the perturbed observation and selects the action with the highest worst-case Q-value. This pessimistic principle is applied during both Q-network training and test-time action selection, while belief inference and state purification are used to reduce uncertainty about the true state. Under Lipschitz continuity assumptions on the reward and transition functions, the resulting performance loss relative to the optimal policy in the unperturbed environment is theoretically bounded.

\paragraph{Summary of Optimization-based Strategies}
Optimization-based strategies~\cite{nie2024improve,wu2025robust,bukharin2023robust,pedley2025pruning,bharti2022provable,yang2024certifiably,zhang2020robust,sun2022romax,lutjens2020certified,banihashem2023defense,sun2024beliefenriched} differ primarily in their underlying assumptions about the system being certified.
Lipschitz-based strategies rely on bounded sensitivity of the policy, value function, or environment;
IBP assumes that perturbation effects can be efficiently propagated as interval bounds;
duality-based strategies assume that the original verification problem can be tightly relaxed into a tractable optimization problem;
and explicit optimization formulation explicitly assumes that the worst-case perturbation or adversarial behavior can be characterized within a minimax framework.
These assumptions determine not only the form of the resulting certificate, but also the applicability, computational cost, and scalability of each method.

\paragraph{\textbf{Heuristic-based Strategies.}}
Compared with the aforementioned optimization-based strategies that encode robustness through explicit mathematical formulations or worst-case constructions, 
heuristic-based methods exploit available local data to construct robustness strategies. For example, local data can be partitioned into multiple subsets to train independent policies, whose decisions are then aggregated to provide redundancy against perturbations.
A representative class within this category is voting-based methods, which seek certified robustness by aggregating multiple decisions to establish a majority consensus. 
Other strategies, such as SHINE~\cite{yuan2024shine}, employ heuristic strategies primarily for robustness enhancement, while their formal robustness guarantees are established through separate theoretical analysis; we therefore categorize them as `Others'.

\paragraph{Voting-based Strategies.}
Voting-based methods certify robustness by exploiting redundancy among multiple decisions, treating the outputs of base policies or input subsets as individual `votes'~\cite{wu2022copa,sun2023certifiably}. These methods follow two aggregation templates: \emph{temporal aggregation} and \emph{spatial aggregation}. Temporal aggregation primarily combines votes across recent states, whereas spatial aggregation combines contemporaneous votes from multiple policies or input subsets at the same decision step. 

Wu et al.~\cite{wu2022copa} propose COPA, which primarily instantiates the temporal-aggregation template to defend against trajectory poisoning. COPA deterministically partitions the offline dataset $\mathcal{D}$ and independently trains a subpolicy on each partition, and introduces three policy aggregation protocols: PARL, TPARL, and DPARL. PARL aggregates the subpolicies' votes only at the current state; TPARL combines their votes across a fixed window of recent states to enlarge the vote margin; and DPARL dynamically selects the temporal window according to the average vote margin. For each state $s_t$, COPA computes a threshold $K_t^{\mathrm{cert}}$ such that the selected action remains unchanged when at most $K_t^{\mathrm{cert}}$ training trajectories are modified. By incorporating votes from adjacent states, temporal aggregation can increase $K_t^{\mathrm{cert}}$, particularly at bottleneck states where the current-state vote margin is small.

Sun et al.~\cite{sun2023certifiably} propose the Ablated Message Ensemble (AME), which instantiates spatial aggregation to defend against message perturbations.
During training, a message-ablation policy learns to make decisions from subsets of $k$ messages. During execution, AME applies this policy to multiple message subsets at the same time step and aggregates their outputs through majority voting for discrete actions or an element-wise median for continuous actions. For discrete actions, the output is certified to belong to the benign action set when the winning vote count exceeds the number of subsets that may contain corrupted messages. For continuous actions, when purely benign subsets form a majority, the median output is certified to remain within the range of the actions produced by benign subsets.

\paragraph{Others.}
Yuan et al.~\cite{yuan2024shine} propose SHINE, an explanation-guided method for shielding backdoored policies. SHINE consists of two steps. First, it identifies critical states associated with backdoor activation from collected trajectories and extracts their common features to identify the backdoor trigger. Second, it retrains the policy based on the identified trigger while using a KL-divergence constraint to limit performance degradation in the clean environment.

\paragraph{Summary of Heuristic-based Strategies.} Heuristic-based strategies typically treat the underlying policy as a black box and provide architectural frameworks for certification. A representative work is the aggregation framework, where voting-based methods exploit the redundancy of majority voting (i.e., the vote margin between the top action and the runner-up) to keep the final decision unsubverted under perturbations. This redundancy depends on the number of perturbed voting sources (e.g., agents or sampled communication messages). The certificate is obtained by finding the largest number of perturbed sources such that the redundancy remains positive, thereby guaranteeing that the aggregated action stays unchanged.

\begin{discussionbox}
\textbf{\textit{Discussion for Deterministic Strategies.}}
Optimization-based and heuristic-based strategies make different trade-offs between certificate tightness and scalability. Optimization-based strategies derive worst-case bounds and can provide tighter certificates under suitable structural assumptions, but usually require costly optimization, access to model internals, and analytically tractable properties. Heuristic-based strategies instead construct certificates from structural redundancy, such as partitioning or voting, making them generally more scalable and less dependent on the underlying policy network. However, their certificates may become loose or vacuous when decision margins or redundant sources are insufficient, or when failures are correlated.
\end{discussionbox}

\subsubsection{Overview for Taxonomy of Certified Robustness Strategies in DRL}
Overall, the choice between randomized smoothing-based and deterministic strategies reflects a trade-off between generality and efficiency. 
Randomized smoothing-based strategies are more general as they can be applied to existing DRL policies in a model-agnostic manner, but they usually require repeated sampling and statistical estimation during certification. In contrast, deterministic strategies can be more efficient once their required assumptions are satisfied, such as Lipschitz conditions. However, these assumptions are usually scenario-dependent and tied to specific environments, network structures, or perturbation models, which limits their generality.

\subsection{Taxonomy of Certified Robustness Criteria in DRL} \label{sec:criteria}
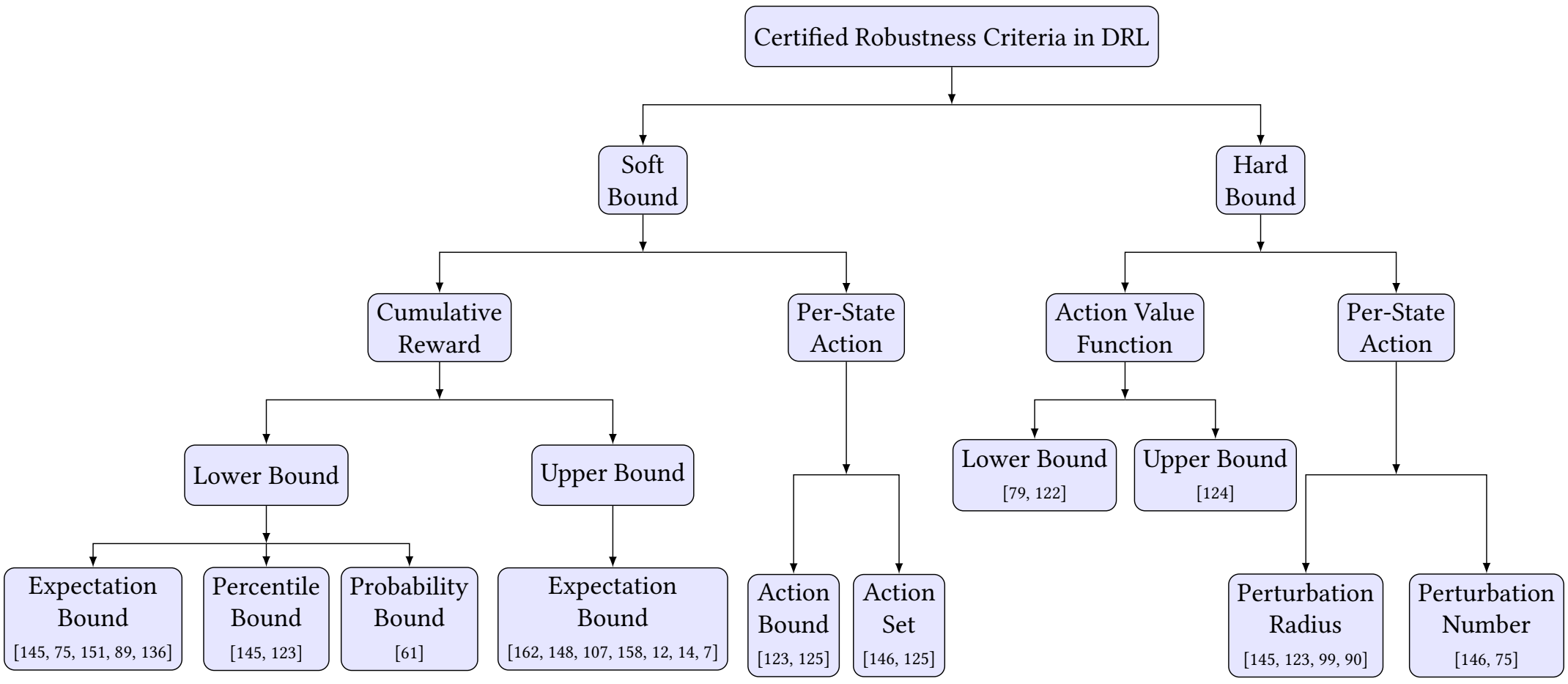
\begin{figure}[!bt]
\Description{Bounds}
\begin{center}

\begin{adjustbox}{center,scale=0.68}     
\begin{tikzpicture}[
  box/.style={
    draw,
    rounded corners,
    align=center,
    fill=blue!10,
    minimum width=1cm,
    minimum height=8mm,
  },
  arr/.style={-latex}
]
\node[box] (root) {Certified Robustness Criteria in DRL};
\node[box] (sb) at ($(root.south)+(-41mm,-15mm)$){Soft\\Bound};
\node[box] (hb) at ($(root.south)+(41mm,-15mm)$){Hard\\Bound};
\draw[arr](root.south)--++(0,-5mm) coordinate (l1);
\draw[arr](l1.south)-|(sb.north);
\draw[arr](l1.south)-|(hb.north);

\node[box](cr)at($(sb.south)+(-27mm,-15mm)$){Cumulative\\Reward};
\node[box](psa)at($(sb.south)+(27mm,-15mm)$){Per-State\\Action};
\draw[arr](sb.south)--++(0,-5mm) coordinate (l1);
\draw[arr](l1.south)-|(cr.north);
\draw[arr](l1.south)-|(psa.north);

\node[box](avf) at ($(hb.south)+(-18mm,-15mm)$) {Action Value\\Function};
\node[box](psa2) at ($(hb.south)+(18mm,-15mm)$) {Per-State\\Action};
\draw[arr](hb.south)--++(0,-5mm) coordinate (l1);
\draw[arr](l1.south)-|(avf.north);
\draw[arr](l1.south)-|(psa2.north);

\node[box](wc) at ($(cr.south)+(-23mm,-15mm)$) {Lower Bound};
\node[box](rb) at ($(cr.south)+(23mm,-15mm)$) {Upper Bound};
\draw[arr](cr.south)--++(0,-5mm) coordinate (l1);
\draw[arr](l1.south)-|(wc.north);
\draw[arr](l1.south)-|(rb.north);

\node[box](wc2) at ($(avf.south)+(-12mm,-15mm)$) {Lower Bound\\\scriptsize\cite{lutjens2020certified,sun2022romax}};
\node[box](rb2) at ($(avf.south)+(12mm,-15mm)$) {Upper Bound\\\scriptsize\cite{sun2024beliefenriched}};
\draw[arr](avf.south)--++(0,-5mm) coordinate (l1);
\draw[arr](l1.south)-|(wc2.north);
\draw[arr](l1.south)-|(rb2.north);

\node[box](wb) at ($(wc.south)+(-23mm,-15mm)$){Expectation\\Bound\\\scriptsize\cite{wu2022crop,liu2025multilevel,yang2024certifiably, mu2024reward,wang2025camp}};
\node[box](pb) at ($(wc.south)+(-0mm,-15mm)$){Percentile\\ Bound\\\scriptsize\cite{wu2022crop,sun2024breaking}};
\node[box](pb1) at ($(wc.south)+(19mm,-15mm)$){Probability\\ Bound\\\scriptsize\cite{kumar2022policy}};
\draw[arr](wc.south)--++(0,-5mm) coordinate (l1);
\draw[arr](l1.south)-|(wb.north);
\draw[arr](l1.south)-|(pb1.north);
\draw[arr](l1.south)--(pb.north);

\node[box](eb1) at ($(rb.south)+(0mm,-15mm)$){Expectation\\Bound\\\scriptsize\cite{zhang2020robust,wu2025robust,pedley2025pruning,yuan2024shine,bharti2022provable,bukharin2023robust,banihashem2023defense}};
\draw[arr](rb.south)--(eb1.north);

\node[box](ab)at ($(psa.south)+(-7mm,-35mm)$){Action\\Bound\\\scriptsize\cite{sun2024breaking,sun2023certifiably}};
\node[box](as)at ($(psa.south)+(7mm,-35mm)$){Action\\Set\\\scriptsize\cite{wu2022copa, sun2023certifiably}};
\draw[arr](psa.south)--++(0,-15mm) coordinate (l1);
\draw[arr](l1.south)-|(ab.north);
\draw[arr](l1.south)-|(as.north);

\node[box](pr)at ($(psa2.south)+(-12mm,-35mm)$){Perturbation\\Radius\\\scriptsize\cite{wu2022crop,sun2024breaking,nie2024improve,mu2023certified}};
\node[box](pn) at ($(psa2.south)+(12mm,-35mm)$){Perturbation\\Number\\\scriptsize\cite{wu2022copa, liu2025multilevel}};
\draw[arr](psa2.south)--++(0,-15mm) coordinate (l1);
\draw[arr](l1.south)-|(pr.north);
\draw[arr](l1.south)-|(pn.north);

\end{tikzpicture}
\end{adjustbox}
\end{center}
\caption{Taxonomy of certified robustness criteria in DRL.}
\label{fig:criteria}
\end{figure}

In real-world applications, different tasks have different robustness requirements. For example, autonomous driving may require guarantees on safety-critical actions under perturbations, whereas click-through rate optimization may place greater emphasis on guarantees of long-term cumulative rewards. To accommodate these different requirements, existing studies provide various forms of robustness certificates, such as guarantees on per-state actions~\cite{wu2022crop}, value functions~\cite{lutjens2020certified}, and cumulative rewards~\cite{mu2024reward}, which we refer to as \textit{certified robustness criteria}. 
As shown in Fig.~\ref{fig:criteria}, we organize existing criteria based on the strictness of their robustness guarantees, broadly categorizing them into hard and soft criteria. Hard criteria are typically suitable for safety-critical domains, as they rule out any violation within the certified region, whereas soft criteria are more suitable for less safety-sensitive applications, where guarantees may hold in expectation or with high probability.

\subsubsection{Soft Bound} Soft certified bounds relax the strictness of robustness certification, either by providing an inexact certified threshold or by expressing the guarantee in terms of expectation, probability, or percentiles.
Soft certified bounds typically arise in tasks that are not highly safety-sensitive. In such settings, practitioners either focus on long-term overall performance or only demand that each action stays within a `reasonable' or `safe' region. In our taxonomy, soft criteria appear in two main forms: (1) cumulative reward criteria that control the total cumulative reward of an episode, for example by bounding its expectation, by limiting the probability that it falls below a given threshold, or by specifying certain percentiles of its distribution; and (2) per-state criteria that specify an admissible range of actions. From a practical standpoint, when users primarily care about long-term indicators (e.g., click-through rate, revenue, or risk-adjusted return), cumulative-reward-style soft bounds are usually the most pertinent. In contrast, when decision-makers still want each individual action to remain qualitatively reasonable (e.g., avoiding extremely poor actions) but can tolerate small deviations within a safe region, action-range-style soft bounds provide a better fit.

\paragraph{\textbf{Criteria for Cumulative Rewards.}}
The cumulative reward is one way to evaluate the performance of a DRL model. The certified robustness criteria based on cumulative rewards typically take two forms: lower bounds on cumulative rewards (the direct perturbed returns) and upper bounds on cumulative reward degradation (gaps between the unperturbed and perturbed returns). The lower bound emphasizes the minimum cumulative reward that can be guaranteed under perturbations, whereas the upper bound quantifies the maximum cumulative reward degradation relative to the unperturbed environment.

\paragraph{Lower Bound on Cumulative Rewards} 
Lower bounds on cumulative rewards can be categorized according to the mathematical form of the guarantee into expectation bounds, percentile bounds, and probability bounds. Expectation bounds guarantee a minimum expected cumulative reward under perturbations~\cite{wu2022crop,liu2025multilevel,yang2024certifiably,mu2024reward,wang2025camp}. Percentile bounds provide a lower percentile of the return distribution~\cite{wu2022crop,sun2024breaking}, whereas probability bounds guarantee the likelihood that the cumulative reward exceeds a predefined threshold~\cite{kumar2022policy}.

Expectation bounds provide an average-performance guarantee by bounding the expected cumulative reward under perturbations. Such bounds cover both online policies under test-time perturbations and offline policies trained on poisoned datasets~\cite{wu2022crop,liu2025multilevel,yang2024certifiably,mu2024reward,wang2025camp}.

Wu et al.~\cite{wu2022crop} propose CROP, a certified robustness framework that provides a representative example of an expectation bound for online policies. They add Gaussian noise to the state observations and use the resulting smoothed cumulative reward, denoted by $\widetilde{J}$, to evaluate the policy. Suppose that $\widetilde{J}$ is $L$-Lipschitz with respect to the state sequence. For the state sequence $\boldsymbol{s}=(s_0,\ldots,s_{H-1})$ and perturbation sequence $\boldsymbol{\delta}=(\delta_0,\ldots,\delta_{H-1})$, the Lipschitz property gives
$
\widetilde{J}(\boldsymbol{s}+\boldsymbol{\delta})
\geq
\widetilde{J}(\boldsymbol{s})
-
L\|\boldsymbol{\delta}\|_2.
$
CROP assumes a step-wise perturbation budget satisfying $\|\delta_t\|_2\leq\epsilon$ for every time step $t$. Therefore,
$
\|\boldsymbol{\delta}\|_2
=
\sqrt{\sum_{t=0}^{H-1}\|\delta_t\|_2^2}
\leq
\sqrt{\sum_{t=0}^{H-1}\epsilon^2}
=
\epsilon\sqrt{H}.
$
Substituting this inequality into the Lipschitz bound and taking the expectation over the Gaussian smoothing noise gives
$
\mathbb{E}[J_{\epsilon}(\pi')]
\geq
\mathbb{E}[\widetilde{J}]
-
L\epsilon\sqrt{H}.
$
Thus, CROP certifies the expected cumulative reward of an online policy against test-time state perturbations under a step-wise magnitude budget.

In contrast to CROP's certification of online policies against test-time state perturbations, Liu et al.~\cite{liu2025multilevel} consider offline DRL under training-time data poisoning. Let $\mathcal{D}$ and $\widetilde{\mathcal{D}}$ denote the clean and poisoned training datasets, respectively, with
$
|\mathcal{D}\triangle\widetilde{\mathcal{D}}|\leq K,
$
where $K$ is the maximum number of poisoned transitions or trajectories. A randomized training algorithm $\mathsf{Alg}$ produces policies $\pi_{\mathcal{D}}$ and $\pi_{\widetilde{\mathcal{D}}}$ from the two datasets. Write $J_{\mathcal{D}}=J(\pi_{\mathcal{D}})$ and $J_{\widetilde{\mathcal{D}}}=J(\pi_{\widetilde{\mathcal{D}}})$. Suppose that $\mathsf{Alg}$ satisfies the $(\epsilon_{\mathrm{dp}},\delta_{\mathrm{dp}})$-ADP outcomes guarantee proposed in~\cite{liu2025multilevel}. For any return threshold $y$, the corresponding tail probabilities satisfy
$
\Pr[J_{\widetilde{\mathcal{D}}}>y]
\geq
e^{-\epsilon_{\mathrm{dp}}}
\left(
\Pr[J_{\mathcal{D}}>y]
-
\delta_{\mathrm{dp}}
\right).
$
For a bounded cumulative reward in $[0,b]$, its expectation can be expressed through its tail distribution as
$
\mathbb{E}[J_{\mathcal{D}}]
=
\int_{0}^{b}
\Pr[J_{\mathcal{D}}>y]\,dy.
$
Integrating the probability inequality over $y\in[0,b]$ gives
$
\mathbb{E}[J_{\widetilde{\mathcal{D}}}]
\geq
e^{-\epsilon_{\mathrm{dp}}}
\left(
\mathbb{E}[J_{\mathcal{D}}]
-
b\delta_{\mathrm{dp}}
\right).
$
Thus, for any poisoned dataset within budget $K$, the criterion guarantees a lower bound on the expected cumulative reward of the resulting policy. The same outcomes-guarantee framework provides a corresponding lower bound under RDP, as formalized in Definition~\ref{def:outcomes}.

\begin{definition}[Outcomes guarantee for ADP and RDP~\cite{liu2025multilevel}]
\label{def:outcomes}
A randomized function $\mathsf{Alg}$ is said to satisfy a
$(\mathcal{K},K)$-outcomes guarantee if, for any function
$F\in\mathcal{K}$ and any two datasets 
$\mathcal{D}_1$ and $\mathcal{D}_2$ satisfying
$
|\mathcal{D}_1\triangle\mathcal{D}_2|\leq K,
$
the following inequality holds for every measurable subset
$\mathcal{Y}\subseteq\mathrm{Range}(\mathsf{Alg})$:
$
\Pr[\mathsf{Alg}(\mathcal{D}_1)\in\mathcal{Y}]
\leq
F\!\left(
\Pr[\mathsf{Alg}(\mathcal{D}_2)\in\mathcal{Y}]
\right).
$
For ADP, the function family $\mathcal{K}$ is parameterized by
$(\epsilon_{\mathrm{dp}},\delta_{\mathrm{dp}})$, with
$
F_{\epsilon_{\mathrm{dp}},\delta_{\mathrm{dp}}}(x)
=
e^{\epsilon_{\mathrm{dp}}}x+\delta_{\mathrm{dp}}.
$
For RDP, it is parameterized by
$(\epsilon_{\mathrm{dp}},\beta_{\mathrm{rdp}})$, with
$
F_{\epsilon_{\mathrm{dp}},\beta_{\mathrm{rdp}}}(x)
=
\left(e^{\epsilon_{\mathrm{dp}}}x\right)^{
\frac{\beta_{\mathrm{rdp}}-1}{\beta_{\mathrm{rdp}}}
}.
$
\end{definition}

The remaining works~\cite{yang2024certifiably,mu2024reward,wang2025camp} all consider online DRL under test-time state perturbations, but differ in the temporal scope of the perturbation budget and the return quantity being certified. Yang et al.~\cite{yang2024certifiably} impose a step-wise perturbation budget, and certify a lower bound on the worst-case cumulative reward over a finite horizon. 
Mu et al.~\cite{mu2024reward} and Wang et al.~\cite{wang2025camp} impose a global perturbation budget across the entire horizon. Mu et al.~\cite{mu2024reward} certify a lower bound on the mean cumulative reward of a smoothed policy under a global $\ell_p$-bounded state perturbation sequence. Wang et al.~\cite{wang2025camp} specify a target return $J_0$ and certify the largest global state-perturbation budget under which
$
\mathbb{E}[J_{\epsilon}(\pi')]\geq J_0
$
remains satisfied.

Percentile bounds provide a distributional guarantee by ensuring that the cumulative reward exceeds a certified percentile value with probability at least $1-q$~\cite{wu2022crop,sun2024breaking}. In addition to the expectation bound introduced above, CROP~\cite{wu2022crop}  provides a representative formulation of the percentile bound criterion for discrete action spaces. Let $\Phi$ denote the standard Gaussian cumulative distribution function. Under a step-wise perturbation budget $\|\delta_t\|_2\leq\epsilon$ over a horizon of length $H$, the perturbed percentile level is
$q'=\Phi\left(\Phi^{-1}(q)-\frac{\epsilon\sqrt{H}}{\sigma}\right),$
where $\sigma$ is the standard deviation of the Gaussian smoothing noise. The certified lower bound on the $q$-quantile of the perturbed cumulative reward is given by
$\underline{J}_{\epsilon}(q)=\sup\left\{y\in\mathbb{R}\mid\Pr[\widetilde{J}\leq y]\leq q'\right\}.$
This guarantees that $J_{\epsilon}(\pi')$ exceeds the certified value $\underline{J}_{\epsilon}(q)$ with probability at least $1-q$. Sun et al.~\cite{sun2024breaking} retain the same percentile-based criterion but extend its applicability from discrete to continuous action spaces under a per-state perturbation budget $\epsilon$.

Probability bounds certify the likelihood that the cumulative reward reaches a predefined performance level. Kumar et al.~\cite{kumar2022policy} provide the sole example of this criterion in the surveyed literature. Given a target cumulative reward $J_0$, let
$\Pr[\widetilde{J}\geq J_0]$
denote the probability that the smoothed cumulative reward exceeds $J_0$ in the unperturbed setting. Under a step-wise state-perturbation budget $\|\delta_t\|_2\leq\epsilon$ over a horizon of length $H$, they certify
$\Pr[J_{\epsilon}(\pi')\geq J_0]\geq\Phi\left(\Phi^{-1}(\Pr[\widetilde{J}\geq J_0])-\frac{\epsilon\sqrt{H}}{\sigma}\right),$
where $\sigma$ is the standard deviation of the Gaussian smoothing noise. The right-hand side therefore provides a certified lower bound on the probability that the perturbed policy achieves the target cumulative reward.

\paragraph{Upper Bound on Cumulative Reward Degradation}
Upper bounds on cumulative reward degradation quantify the maximum expected performance loss relative to an unperturbed policy. According to the stage at which perturbations are introduced, these criteria can be divided into training-time and test-time bounds. Training-time bounds quantify the effect of reward poisoning on the performance of the learned policy~\cite{banihashem2023defense}, whereas
test-time bounds quantify the return loss caused by state or state-action perturbations during policy deployment~\cite{zhang2020robust,wu2025robust,pedley2025pruning,yuan2024shine,bharti2022provable,bukharin2023robust}. Despite targeting different perturbation stages, these criteria share the general form
$
J(\pi)-J(\pi')\leq U,
$
where $\pi$ and $\pi'$ denote the unperturbed and perturbed policies, respectively, and $U$ is a certified upper bound on the expected performance loss caused by the perturbation.

Banihashem et al.~\cite{banihashem2023defense} provide a representative upper bound for training-time reward poisoning. Let $R$ and $\widetilde{R}$ denote the true and poisoned reward functions, respectively. The attacker minimally modifies $R$ so that a target policy $\pi^\dagger$ becomes uniquely optimal under $\widetilde{R}$ by a margin $\kappa$:
$
J(\pi^\dagger;\widetilde{R})
\geq
J(\pi;\widetilde{R})+\kappa,
\forall\pi\neq\pi^\dagger.
$
As the defender observes only $\widetilde{R}$, the certified criterion considers all true reward functions consistent with this poisoning condition. For the resulting defense policy $\pi_D$, the suboptimality under the true reward is bounded as
$
J(\pi^\dagger;R)-J(\pi_D;R)
\leq
U_{\mathrm{RP}}(\widetilde{R},\pi^\dagger,\kappa),
$
where $U_{\mathrm{RP}}$ is determined by the set of true reward functions consistent with the observed poisoned reward and attack margin. This criterion therefore bounds the expected-return gap caused by training-time reward poisoning.

In contrast, Zhang et al.~\cite{zhang2020robust} and Yuan et al.~\cite{yuan2024shine} provide representative examples of a test-time bound under state perturbations. Let $\nu(s)\in\mathcal{B}_p(s,\epsilon)$ denote the perturbed observation of the true state $s$. The unperturbed policy selects actions according to $\pi(\cdot\mid s)$, whereas the perturbed policy uses $\pi(\cdot\mid\nu(s))$. By treating these two decision rules as distinct policies and applying the policy-difference bound in Theorem~1 of \cite{achiam2017constrained}, Zhang et al.~\cite{zhang2020robust} and Yuan et al.~\cite{yuan2024shine} obtain
$
\max_{s\in\mathcal{S}}
\left\{
V^\pi(s)-\widetilde{V}^{\pi\circ\nu^*}(s)
\right\}
\leq
\alpha
\max_{s\in\mathcal{S}}
\max_{\hat{s}\in\mathcal{B}_p(s,\epsilon)}
D_{\mathrm{TV}}
\left(
\pi(\cdot\mid s),
\pi(\cdot\mid\hat{s})
\right),
$
where $\widetilde{V}^{\pi\circ\nu^*}$ is the value function under the worst admissible state perturbation, and $\alpha$ is a constant determined by the discount factor and the maximum absolute one-step reward. The criterion therefore relates the maximum value loss under test-time state perturbations to the largest change in the policy's action distribution. 

The remaining works~\cite{wu2025robust,pedley2025pruning,bukharin2023robust,bharti2022provable} provide test-time upper bounds and can be divided into two groups according to their perturbation targets.
For state perturbations, Wu et al.~\cite{wu2025robust}, Pedley et al.~\cite{pedley2025pruning}, and Bukharin et al.~\cite{bukharin2023robust} derive certificates using different Lipschitz-based methods. Wu et al.~\cite{wu2025robust} and Pedley et al.~\cite{pedley2025pruning} bound the difference between the unperturbed and perturbed state values, represented generally as $V(s)-\widetilde{V}(s)$, using local and global Lipschitz quantities, respectively. Bukharin et al.~\cite{bukharin2023robust} use the global policy Lipschitz constant $L_\pi$ to bound the accumulated return difference $|J-J'|$ under perturbations.
For state--action perturbations associated with backdoor policies, Bharti et al.~\cite{bharti2022provable} derive a performance certificate through PAC analysis. Their $(\varepsilon_{\mathrm{pac}},\delta_{\mathrm{pac}})$-PAC bound guarantees that the performance loss is at most the sum of the approximation error and $\varepsilon_{\mathrm{pac}}$ with probability at least $1-\delta_{\mathrm{pac}}$, provided that the prescribed assumptions about the trigger and backdoor policy are satisfied.

\paragraph{Summary of Criteria for Cumulative Rewards.}
Both lower bounds on cumulative rewards and upper bounds on cumulative reward degradation provide the model owner with performance guarantees. Further details are summarized in Tabs.~\ref{tab:del_cu_soft} and \ref{tab:del_cu_soft_up}. These criteria are particularly suitable for scenarios in which the agent is insensitive to specific actions as long as the cumulative reward is acceptable, even if it occasionally takes unreasonable actions.

\begin{table}[!tb]
\centering
\caption{Details of lower-bound criteria for cumulative rewards ($\widetilde{J}$ denotes the smoothed cumulative reward; $\epsilon$ controls the perturbation magnitude; $J$ denotes the nominal cumulative reward; $J_0$ is a target cumulative reward; and $J'$ denotes the cumulative reward achieved by the proposed algorithm).}
\begin{adjustbox}{center, scale=0.75} 
\begin{tabular}{c|c|c|c|c}
\hline
\multirow{2}{*}{\bf Ref.} & \makecell{\bf Bound\\ \bf Types} & \multicolumn{1}{c|}{\bf Bound or Necessary Condition} & \makecell{\bf Noise\\ \bf Types} & \makecell{\bf Budget\\ \bf Constraint} \\\hline

\cite{wu2022crop}
& Expected
& \makecell{$J'\geq\displaystyle{\mathbb{E}}[\widetilde{J}]-L\epsilon\sqrt{H}$, where $L$ is the Lipschitz constant,\\ and $H$ is the time horizon.}
& State
& $\|\delta_t\|_2\leq\epsilon$
\\\hline

\cite{liu2025multilevel}
& Expected
& \makecell{$J'\geq e^{-\epsilon_{\mathrm{dp}}}(J-b\delta_{\mathrm{dp}})$ based on ADP,\\
$J'\geq e^{-\epsilon_{\mathrm{dp}}}(b^{-1/\beta_{\mathrm{rdp}}}J)^{\frac{\beta_{\mathrm{rdp}}}{\beta_{\mathrm{rdp}}-1}}$ based on RDP,\\
where $J\in[0,b]$, and $\epsilon_{\mathrm{dp}}$ is the privacy budget.}
& \makecell{Transition or \\Trajectory}
& \makecell{$|\mathcal{D}\triangle\widetilde{\mathcal{D}}|\leq K$,\\
for trajectory- \\or transition-level poisoning}
\\\hline

\cite{yang2024certifiably}
& Expected
& \makecell{$\hat{J}^{\#}-\frac{1}{\sqrt{\delta_{\mathrm{conf}}}}\sqrt{\frac{\operatorname{Var}[J^{\#}]}{N_{\mathrm{samples}}}}-(1-(1-\delta_E)^{H})C$,\\
where $C$ is a constant, $N_\text{samples}$ is the number of samples, \\$J^{\#}$ is from the abstract domain,
$\hat{J}^{\#}$ is the measured mean of $J^{\#}$, \\$\delta_{\mathrm{conf}}$ is the certification failure probability,\\
and $\delta_E$ is the per-step environment-model failure probability.}
& State
& \makecell{$J-J'<U$\\
$U$ is a constant.}
\\\hline

\cite{mu2024reward}
& Expected
& \makecell{$J'\geq\underset{\nu_f>0,\eta\in\mathbb{R}}{\max}\{\nu_f[\eta-\mathbb{E}_{\tau\sim P_{\mathrm{nom}}}
(f^{*}(\eta+\epsilon_D-\frac{J(\tau)}{\nu_f}))]\}$,\\ where $P_{\mathrm{nom}}$ is the nominal trajectory distribution, \\$\epsilon_D$ is the divergence budget,
\\and $f^{*}(x)=\underset{y>0}{\max}(xy-f(y))$ for a convex function $f$}
& State
& \makecell{$\boldsymbol{\delta}=(\delta_0,\ldots,\delta_{H-1})$\\
$\|\boldsymbol{\delta}\|_p\leq\epsilon$}
\\\hline

\cite{wang2025camp}
& Expected
& \makecell{$J'\geq J_0$ with $\displaystyle\|\boldsymbol{\delta}\|_2\leq\sigma[\Phi^{-1}(\frac{\mathbb{E}[\widetilde{J}]-J_{\min}}{J_{\max}-J_{\min}})-\Phi^{-1}(\frac{J_0-J_{\min}}{J_{\max}-J_{\min}})]$\\
where $J_{\max},J_{\min}$ are the bounds of $\widetilde{J}$.}
& State
& \makecell{$\boldsymbol{\delta}=(\delta_0,\ldots,\delta_{H-1})$\\
$\|\boldsymbol{\delta}\|_2\leq\epsilon$}
\\\hline

\cite{wu2022crop}
& Percentile
& \makecell{the $q$-quantile of $J'\geq\underset{y}{\sup}\{y\in\mathbb{R}|\Pr[\widetilde{J}\leq y]\leq q'\}$\\
where $q'=\Phi(\Phi^{-1}(q)-\epsilon\sqrt{H}/\sigma)$}
& State
& $\|\delta_t\|_2\leq\epsilon$
\\\hline

\cite{sun2024breaking}
& Percentile
& \makecell{the $q$-quantile of $J'\geq\underset{y}{\sup}\{y\in\mathbb{R}|\Pr[\widetilde{J}\leq y]\leq q'\}$\\
where $q'=\Phi(\Phi^{-1}(q)-\epsilon\sqrt{H}/\sigma)$, and $H$ is the time horizon.}
& State
& $\|\delta_t\|_2\leq\epsilon$
\\\hline

\cite{kumar2022policy}
& Probability
&\makecell{$\Pr[J'\geq J_0]\geq\Phi\left(\Phi^{-1}
\left(\Pr[\widetilde{J}\geq J_0]\right)
-\frac{\epsilon\sqrt{H}}{\sigma}\right)$}
& State
& $\|\delta_t\|_2\leq\epsilon$
\\\hline

\end{tabular}
\end{adjustbox}
\label{tab:del_cu_soft}
\end{table}

\begin{table}
\centering
\caption{Details of upper-bound criteria for cumulative rewards ($\epsilon$ controls the perturbation magnitude; $J$ denotes the nominal cumulative reward; and $J'$ denotes the cumulative reward achieved by the proposed algorithm).}
\begin{adjustbox}{center, scale=0.72} 
\begin{tabular}{c|c|c|c|c}
\hline
\multirow{2}{*}{\bf Ref.} & \makecell{\bf Bound\\ \bf Types} & \multicolumn{1}{c|}{\bf Bound or Necessary Condition} & \makecell{\bf Noise\\ \bf Types} & \makecell{\bf Budget\\ \bf Constraint} \\\hline

\cite{zhang2020robust}
& Expected
& \makecell{$\displaystyle\underset{s\in\mathcal{S}}{\max}\{V^\pi(s)-\widetilde{V}^{\pi\circ\nu^*}(s)\}\leq \alpha\underset{s\in\mathcal{S}}{\max}\underset{s'\in\mathcal{B}_p(s,\epsilon)}{\max}D_{\mathrm{TV}}(\pi(\cdot\mid s),\pi(\cdot\mid s'))$,\\
where $\nu^*(s)$ is a worst-case perturbed observation and \\$\mathcal{B}_p(s,\epsilon)=\{s'\mid\|s'-s\|_p\leq\epsilon\}$}
& State
& $\nu^*(s)\in\mathcal{B}_p(s,\epsilon)$
\\\hline

\cite{wu2025robust}
& Expected
& \makecell{$\displaystyle\underset{s\in\mathcal{S}}{\max}\{V^\pi(s)-\widetilde{V}^{\pi\circ\nu}(s)\}\leq\alpha\underset{s\in\mathcal{S}}{\max}\underset{s'\in\mathcal{B}_p(s,\epsilon)}{\max}D_{\mathrm{TV}}(\pi(\cdot\mid s),\pi(\cdot\mid s'))\leq\alpha\epsilon\underset{s\in\mathcal{S}}{\max}L_{\pi}^{\epsilon}(s)$,\\
where $L_{\pi}^{\epsilon}(s)$ is the local Lipschitz constant of the policy}
& State
& $\nu(s)\in\mathcal{B}_p(s,\epsilon)$
\\\hline

\cite{pedley2025pruning}
& Expected
& \makecell{
$\displaystyle\underset{s\in\mathcal{S}}{\max}\bigl\{V^{\pi_\theta}(s)-\widetilde{V}^{\pi_\theta\circ\nu}(s)\bigr\}\leq\alpha c\,\widetilde{L}_\theta\,\epsilon$,\\
where $\displaystyle\widetilde{L}_\theta=\left(\prod_{\ell=1}^{L_{\mathrm{net}}-1}L_{\sigma_\ell}\right)\prod_{\ell=1}^{L_{\mathrm{net}}}\min\{\|W_\ell\|_F,\sqrt{\|W_\ell\|_1\|W_\ell\|_\infty}\}$ and\\
$W_\ell$ are layer weight matrices; $\alpha$ and $c$ are the value-difference \\and policy-family constants}
& State
& $\nu(s)\in\mathcal{B}_p(s,\epsilon)$
\\\hline

\cite{yuan2024shine}
& Expected
& \makecell{$|J-J'|\leq C\underset{s}{\max}D_{\mathrm{KL}}(\pi(\cdot\mid s)\|\pi'(\cdot\mid s))$, where $C$ is a constant,\\
$D_{\mathrm{KL}}$ is KL divergence, $\pi'$ is perturbed policy.}
& State-action
& -
\\\hline

\cite{bharti2022provable}
& Expected
& \makecell{$J-J'\leq\frac{L}{(1-\gamma)^2}\sqrt{\sum_{i=d+1}^{d_s}}\lambda_i+\varepsilon_{\mathrm{pac}}$, where $L$ is the Lipschitz constant,\\
$d$ is the safe-subspace dimension, $d_s$ is the state dimension,\\ and $\lambda_i$ is the $i$th covariance eigenvalue.}
& State-action
& \makecell{Perturbed policy is\\
$L$-Lipschitz}
\\\hline

\cite{banihashem2023defense}
& Expected
& 
\makecell{
$\mathcal{I}^{\pi_D}\leq
\max\{\hat{\mathcal{I}},
C[\mathcal{I}^{\pi^\dagger}+\kappa]
+[\hat{\mathcal{I}}-\kappa]\}$, where $C$ is a constant;\\
$\mathcal{I}^{\pi_D}$: poisoning influence on $\pi_D$ in the clean environment;\\
$\hat{\mathcal{I}}$: poisoning influence on $\pi_D$ in the perturbed environment;\\
$\mathcal{I}^{\pi^\dagger}$: poisoning influence on the target policy $\pi^\dagger$.
}
& Reward
& \makecell{
$J(\pi^\dagger;\widetilde{R})-J(\pi;\widetilde{R})\geq\kappa$\\
$\pi^\dagger$: target policy.
}
\\\hline

\cite{bukharin2023robust}
& Expected
& \makecell{$|J-J'|\leq\dfrac{2L_\pi\epsilon}{(1-\gamma)^2}$\\
where $L_\pi$ is the Lipschitz constant of the policy.}
& State
& $\|\delta_t\|_p\leq\epsilon$
\\\hline

\end{tabular}
\end{adjustbox}
\label{tab:del_cu_soft_up}
\end{table}

\paragraph{\textbf{Criteria for Per-state Action.}}
Per-state action criteria certify a range or set within which the selected action remains under perturbations~\cite{sun2024breaking,sun2023certifiably,wu2022copa}. According to the action space, these criteria can be divided into action bounds for continuous control and admissible action sets for discrete control.

Sun et al.~\cite{sun2024breaking} provide a representative example for continuous action spaces under test-time state perturbations. Let
$\widetilde{\pi}_{q}(s)=\sup\left\{a\in\mathbb{R}\mid\Pr[\pi_{\xi}(s)\leq a]\leq q\right\}$ denote the $q$-quantile of the smoothed policy output, where $\pi_{\xi}(s)=\pi(s+\xi)$ with $\xi\sim\mathcal{N}(0,\sigma^2I_{d_s})$. Given a state-perturbation budget $\|\delta\|_2\leq\epsilon$, define $ q_{-}=\Phi\left(\Phi^{-1}(q)-\frac{\epsilon}{\sigma}\right)$ and $q_{+}=\Phi\left(\Phi^{-1}(q)+\frac{\epsilon}{\sigma}\right).$ The perturbed action is then guaranteed to satisfy $\widetilde{\pi}_{q_{-}}(s)\leq\widetilde{\pi}_{q}(s+\delta)\leq\widetilde{\pi}_{q_{+}}(s).$ Thus, the criterion certifies a closed action interval rather than requiring the perturbed action to remain exactly unchanged.

Wu et al.~\cite{wu2022copa} provide a contrasting example for discrete action spaces, under training-time trajectory poisoning. Given a poisoning budget $K$, they construct an admissible action set $\mathcal{A}_{K}(s)$ from the aggregated action counts of the learned subpolicies. For any poisoned dataset $\widetilde{\mathcal{D}}$ satisfying
$
|\mathcal{D}\triangle\widetilde{\mathcal{D}}|\leq K,
$
the resulting action is guaranteed to satisfy
$
a_{\pi_{\widetilde{\mathcal{D}}}}(s)
\in
\mathcal{A}_{K}(s).
$
The criterion therefore allows the selected action to change under poisoning, but guarantees that it remains within the certified discrete action set.

Sun et al.~\cite{sun2023certifiably} consider both discrete and continuous action spaces under message perturbations. They construct a benign action set $\mathcal{A}_{\mathrm{benign}}$ from executions in an unperturbed environment. For discrete actions, the perturbed action is required to remain in this set:
$
a_{\pi'}(s)\in\mathcal{A}_{\mathrm{benign}}.
$
For continuous actions, the same set determines an admissible interval:
$
\min\mathcal{A}_{\mathrm{benign}}
\leq
a_{\pi'}(s)
\leq
\max\mathcal{A}_{\mathrm{benign}}.
$
Thus, the same benign reference set yields either a discrete action set or a continuous action bound.

\paragraph{Summary of Criteria for Per-state Action}
Soft bounds for per-state action criteria~\cite{sun2024breaking,sun2023certifiably,wu2022copa} aim to guarantee that the agent's actions remain within a certified range under perturbations. For continuous action spaces, exact action invariance is generally restrictive because even a small input perturbation may change the action; continuous action criteria therefore constrain the perturbed action to a certified interval~\cite{sun2024breaking,sun2023certifiably}. For discrete action spaces, soft-bound criteria do not require the selected action to remain unchanged, but restrict all possible perturbed actions to an admissible set, thereby providing advance information about the actions that the victim model may select under perturbations~\cite{wu2022copa,sun2023certifiably}. Further details can be found in Tab.~\ref{tab:del_act_soft}. 

\begin{table}[!htb]
\centering
\caption{Details of per-state action ranges.}
\begin{adjustbox}{center, scale=0.8} 
\begin{tabular}{c|c|c|c}
\hline
\bf Ref. & \makecell{\bf Action\\ \bf Space} & \bf Range or Set & \bf Noise \\
\hline

\cite{sun2024breaking} & Continuous & 
\makecell{
$\widetilde{\pi}_{q}(s+\delta)\in[\widetilde{\pi}_{q_{-}}(s),\widetilde{\pi}_{q_{+}}(s)]$,
where $q_{-}=\Phi(\Phi^{-1}(q)-\frac{\epsilon}{\sigma})$,\\
$q_{+}=\Phi(\Phi^{-1}(q)+\frac{\epsilon}{\sigma})$,
$\widetilde{\pi}_{q}(s)=\sup\{a\in\mathbb{R}|\Pr[\pi_{\xi}(s)\leq a]\leq q\}$,\\
$\pi_{\xi}(s)=\pi(s+\xi)$, $\xi\sim\mathcal{N}(0,\sigma^2I_{d_s})$
} & State \\
\hline

\multirow{2}{*}{\cite{sun2023certifiably}}
& Continuous & 
\makecell{
$a\in \{a : \exists \underline{a}, \overline{a} \in \mathcal{A}_{\mathrm{benign}}, \text{ s.t. } \underline{a} \leq a \leq \overline{a} \}$,\\
where $\mathcal{A}_{\mathrm{benign}}$ is obtained from clean environment.
}
& \multirow{2}{*}{Message} \\\cline{2-3}

& Discrete & 
\makecell{
Benign Action Set $\mathcal{A}_{\mathrm{benign}}$,\\
where $\mathcal{A}_{\mathrm{benign}}$ is obtained from clean environment.
}
& \\\hline

\cite{wu2022copa} & Discrete & 
\makecell{
$\mathcal{A}_{\mathrm{PARL}}(K) = \{a \in \mathcal{A} \mid \sum_{a'\in \mathcal{A}} \max\{n_{a'}(s_t) - n_{a}(s_t) - K + \mathbbm{1}\{a'<a\}, 0\} \leq K \}$\\
$\mathcal{A}_{\mathrm{TPARL}}(K) = \{a \in \mathcal{A} \mid \sum_{i=1}^{K} h_{a',a}^{(i)} \geq \Delta^{\mathrm{vote}}_{a',a}, \forall a'\ne a \}$\\
$\mathcal{A}_{\mathrm{DPARL}}(K) = \{a_t\} \cup \mathcal{A}_{\mathrm{TPARL}}(K) \cup
\{a'\in\mathcal{A}\mid \min_{\substack{1\leq W^*\leq\min(W_{\max},t+1)\\ W^*\neq W',\,a''\neq a_t}}L_{a',a''}^{W^*,W'}\leq K\}$\\
where $\Delta^{\mathrm{vote}}_{a',a}$ denotes the corresponding vote margin;\\
see Theorems 4, 5, and 7 in~\cite{wu2022copa}
} & Trajectory \\
\hline

\end{tabular}
\end{adjustbox}
\label{tab:del_act_soft}
\end{table}

\begin{discussionbox}
\paragraph{\textbf{Discussion for Soft Bound}}
Soft-bound criteria trade trajectory-level performance coverage against state-level behavioral control. Cumulative reward criteria aggregate the effects of perturbations across an entire trajectory, so losses caused by poor decisions at some states can be offset by higher rewards at others. This aggregation captures long-term performance degradation but cannot determine whether individual actions remain acceptable. Lower bounds specify the minimum return that can be guaranteed, while upper bounds quantify the maximum loss relative to an unperturbed policy. Among lower-bound criteria, expectation bounds summarize average performance but may conceal rare and severe failures. Percentile bounds provide information about the lower tail of the return distribution, although the strength of the guarantee depends on the selected percentile level. Probability bounds directly certify whether a predefined return threshold is reached, but do not quantify the severity of failure when the return falls below that threshold. In contrast, per-state action criteria constrain each perturbed action to a certified interval or admissible set, providing direct control over local behavior. However, a sequence of individually admissible actions may still produce a low cumulative reward. The width of the certified region introduces an additional trade-off: a wider interval preserves policy flexibility but permits greater behavioral variation, whereas a narrower interval provides stronger local control but may exclude effective actions. Consequently, cumulative reward and per-state action criteria provide complementary guarantees, and using them together can reveal both long-term performance degradation and unacceptable local decisions.

\end{discussionbox}

\subsubsection{Hard Bound}
Hard bounds impose stricter robustness requirements by providing explicit certified thresholds within which the robustness guarantees must hold. Such hard bounds are needed when a single wrong move can lead to unacceptable consequences. These hard robustness requirements are reflected in two main forms~\cite{lutjens2020certified,sun2022romax,sun2024beliefenriched,wu2022crop,sun2024breaking,nie2024improve,mu2023certified,liu2025multilevel}. First, actions can be selected based on certified bounds on the action value function $Q_\theta(s,a)$.
Second, in some states, there is a single admissible action that must not change under any perturbation (e.g., the car must stop at a red light). 
Instead of merely requiring that the chosen action never changes, these criteria bound how much performance can deteriorate under all allowed perturbations, either by guaranteeing a minimum value of $Q_\theta(s,a)$ or by upper-bounding the gap between the perturbed value and its counterpart in the unperturbed environment~\cite{lutjens2020certified,sun2024beliefenriched}. In both cases, the agent makes a conservative choice that reduces the influence of perturbations and preserves desired properties such as safety~\cite{lutjens2020certified,sun2024beliefenriched}. As an extreme example, if the traffic light signal is suspected to be under attack or
malfunctioning, the agent can  
treat it as a red light and initiate a slow, safe stop, even if some perturbed observations suggest that it is safe to proceed.

\paragraph{\textbf{Criteria for Action Value Function.}}
Action value criteria certify lower or upper bounds on the outputs of a Q-network~\cite{lutjens2020certified,sun2024beliefenriched,sun2022romax}. According to the direction of the guarantee, they can be divided into lower bounds on action values and upper bounds on action value deviations. The lower bound specifies the minimum action value that can be guaranteed over all admissible perturbations and supports action selection based on worst-case values. The upper bound instead limits the maximum deviation between a robust Q-function and its counterpart in the unperturbed environment.

\textit{Lower Bound on Action Values.}
Lower bounds on action values specify the minimum action values that can be guaranteed under all admissible perturbations, thereby supporting action selection based on worst-case values. Existing criteria provide such guarantees in both single-agent and multi-agent settings.

For the single-agent setting, Lütjens et al.~\cite{lutjens2020certified} provide a representative example. Given a state $s$, action $a$, and perturbation set $\mathcal{B}_p(s,\epsilon)$, they compute a certified value $\underline{Q}_{\theta}(s,a)$ such that
$
Q_{\theta}(\hat{s},a)
\geq
\underline{Q}_{\theta}(s,a),
\forall\hat{s}\in\mathcal{B}_p(s,\epsilon).
$
The agent then selects the action with the largest certified lower bound:
$
a^*=
\arg\max_{a\in\mathcal{A}}
\underline{Q}_{\theta}(s,a).
$
Thus, the selected action maximizes the minimum action value guaranteed under all admissible state perturbations.

For the multi-agent setting, Sun et al.~\cite{sun2022romax} propose RoMAx, which extends lower-bound certification to message perturbations. Specifically, RoMAx certifies a lower bound $\underline{Q}_{\theta,i}$ for agent $i$ such that
$
Q_{\theta,i}
\left(
s,\widetilde{m}_{-i},a_i
\right)
\geq
\underline{Q}_{\theta,i}
\left(
s,m_{-i},a_i
\right),
\forall
\widetilde{m}_{-i}
\in
\mathcal{B}_p(m_{-i},\epsilon),
$
where $m_{-i}$ denotes messages received from the other agents. Unlike the single-agent criterion, which bounds action values over perturbed states, this criterion bounds action values over all admissible messages from other agents. The certified lower bound is incorporated into the Q-network updates so that the learned policy remains robust to message perturbations.

\textit{Upper Bound on Action Value Deviations.}
Upper bounds on action value deviations quantify the maximum difference between action values under a robust policy and those in the unperturbed environment.
Sun et al.~\cite{sun2024beliefenriched} provide such a criterion under adversarial state perturbations. Their criterion bounds the maximum deviation between the optimal clean Q-function $Q^*$ and the Q-function $Q^{\widetilde{\pi}_k}$ induced by the robust policy:
$
\limsup_{k\rightarrow\infty}
\left\|
Q^*
-
Q^{\widetilde{\pi}_k}
\right\|_{\infty}
\leq
\frac{1+\gamma}{(1-\gamma)^2}C,
$
where $C$ captures the uncertainty introduced by state perturbations. This uniform bound guarantees that the robust Q-function remains within a certified distance of the optimal Q-function over all state-action pairs.

\paragraph{Summary of Criteria for Action Value Function.} Existing works certify robustness of the action value function via lower and upper bounds of the Q-network. Lower bounds support robust action selection or robust parameter updates under perturbations, whereas upper bounds measure how closely the robust Q-function approximates its counterpart in the unperturbed environment. 
The details of these bounds are summarized in Tab.~\ref{tab:det_hard_value}.

\begin{table}[!tb]
\centering
\caption{Details of criteria for action value function}
\begin{adjustbox}{center, scale=0.8} 
\begin{tabular}{c|c|c|c|c}
\hline
\bf Ref. & \makecell{\bf Type of \\ \bf Bound} & \makecell{\bf Number\\ \bf of Agent} & \bf Bound & \bf Noise\\
\hline

\cite{lutjens2020certified} & Lower & Single & 
\makecell{
$\underline{Q}_{\theta}(s, a_j) = A^{(0)}_{j,:} s + b^{(L_{\mathrm{net}})}_j + \sum_{\ell=1}^{L_{\mathrm{net}}-1} A^{(\ell)}_{j,:} \left( b^{(\ell)} - \mathbf{H}^{(\ell)}_{:,j} \right),$\\
where $A$ contains the network weights and ReLU activation,\\
$\mathbf{H}$ is a correction term used to adjust the bias term $b$,\\
$j$ indexes the action output, and $L_{\mathrm{net}}$ is the number of layers
} & State \\
\hline

\cite{sun2022romax} & Lower & Multiple &
\makecell{
$\underline{Q}_{\theta}(s,a)=W_c^{L_{\mathrm{net}}}z^{L_{\mathrm{net}}}$,\\
where $\underline{Q}_{\theta}$ is the certified lower bound\\
and $L_{\mathrm{net}}$ denotes the final layer of the relaxed Q-network
} & Message \\
\hline

\cite{sun2024beliefenriched} & Upper & Single & 
\makecell{
$\limsup_{k \to \infty} \| Q^* - Q^{\widetilde{\pi}_k} \|_\infty \leq \frac{1 + \gamma}{(1 - \gamma)^2} C$,\\
where $C$ is a constant, $Q^*$ is the value without noise,\\
and $Q^{\widetilde{\pi}_{k}}$ is the value from the algorithm
} & State \\
\hline
\end{tabular}
\end{adjustbox}
\label{tab:det_hard_value}
\end{table}

\paragraph{\textbf{Criteria for Per-state Action.}}
Hard per-state action criteria certify a perturbation threshold within which the selected action remains unchanged. According to how the perturbation budget is represented, these criteria can be divided into perturbation radius and perturbation number. A perturbation radius bounds the magnitude of state perturbations within an $\ell_p$ ball~\cite{wu2022crop,sun2024breaking,nie2024improve,mu2023certified}, whereas a perturbation number bounds how many training trajectories can be poisoned without changing the selected action~\cite{wu2022copa,liu2025multilevel}.

In addition to the cumulative reward criterion discussed under soft bounds, CROP~\cite{wu2022crop} also provides a representative hard robustness criterion for per-state action selection. Let $a_1$ and $a_2$ denote the actions with the largest and second-largest smoothed Q-values, respectively, and suppose that $\widetilde{Q}_\theta(s,a)\in[V_{\min},V_{\max}]$. The certified radius is
\[
\rho(s)
=
\frac{\sigma}{2}
\left[
\Phi^{-1}
\left(
\frac{\widetilde{Q}_\theta(s,a_1)-V_{\min}}
{V_{\max}-V_{\min}}
\right)
-
\Phi^{-1}
\left(
\frac{\widetilde{Q}_\theta(s,a_2)-V_{\min}}
{V_{\max}-V_{\min}}
\right)
\right],
\]
where $\sigma$ is the standard deviation of the Gaussian smoothing noise. For every perturbation satisfying
$
\|\delta\|_2<\rho(s),
$
the action remains invariant:
$
a_\pi(s+\delta)=a_\pi(s)=a_1.
$
Thus, the radius is determined by the gap between the largest and second-largest smoothed action values.

In addition to using certified action sets to derive cumulative reward bounds under soft bounds, COPA also provides a hard robustness criterion for per-state action selection under trajectory poisoning. It provides a representative example of a perturbation-number criterion by aggregating the actions predicted by policies trained on different partitions of the offline dataset. The certified perturbation number $K_t^{\mathrm{cert}}$ is derived from the voting margin between the selected action and its competing actions, representing the maximum number of poisoned trajectories that can be tolerated without changing the winning action. For every poisoned dataset $\widetilde{\mathcal{D}}$ satisfying $|\mathcal{D}\triangle\widetilde{\mathcal{D}}|\leq K_t^{\mathrm{cert}},$ the selected action is guaranteed to remain unchanged: $a_{\pi_{\widetilde{\mathcal{D}}}}(s_t)=a_{\pi_{\mathcal{D}}}(s_t).$ COPA proposes three variants, PARL, TPARL, and DPARL, which use different temporal aggregation windows and therefore produce different perturbation numbers.

The remaining criteria differ in how the certified threshold is calculated and whether it applies to state or trajectory perturbations. For perturbation-radius criteria, Sun et al.~\cite{sun2024breaking} provide not only a cumulative reward criterion under soft bounds but also hard robustness criteria for per-state action selection. Specifically, they improve the discrete-action per-state action bound of CROP~\cite{wu2022crop} and further extend the certification to continuous action spaces. Nie et al.~\cite{nie2024improve} define the policy robustness radius as
$
\rho_{\mathrm{SortRL}}(s)
=
\inf_{a_\pi(s')\neq a_\pi(s)}
\|s'-s\|_{\infty}
$
and lower-bound it using the action-score margin of the SortRL Q-network. Mu et al.~\cite{mu2023certified} extend the radius criterion to multiple agents. If $\rho_n(s)$ is the certified radius of agent $n$, the joint action remains unchanged within
$
\rho_{\mathrm{sys}}(s)=\min\{\rho_1(s),\ldots,\rho_{N_{\text{agents}}}(s)\},
$
so the multi-agent certificate is determined by the least robust agent. For perturbation-number criteria, Liu et al.~\cite{liu2025multilevel} select the action with the largest inferred score,
$
a_t
=
\arg\max_{a\in\mathcal{A}}
I_a(s_t,\mathcal{D}),
$
and certify that it remains unchanged if there exist $F_1,F_2\in\mathcal{K}$ such that
$
F_1^{-1}
\left(
I_{a_t}(s_t,\mathcal{D})
\right)
>
\max_{a\in\mathcal{A}\setminus\{a_t\}}
F_2
\left(
I_a(s_t,\mathcal{D})
\right).
$
This condition ensures that the lower bound on the inferred score of the selected action remains larger than the upper bounds of all competing actions under the allowed trajectory-poisoning budget.

\paragraph{Summary of Criteria for Per-state Action.} The hard-bound criteria for per-state actions focus on two types of certified guarantees: perturbation radius and perturbation number. Specifically, the perturbation radius bounds allowable state perturbations within an $\ell_p$ ball under which the agent's action remains unchanged. In multi-agent scenarios, the perturbation radius is the minimum among all agents. In contrast, the perturbation number quantifies how many trajectories can be perturbed without changing the decision. All concrete bounds discussed above are summarized in Tab.~\ref{tab:det_hard_action}.

\begin{table}[!tb]
\Description{Bound details.}
\centering
\small
\caption{Details of hard bounds for per-state action.}
\resizebox{0.85\linewidth}{!}{
\begin{tabular}{c|c|c|c}
\hline
\bf Ref. & \makecell{\bf Number \\ \bf of Agent} & \bf Bounds and Conditions & \bf Noise \\
\hline

\cite{wu2022crop} & Single &
\makecell{
$\rho_t=\frac{\sigma}{2}\left(\Phi^{-1}\left(\frac{\widetilde{Q}_\theta(s_t,a_1)-V_{\min}}{V_{\max}-V_{\min}}\right)-\Phi^{-1}\left(\frac{\widetilde{Q}_\theta(s_t,a_2)-V_{\min}}{V_{\max}-V_{\min}}\right)\right)$\\
where $\widetilde{Q}_\theta$ is the smoothed Q-network with
$\widetilde{Q}_\theta(s_t,a)\in[V_{\min},V_{\max}]$}
& State \\
\hline

\cite{sun2024breaking} & Single &
\makecell{
$\rho_t=\frac{\sigma}{2}\left(\Phi^{-1}\left(\widetilde{Q}_{h,\theta}(s_t,a_1)\right)-\Phi^{-1}\left(\widetilde{Q}_{h,\theta}(s_t,a_2)\right)\right)$\\
where $\widetilde{Q}_{h,\theta}$ is the hard-smoothed Q-network
}
& State \\
\hline

\cite{nie2024improve} & Single &
\makecell{
$\rho_{\mathrm{SortRL}}(s)\geq\frac{1}{2}\operatorname{margin}(g^{\pi},s)$\\
where $g^{\pi}$ is SortRL representing Q-network.
}
& State \\
\hline

\cite{mu2023certified} & Multiple &
\makecell{
$\rho_{\mathrm{sys}}(s)=\min\{\rho_1(s),\ldots,\rho_{N_{\text{agents}}}(s)\}$,\\
$\rho_n(s)=\frac{\sigma}{2}\left(\Phi^{-1}(\underline{p_{a^{m,n}}})-\Phi^{-1}(\overline{p_{a^{r,n}}})\right)$,\\
where $a^{m,n}$ and $a^{r,n}$ are the most frequent and runner-up actions for agent $n$,\\
$\underline{p_{a^{m,n}}}$ is a lower probability bound for choosing $a^{m,n}$, and\\
$\overline{p_{a^{r,n}}}$ is an upper probability bound for choosing $a^{r,n}$}
& State \\
\hline

\cite{wu2022copa} & Single &
\makecell{
$K_{\mathrm{PARL}}=\left\lfloor\frac{n_a(s_t)-\max_{a'\neq a}\left(n_{a'}(s_t)+\mathbbm{1}\{a'<a\}\right)}{2}\right\rfloor$\\
$K_{\mathrm{TPARL}}=\min_{a'\neq a,\,a'\in\mathcal{A}}\max\left\{k\,\middle|\,\sum_{i=1}^{k}h^{(i)}_{a,a'}\leq\Delta^{\mathrm{vote}}_{a,a'}\right\}$\\
$K_{\mathrm{DPARL}}=\min\left\{K_{\mathrm{TPARL}},\min_{\substack{1\leq W^*\leq\min(W_{\max},t+1)\\W^*\neq W',\,a'\neq a,\,a''\neq a}}L_{a',a''}^{W^*,W'}\right\}$\\
where $\Delta^{\mathrm{vote}}_{a,a'}$ denotes the corresponding vote margin; more details are in Theorems 1, 3, and 8 of~\cite{wu2022copa}} & Trajectory \\
\hline

\cite{liu2025multilevel} & Single &
\makecell{
$F_1^{-1}(I_{a_t}(s_t,\mathcal{D}))>\max_{a\in\mathcal{A}\setminus\{a_t\}}F_2(I_a(s_t,\mathcal{D}))$\\
where $F_1,F_2\in\mathcal{K}$, the function family associated with ADP or RDP.} & Trajectory \\
\hline

\end{tabular}
}
\label{tab:det_hard_action}
\end{table}

\begin{discussionbox}
\paragraph{\textbf{Discussion for Hard Bound}}
Within the category of hard bounds, the difference between action value function criteria and per-state action criteria reflects a fundamental split in defense strategies: consequence-based defense versus behavioral-locking defense. Action value function criteria use a consequence-based defense by bounding the continuous outputs of the Q-network. Instead of completely forbidding action changes, these methods focus on controlling the damage. They either calculate deterministic lower bounds ($\underline{Q}_{\theta}$) to guide safe action selection under state or message noise~\cite{lutjens2020certified, sun2022romax}, or limit the maximum performance drop relative to a clean environment~\cite{sun2024beliefenriched}. In contrast, hard criteria for per-state actions enforce a behavioral-locking defense to protect the exact action choice itself. These methods find a strict safety budget in the input space within which the chosen action is guaranteed not to change. This budget is measured either as a perturbation radius for state-space attacks~\cite{wu2022crop, sun2024breaking, nie2024improve, mu2023certified} or a perturbation number for trajectory-poisoning attacks~\cite{wu2022copa, liu2025multilevel}. Ultimately, this subdivision shows that while a consequence-based defense ensures safety by controlling worst-case outcomes, a behavioral-locking defense keeps the system safe by making sure the agent's behavior never changes at critical moments.
\end{discussionbox}

\subsubsection{Overview of the Taxonomy of Certified Robustness Criteria in DRL}

The taxonomy shows that soft and hard criteria address different robustness requirements rather than simply representing weaker and stronger guarantees. Soft criteria can preserve policy flexibility by allowing limited behavioral variation under perturbations. Cumulative reward criteria characterize long-term performance through expectation, percentile, probability, or performance-degradation bounds~\cite{wu2022crop,kumar2022policy,mu2024reward,liu2025multilevel}, while per-state criteria restrict actions to a certified interval or admissible set~\cite{sun2024breaking,sun2023certifiably,wu2022copa}. These criteria can accommodate occasional action changes or multiple acceptable actions. However, cumulative guarantees may conceal individual unsafe decisions, and admissible action regions do not indicate the quality of actions within them or guarantee satisfactory long-term returns.
Hard criteria can provide deterministic and directly interpretable guarantees. Per-state criteria certify a perturbation radius or poisoning number within which the selected action remains unchanged~\cite{wu2022crop,wu2022copa,sun2024breaking,liu2025multilevel}, while action value criteria bound the worst-case value of an action or its deviation from the clean Q-function~\cite{lutjens2020certified,sun2022romax,sun2024beliefenriched}. These criteria can provide stronger local control, but they may be conservative. Action-invariance guarantees also become uninformative once the certified threshold is exceeded, whereas certified Q-value bounds do not directly guarantee action invariance or trajectory-level performance.
Overall, the choice reflects a trade-off between local behavioral control and long-term performance coverage. Hard criteria prioritize deterministic control over critical decisions, whereas soft criteria retain greater policy flexibility and provide broader performance information. Since neither category simultaneously guarantees action invariance, action quality, and cumulative performance, the appropriate criterion depends on the robustness requirements of the application.


\begin{table}[!htbp]
\centering
\scriptsize
\setlength{\tabcolsep}{1.1pt}
\renewcommand{\arraystretch}{1.15}
\caption{Methods comparison of existing certified robustness works in DRL (Abbr.: Scal. = scalability; Tight. = tightness; $--$ denotes that the original work provides insufficient evidence to assess certificate tightness;
Disc. = discrete; Cont. = continuous; Perturb. = perturbation target;
Set. = learning setting; Cert. = certification target; Dep. = dependency;
Act. = action; Ret. = return; Trans. = transition; Traj. = trajectory;
Msg. = message; Flex. = architecture-flexible; Gen. = model-agnostic;
Arch. = architecture-specific; Q-net = Q-network-specific;
Model = model-dependent; NNs = neural networks; DP = differential privacy;
FDR = false discovery rate; PAC = probably approximately correct;
SVD = singular value decomposition; MARL = multi-agent reinforcement learning;
MDP = Markov decision process; State-Act. denotes joint state-action perturbations).}
\label{tab:approach_comparison_perpaper}

\begin{adjustbox}{width=\textwidth}
\begin{tabular}{
C{1.45cm}|
C{0.55cm}|
C{0.70cm}|
C{0.70cm}|
C{0.75cm}|
C{0.95cm}|
C{0.65cm}|
C{0.95cm}|
C{0.85cm}|
C{2.35cm}|
C{2.45cm}
}
\toprule
\multirow{2}{*}{\textbf{Category}} &
\multirow{2}{*}{\textbf{Ref.}} &
\multirow{2}{*}{\textbf{Scal.}} &
\multirow{2}{*}{\textbf{Tight.}} &
\multicolumn{5}{c|}{\textbf{Applicability}} &
\multirow{2}{*}{\shortstack{\textbf{Key}\\\textbf{Assumptions}}} &
\multirow{2}{*}{\shortstack{\textbf{Deployment}\\\textbf{Limitations}}} \\
\cline{5-9}
&
&
&
&
\textbf{Action} &
\textbf{Perturb.} &
\textbf{Set.} &
\textbf{Cert.} &
\textbf{Model Dep.} &
&
\\
\midrule

\multirow{2}{1.45cm}{Hypothesis Testing}

& \cite{mu2023certified}
& High
& $--$
& Disc.
& State
& Online
& Act./Ret.
& Q-net
& Multiple hypothesis testing; FDR control
& Sampling and tree-search overhead; limited scalability with agent number
\\\cline{2-11}

& \cite{kumar2022policy}
& High
& High
& Both
& State
& Online
& Ret.
& Gen.
& Adaptive Neyman-Pearson analysis
& Sampling overhead; predefined return threshold
\\\hline

\multirow{1}{1.45cm}{Convex Optimization}
& \cite{mu2024reward}
& High
& High
& Disc.
& State
& Online
& Ret.
& Gen.
& $f$-divergence duality; nominal trajectory distribution
& Sampling and convex-optimization overhead; uncertainty set mismatch
\\
\hline

\multirow{4}{1.45cm}{Gaussian-based Smoothing}
& \cite{wu2022crop}
& High
& Low
& Disc.
& State
& Online
& Act./Ret.
& Q-net
& Smoothing distribution
& Sampling overhead
\\
\cline{2-11}

& \cite{wang2025camp}
& High
& High
& Disc.
& State
& Online
& Ret.
& Q-net
& Smoothing distribution; reliable reference Q-network
& Sampling \& retraining overhead
\\
\cline{2-11}

& \cite{sun2024breaking}
& High
& $--$
& Both
& State
& Online
& Act./Ret.
& Flex.
& Smoothing distribution
& Sampling \& retraining overhead
\\
\cline{2-11}

& \cite{liu2025multilevel}
& High
& Low
& Disc.
& \makecell{Trans.\\Traj.}
& Offline
& Act./Ret.
& Flex.
& DP stability
& Sampling, retraining, and binary-search overhead
\\\hline

\multirow{5}{1.45cm}{Lipschitz Condition}
& \cite{nie2024improve}
& Low
& $--$
& Disc.
& State
& Online
& Act.
& Arch.
& Globally Lipschitz policy network
& Specialized architecture; policy retraining
\\
\cline{2-11}

& \cite{wu2025robust}
& High
& Low
& Both
& State
& Offline
& Ret.
& Arch.
& Lipschitz reward and transition functions; globally Lipschitz policy network
& Retraining; expert data requirement
\\
\cline{2-11}

& \cite{bukharin2023robust}
& High
& $--$
& Both
& State
& Online
& Ret.
& Policy
& Lipschitz policy; bounded per-step perturbations
& Adversarial-retraining overhead; MARL instability
\\
\cline{2-11}

& \cite{pedley2025pruning}
& High
& Low
& Both
& State
& Online
& Ret.
& Policy
& Layer-wise network Lipschitz bounds; element-wise pruning
& Pruning-performance trade-off
\\
\cline{2-11}

& \cite{bharti2022provable}
& Low
& $--$
& Disc.
& State-Act.
& Online
& Ret.
& Policy
& $(\varepsilon_{\mathrm{pac}},\delta_{\mathrm{pac}})$-PAC guarantee; Lipschitz backdoor policy; subspace trigger
& Clean data requirement; SVD and projection overhead
\\
\hline

\multirow{1}{1.45cm}{Interval Bound Propagation}
& \cite{yang2024certifiably}
& High
& $--$
& Cont.
& State
& Online
& Ret.
& Model
& Sound interval abstraction; accurate learned dynamics model
& Model-learning and retraining overhead
\\
\hline

\multirow{3}{1.45cm}{Duality}
& \cite{zhang2020robust}
& High
& $--$
& Both
& State
& Online
& Act.
& Model
& NNs amenable to convex relaxation
& Robust retraining
\\
\cline{2-11}

& \cite{sun2022romax}
& High
& Low
& Cont.
& Msg.
& Online
& Q
& Q-net
& NNs amenable to convex relaxation
& Retraining; poor scaling with agents and network size
\\
\cline{2-11}

& \cite{lutjens2020certified}
& High
& $--$
& Disc.
& State
& Online
& Q/Act.
& Q-net
& NNs amenable to convex relaxation
& Optimization overhead
\\
\hline

\bottomrule
\end{tabular}
\end{adjustbox}
\end{table}

\begin{table*}[!t]
\centering
\scriptsize
\setlength{\tabcolsep}{1.1pt}
\renewcommand{\arraystretch}{1.15}
\caption{Methods comparison of existing certified robustness works in DRL (Tab.~\ref{tab:approach_comparison_perpaper} cont.).}
\label{tab:approach_comparison_perpaper_cont}

\begin{adjustbox}{width=\textwidth}
\begin{tabular}{
C{1.45cm}|
C{0.55cm}|
C{0.70cm}|
C{0.70cm}|
C{0.75cm}|
C{0.95cm}|
C{0.65cm}|
C{0.95cm}|
C{0.85cm}|
C{2.35cm}|
C{2.45cm}
}
\toprule
\multirow{2}{*}{\textbf{Category}} &
\multirow{2}{*}{\textbf{Ref.}} &
\multirow{2}{*}{\textbf{Scal.}} &
\multirow{2}{*}{\textbf{Tight.}} &
\multicolumn{5}{c|}{\textbf{Applicability}} &
\multirow{2}{*}{\shortstack{\textbf{Key}\\\textbf{Assumptions}}} &
\multirow{2}{*}{\shortstack{\textbf{Deployment}\\\textbf{Limitations}}} \\
\cline{5-9}
&
&
&
&
\textbf{Action} &
\textbf{Perturb.} &
\textbf{Set.} &
\textbf{Cert.} &
\textbf{Model Dep.} &
&
\\
\midrule

\multirow{2}{1.45cm}{Explicit Optimization Formulation}
& \cite{banihashem2023defense}
& Low
& High
& Disc.
& Reward
& Offline
& Ret.
& Model
& Known MDP model
& Attack-model dependence; optimization overhead
\\
\cline{2-11}

& \cite{sun2024beliefenriched}
& High
& $--$
& Disc.
& State
& Online
& Q/Ret.
& Q-net
& Lipschitz reward and transition functions; reliable belief or diffusion model
& Robust retraining and optimization overhead
\\
\hline

\multirow{2}{1.45cm}{Voting-based}
& \cite{wu2022copa}
& High
& High
& Disc.
& Traj.
& Offline
& Act./Ret.
& Flex.
& Sufficient voting margin
& Multiple-policy training
\\
\cline{2-11}

& \cite{sun2023certifiably}
& Low
& $--$
& Both
& Msg.
& Online
& Act.
& Flex.
& Sufficient clean message subsets
& Clean training communication; combinatorial ensemble overhead
\\
\hline

\multirow{1}{1.45cm}{Others}
& \cite{yuan2024shine}
& High
& $--$
& Both
& State-Act.
& Online
& Ret.
& Flex.
& Reliable clean state identification
& Trigger-restoration and retraining overhead; clean datasets
\\
\bottomrule
\end{tabular}
\end{adjustbox}
\end{table*}

\subsection{Cross-Method Comparison}
\label{sec:cross_paper_comparison}

To systematically compare existing certified robustness methods, we analyze them from four perspectives: methodological differences, scalability, tightness, and real-world applications. Methodological differences explain how each method formulates the certification problem and derives its certificate, while scalability and tightness characterize the computational feasibility and quality of the resulting guarantees. The application perspective jointly examines applicability, key assumptions, and deployment limitations to reflect the scope and practical constraints of each method. These comparisons are summarized in Tabs.~\ref{tab:approach_comparison_perpaper} and~\ref{tab:approach_comparison_perpaper_cont}.

\subsubsection{Comparison of Strategies under the Unified Formulation}
Based on the unified formulation in Eq.~\eqref{eq:unified_certified_objective}, we compare existing certification strategies according to four components: (i) the policy $\pi$, (ii) the perturbation specification $(x,\mathcal{B}(x,\epsilon))$, (iii) the performance objective $\mathcal{F}(\pi;\widetilde{x})$, and (iv) the bounding mechanism used to derive the final certificate. 
The policy $\pi$ reflects the action space and model dependency, such as  discrete action policies, continuous action policies, model-agnostic policies, or architecture-specific policies~\cite{sun2024breaking,yang2024certifiably,kumar2022policy,mu2024reward,nie2024improve}. The perturbation specification $(x,\mathcal{B}(x,\epsilon))$ defines the attacked component and the allowable perturbations, including perturbations to state observations~\cite{wu2022crop,lutjens2020certified}, multi-agent messages~\cite{sun2023certifiably}, reward functions~\cite{banihashem2023defense}, or trajectories~\cite{liu2025multilevel,wu2022copa}. The performance objective $\mathcal{F}(\pi;\widetilde{x})$ is associated with the certification target, such as actions~\cite{wu2022crop,nie2024improve}, cumulative rewards~\cite{kumar2022policy,mu2024reward}, or Q-values~\cite{lutjens2020certified,sun2022romax}. The final certificate is then derived using different bounding mechanisms, such as randomized smoothing~\cite{wu2022crop,sun2024breaking}, hypothesis testing~\cite{mu2023certified,kumar2022policy}, convex optimization~\cite{mu2024reward}, Lipschitz analysis~\cite{nie2024improve,wu2025robust}, interval propagation~\cite{yang2024certifiably}, convex relaxation~\cite{zhang2020robust,sun2022romax,lutjens2020certified}, minimax analysis~\cite{banihashem2023defense,sun2024beliefenriched}, or voting-based aggregation~\cite{wu2022copa,sun2023certifiably}.

\begin{table}[!tbp]
    \centering
    \caption{
    Certification-related computational complexity. 
    MU: model update; BE: bound estimation; AS: action selection;
    CR: cumulative reward certification.
    Parameters: $|\mathcal{A}|$: action-space size;
    $|\mathcal{S}_{b}|$: belief-state set size;
    $N_\text{samples}$: number of samples;
    $N_\text{agents}$: number of agents;
    $B$: batch size;
    $P_{\mathrm{net}}$: number of network parameters or connections;
    $d_{\mathrm{net}}$: number of neurons per layer;
    $d_s$: state dimension;
    $L_{\mathrm{net}}$: number of network layers;
    $I_{\mathrm{dual}}$: number of iterations for solving the fixed-dimensional dual problem;
    $I_{\mathrm{IP}}$: number of iterations of the classical dense interior-point method used for complexity estimation;
    $N_{\mathrm{atk}}$: number of attack-search iterations;
    $K_{\mathrm{sub}}$: number of subpolicies;
    $K_{\mathrm{adv}}$: number of adversarial optimization steps;
    $N_{\mathrm{pol}}$: number of randomized policy instances;
    $R_{\mathrm{bs}}$: binary-search range;
    $H_{\mathrm{diff}}$: number of diffusion steps;
    and $k$: number of messages in each message subset. 
    }
    \label{tab:complexity_comparison}

    \resizebox{\linewidth}{!}{
    \begin{tabular}{ccccc}
        \toprule
        \textbf{Ref.}
        & \textbf{Phase}
        & \textbf{Perturbation Target}
        & \textbf{Calculation Step}
        & \makecell{\textbf{Certification-related}\\ \textbf{Computational Overhead}} \\
        \midrule

        \cite{mu2023certified}
        & Certificate
        & State
        & BE
        & $O(N_{\text{agents}}N_{\text{samples}})$
        \\\hline

        \cite{kumar2022policy}
        & Certificate
        & State
        & CR
        & $O(N_{\text{samples}})$
        \\\hline

        \cite{mu2024reward}
        & Certificate
        & State
        & CR
        & $O(I_{\mathrm{dual}}N_{\text{samples}})$
        \\\hline

        \multirow{2}{*}{\cite{wu2022crop}}
        & Test
        & \multirow{2}{*}{State}
        & AS
        & $O(N_{\text{samples}})$
        \\\cline{2-2}\cline{4-5}

        & Certificate
        &
        & CR
        & $O(N_{\text{samples}})$
        \\\hline

        \multirow{2}{*}{\cite{wang2025camp}}
        & Training
        & \multirow{2}{*}{State}
        & MU
        & $O(1)$
        \\\cline{2-2}\cline{4-5}

        & Certificate
        &
        & CR
        & $O(N_{\text{samples}})$
        \\\hline

        \multirow{2}{*}{\cite{sun2024breaking}}
        & Training
        & \multirow{2}{*}{State}
        & MU
        & \makecell{
            $O(1)$ (S-DQN)\\
            $O(N_{\text{samples}})$ (S-PPO)
        }
        \\\cline{2-2}\cline{4-5}

        & Test/Certificate
        &
        & AS/BE/CR
        & $O(N_{\text{samples}})$
        \\\hline

        \cite{liu2025multilevel}
        & Certificate
        & Transition/Trajectory
        & BE/CR
        & $O(N_{\mathrm{pol}}+N_{\text{samples}}+\log R_{\mathrm{bs}})$
        \\\hline

        \cite{nie2024improve}
        & Training/Test
        & State
        & MU/AS
        & $O(L_{\mathrm{net}}d_{\mathrm{net}}\log d_{\mathrm{net}})$
        \\\hline

        \cite{wu2025robust}
        & Training/Test
        & State
        & MU/BE
        & $O(P_{\mathrm{net}})$
        \\\hline

        \cite{bukharin2023robust}
        & Training
        & State/Action
        & MU
        & $O(N_{\text{agents}}K_{\mathrm{adv}}P_{\mathrm{net}})$
        \\\hline

        \cite{pedley2025pruning}
        & Training/Test
        & State
        & Pruning/BE
        & $O(P_{\mathrm{net}})$
        \\\hline

        \cite{bharti2022provable}
        & Test
        & State
        & State Projection
        & $O(d_s^2)$
        \\\hline

        \cite{yang2024certifiably}
        & Training
        & State
        & MU
        & $O(P_{\mathrm{net}})$
        \\\hline

        \cite{zhang2020robust}
        & Training
        & State
        & MU
        & $O(P_{\mathrm{net}})$
        \\\hline

        \cite{sun2022romax}
        & Training
        & Message
        & MU
        & $O(N_{\text{agents}}BP_{\mathrm{net}})$
        \\\hline

        \cite{lutjens2020certified}
        & Test
        & State
        & BE/AS
        & $O(|\mathcal{A}|P_{\mathrm{net}})$
        \\\hline

        \cite{banihashem2023defense}
        & Training
        & Reward
        & Robust Optimization
        & \makecell{
            $O(I_{\mathrm{IP}}(|\mathcal{S}||\mathcal{A}|)^3)$\\
            (dense interior-point estimate)
        }
        \\\hline

        \multirow{2}{*}{\cite{sun2024beliefenriched}}
        & Training
        & \multirow{2}{*}{State}
        & MU
        & $O(N_{\mathrm{atk}})$
        \\\cline{2-2}\cline{4-5}

        & Test
        &
        & AS
        & $O(|\mathcal{S}_{b}|+H_{\mathrm{diff}})$
        \\\hline

        \multirow{3}{*}{\cite{wu2022copa}}
        & Training
        & \multirow{3}{*}{Trajectory}
        & MU
        & $O(K_{\mathrm{sub}})$
        \\\cline{2-2}\cline{4-5}

        & Test
        &
        & AS
        & $O(K_{\mathrm{sub}})$
        \\\cline{2-2}\cline{4-5}

        & Certificate
        &
        & CR
        & $O(K_{\mathrm{sub}})$
        \\\hline

        \cite{sun2023certifiably}
        & Test
        & Message
        & AS
        & $O\!\left(\binom{N_{\text{agents}}-1}{k}\right)$
        \\\hline

        \cite{yuan2024shine}
        & Certificate
        & State-Action
        & BE
        & $O(N_{\text{samples}}P_{\mathrm{net}})$
        \\

        \bottomrule
    \end{tabular}
    }
\end{table}

\subsubsection{Scalability}
We classify the surveyed methods as having either high or low scalability according to how their certification overhead grows with problem size. Based on different problem settings, the problem size could be sample size, network size, agent number, the number of subpolicies or auxiliary components, the state dimension, or the sizes of the action, state and state-action spaces. We consider a method to have high scalability if its 
certification overhead cost grows at most linearly with the problem size, and low scalability otherwise.

Among the twenty-one surveyed papers, seventeen papers are rated as having high scalability (shown in Tabs.~\ref{tab:approach_comparison_perpaper} and \ref{tab:approach_comparison_perpaper_cont}). Specifically, \cite{mu2023certified,kumar2022policy,mu2024reward,wu2022crop,wang2025camp,sun2024breaking,liu2025multilevel,yuan2024shine} show linear growth with the number of samples; \cite{wu2025robust,bukharin2023robust,pedley2025pruning,yang2024certifiably,zhang2020robust,sun2022romax,lutjens2020certified,yuan2024shine} have linear growth with the number of network parameters; \cite{mu2023certified,bukharin2023robust,sun2022romax} have linear growth with the number of agents; \cite{liu2025multilevel,wu2022copa,sun2024beliefenriched} have linear growth with the number of subpolicies or auxiliary components; and \cite{lutjens2020certified,sun2024beliefenriched} linearly grow with the size of state or action. Although some costs involve products of multiple problem-size dimensions, they remain linear in each dimension when the others are fixed. Detailed complexity estimates are provided in Tab.~\ref{tab:complexity_comparison}.

The remaining four out of twenty-one papers~\cite{nie2024improve,sun2023certifiably,bharti2022provable,banihashem2023defense} are rated as having low scalability (shown in Tabs.~\ref{tab:approach_comparison_perpaper} and~\ref{tab:approach_comparison_perpaper_cont}). Their superlinear or combinatorial costs arise along problem-size dimensions: network size, agent number, state dimension and state-action
space.
\begin{itemize}
    \item \textbf{Network size.} Nie et al.~\cite{nie2024improve} propose SortRL, which performs a sorting operation over $d_{\mathrm{net}}$ activations in each of $L_{\mathrm{net}}$ network layers to implement its Lipschitz-constrained architecture. Its additional cost is $O(L_{\mathrm{net}}d_{\mathrm{net}}\log d_{\mathrm{net}})$, which grows superlinearly with the network width.

    \item \textbf{Agent number.} Sun et al.~\cite{sun2023certifiably} propose a message-ablation method that evaluates all size-$k$ subsets of the $N_\text{agents}-1$ messages received by an agent. It therefore requires $O\!\left(\binom{N_\text{agents}-1}{k}\right)$ policy evaluations per decision step. This cost is $O(N_\text{agents}^k)$ for fixed $k$ and can approach exponential growth when $k$ increases proportionally with $N_\text{agents}$.

    \item \textbf{State dimension and state-action space.} Bharti et al.~\cite{bharti2022provable} project each $d_s$-dimensional state through a dense safe-subspace projection matrix, resulting in a quadratic cost of $O(d_s^2)$. Banihashem et al.~\cite{banihashem2023defense} construct a coupled occupancy-measure linear program over the state-action space. Letting $n=|\mathcal{S}||\mathcal{A}|$, its dense interior-point estimate is $O(I_{\mathrm{IP}}n^3)$, resulting in cubic growth with the number of state-action pairs.
\end{itemize}

\subsubsection{Tightness}
Since the surveyed methods address different threat models, certification targets, and robustness criteria, their certified bounds cannot be compared using a unified measure. We therefore assess the tightness of certification bounds based on the analyses and supporting evidence provided in the papers. For papers that analyze the tightness of their certified bounds, we assign high tightness when papers can construct an attack scenario under which the experimental bound either hits the certified bound or approaches the certified bound arbitrarily closely, and low tightness otherwise. Papers in Tabs.~\ref{tab:approach_comparison_perpaper} and \ref{tab:approach_comparison_perpaper_cont}, marked as $--$, neither compare their empirical robustness results with certified robustness nor analyze the conditions under which the certified bound can be hit.

As shown in Tabs.~\ref{tab:approach_comparison_perpaper} and~\ref{tab:approach_comparison_perpaper_cont}, five surveyed works~\cite{kumar2022policy,wu2022copa,banihashem2023defense,wang2025camp,mu2024reward} are rated as having high tightness and are divided into three groups according to how an instance establishes tightness. First, two works~\cite{kumar2022policy,wu2022copa} directly construct instances that hit their certified bounds. Kumar et al.~\cite{kumar2022policy} construct a one-step instance consisting of an environment, a policy, and an adversary that applies the entire perturbation budget to the first coordinate of the state. Under this construction, the probability of achieving a specified return threshold exactly equals the certified bound. Wu et al.~\cite{wu2022copa} construct poisoned datasets that change the selected action as soon as the certified poisoning threshold is exceeded, showing that the threshold is exact.
Second, Banihashem et al.~\cite{banihashem2023defense} construct a family of single-state MDPs that approach the certified bound arbitrarily closely. For any defense policy, they assign the highest true reward to a rarely selected action, while the poisoned rewards make the attacker's target action appear optimal. Through this construction, they theoretically prove that the ratio of the attack influence on the defense policy to that on the target policy can be made arbitrarily close to $1/2$, matching the factor $1/2$ in the established upper bound.
Third, the remaining two works~\cite{wang2025camp,mu2024reward} establish tightness by either inheriting the tightness guarantee of Kumar et al.'s certificate~\cite{kumar2022policy}, which is rated as having high tightness, or showing that their own certificate can be reduced to Kumar et al.'s certificate~\cite{kumar2022policy}. Wang et al.~\cite{wang2025camp} directly adopt the policy-smoothing certificate of Kumar et al.~\cite{kumar2022policy}. Therefore, the instance constructed by Kumar et al. also hits their certified bound. Mu et al.~\cite{mu2024reward} show that, under a particular choice of $f$-divergence, their general certificate reduces to the CDF-based certificate of Kumar et al.~\cite{kumar2022policy}.

As shown in Tabs.~\ref{tab:approach_comparison_perpaper} and~\ref{tab:approach_comparison_perpaper_cont}, five surveyed works~\cite{sun2022romax,wu2025robust,pedley2025pruning,wu2022crop,liu2025multilevel} are rated as having low tightness. Rather than providing instances that attain or arbitrarily approach their certified bounds, their analyses identify gaps arising from the methods or gaps observed in empirical results. Sun et al.~\cite{sun2022romax} derive their certified robustness guarantee using convex relaxation and report a gap between the relaxed and original optimization problems. Wu et al.~\cite{wu2025robust,wu2022crop} and Pedley et al.~\cite{pedley2025pruning} derive their certified bounds using Lipschitz continuity and report gaps between their Lipschitz-based estimates and the policy sensitivity. Liu et al.~\cite{liu2025multilevel} evaluate empirical attack instances and observe a gap between their certified lower bound and the performance under these instances.

\subsubsection{Application-Oriented Comparison}
\label{sec:cross_method_application}
To assess the surveyed strategies in practical applications under different threats, we analyze these works in real-world applications. 
We organize the discussion by perturbation target, each of which represents a threat in practical applications. For each perturbation target, we first describe the application risks and identify the types of certificates (see \textbf{Applicability} in Tabs.~\ref{tab:approach_comparison_perpaper} and~\ref{tab:approach_comparison_perpaper_cont}) needed to address these risks. We then examine the deployment conditions (see \textbf{Key Assumptions} in Tabs.~\ref{tab:approach_comparison_perpaper} and~\ref{tab:approach_comparison_perpaper_cont}) required to construct these certificates and the limitations (\textbf{Deployment Limitations} in Tabs.~\ref{tab:approach_comparison_perpaper} and~\ref{tab:approach_comparison_perpaper_cont}) that arise when these conditions cannot be satisfied.

\begin{itemize}

\item \textbf{State perturbations.}
State perturbations may arise from sensor noise, device faults, or malicious manipulation, causing an agent to receive incorrect environmental information and consequently take unsafe actions or suffer long-term performance degradation~\cite{lutjens2020certified,zhang2020robust,wu2022crop}. For example, an attacker may manipulate the camera input of an autonomous vehicle so that a red light is perceived as green or a pedestrian is concealed by strong light, causing unsafe acceleration and increasing collision risk~\cite{lutjens2020certified,zhang2020robust}. The risks caused by state perturbations motivate three types of certificates in the surveyed methods: action certificates guarantee that decisions such as braking, changing lanes, or maintaining a lane remain unchanged or within an action set~\cite{wu2022crop,sun2024breaking,nie2024improve,zhang2020robust,mu2023certified}; Q-value certificates bound the values of candidate actions under worst-case situations, enabling the vehicle to select the action with the highest certified lower bound, such as stopping when the traffic-light observation is uncertain~\cite{lutjens2020certified,sun2024beliefenriched,sun2022romax}; cumulative reward certificates characterize a minimum  overall safety or task completion performance when the reward function reflects safety and task completion~\cite{kumar2022policy,mu2024reward,wang2025camp,wu2025robust,bukharin2023robust,pedley2025pruning,yang2024certifiably}. Establishing these certificates requires different conditions in different strategies and introduces corresponding deployment requirements. Since this section adopts an application-oriented perspective, we organize the comparison into four practical scenarios according to the resources and information required for certification: sufficient sampling and randomization, Lipschitz constant estimation, verifiable network structures, and reliable auxiliary models.

\begin{itemize}
    \item \textbf{Scenario one: Sampling-based certification in real-time systems.}
    As shown in Tabs.~\ref{tab:approach_comparison_perpaper} and~\ref{tab:approach_comparison_perpaper_cont}, six surveyed methods~\cite{mu2023certified,kumar2022policy,mu2024reward,wu2022crop,wang2025camp,sun2024breaking} rely on extensive sampling to construct certificates against state perturbations. In real-world applications such as autonomous driving and physical robot control~\cite{chen2022interpretable,haarnoja2024learning}, repeatedly evaluating perturbed policies or collecting complete trajectories on physical systems can be costly and pose safety risks~\cite{sandha2021sim2real}, while online certification must also avoid delaying time-critical decisions~\cite{yang2020data}. Practical deployment therefore requires a safe platform for repeated interactions, such as a high-fidelity simulator~\cite{dosovitskiy2017carla}, together with sufficient sampling capacity and low-latency parallel computing resources.

    \item \textbf{Scenario two: Lipschitz constant estimation.}
    As shown in Tabs.~\ref{tab:approach_comparison_perpaper} and~\ref{tab:approach_comparison_perpaper_cont}, four surveyed methods~\cite{nie2024improve,wu2025robust,bukharin2023robust,pedley2025pruning} use Lipschitz constants to construct certificates against state perturbations. In applications such as closed-loop robotic control and multi-agent traffic-light control~\cite{yang2020data,bukharin2023robust}, small errors in joint states, velocities, or traffic-flow observations may be amplified by the policy, causing substantial changes in control actions. Lipschitz constants are used to bound this amplification. Obtaining these constants involves two types of functions. For policy networks~\cite{pedley2025pruning,virmaux2018lipschitz,fazlyab2019efficient}, deployment requires white-box access to the network and the computation of certified upper bounds using layer-wise operator norms. For environmental reward and transition functions~\cite{wu2025robust}, exact analytical models are generally unavailable in physical systems. Deployment therefore requires representative state-action-reward-next-state data to construct a differentiable environment model, quantify its modeling error, and estimate its Lipschitz upper bounds using appropriate bound-computation techniques. In robotic or traffic-light control~\cite{yang2020data,bukharin2023robust}, overestimated constants may produce certified perturbation radii too small to cover realistic sensor errors, whereas insufficient data coverage or unbounded modeling errors may prevent the certificate from applying to the actual system dynamics, leaving the robustness of control actions or coordinated behavior unguaranteed.
    
    \item \textbf{Scenario three: Verifiable network structures.}
    As shown in Tabs.~\ref{tab:approach_comparison_perpaper} and~\ref{tab:approach_comparison_perpaper_cont}, three surveyed methods~\cite{zhang2020robust,sun2022romax,lutjens2020certified} use duality-based convex relaxation to construct certificates for neural-network outputs under bounded input perturbations. For example, in robot navigation through pedestrian-rich environments~\cite{everett2021collision}, a DRL controller must select collision-avoidance actions in real time from potentially noisy observations of pedestrian positions and velocities. To select the action with the highest certified Q-value lower bound, the controller must compute neural-network output bounds for all candidate actions~\cite{lutjens2020certified}. These methods relax nonlinear activation functions using convex lower and upper bounds and propagate the resulting bounds through the network~\cite{wong2018provable}. Practical deployment therefore requires white-box access to the network and verification tools supporting its architecture and operations. If the deployed network contains unsupported activation functions or operations, its architecture must be modified or corresponding bound-computation modules must be developed; otherwise, the system cannot obtain reliable output bounds or use the certificate to select a collision-avoidance action.

    \item \textbf{Scenario four: Reliable auxiliary models.}
    As shown in Tabs.~\ref{tab:approach_comparison_perpaper} and~\ref{tab:approach_comparison_perpaper_cont}, three surveyed methods~\cite{wang2025camp,yang2024certifiably,sun2024beliefenriched} depend on additional reference networks or environment models beyond the policy being certified. In autonomous driving~\cite{chen2022interpretable}, a DRL policy selects braking, acceleration, or lane-changing actions from sensor observations. Directly training the driving decision network to enlarge its certified radius may overestimate the long-term returns of candidate actions, making suboptimal actions appear preferable~\cite{wang2025camp}. An additional reference network is therefore trained through conventional temporal-difference learning to provide more reliable estimates of the long-term returns of different driving actions and calibrate the certified decision network~\cite{wang2025camp}. Moreover, the certified policy alone cannot infer the true state corresponding to a perturbed observation or predict how state uncertainty propagates over a future journey. State-related auxiliary models are therefore required to recover plausible true states and characterize their future evolution~\cite{yang2024certifiably,sun2024beliefenriched}. Deployment requires representative driving data to train and validate these auxiliary models. If the reference action-evaluation network or state-related auxiliary models are inaccurate, unsafe acceleration or lane-changing actions may be assigned excessively high long-term returns, while future collision risks may not be correctly captured, preventing the resulting certificate from guaranteeing driving safety.

\end{itemize}

\item \textbf{State-action perturbations.}
State-action perturbations commonly arise in backdoor attacks, where a policy learns an association between a trigger-bearing state and an attacker-designated action during training, which is then activated by the trigger during deployment~\cite{yuan2024shine,bharti2022provable}. For example, a visual trigger placed on a roadside sign may activate a backdoored autonomous-driving policy and cause the vehicle to accelerate when it should stop, potentially resulting in a collision and compromising the overall safety of the journey. Existing methods mainly certify the resulting cumulative reward degradation for state-action perturbations~\cite{yuan2024shine,bharti2022provable}. The main practical issue is the need for a reliable clean reference dataset; we therefore analyze this deployment scenario below.

\begin{itemize}
    \item \textbf{Scenario: A reliable clean driving reference dataset.}
    As shown in Tabs.~\ref{tab:approach_comparison_perpaper} and~\ref{tab:approach_comparison_perpaper_cont}, two surveyed methods~\cite{bharti2022provable,yuan2024shine} use clean reference data to construct cumulative-reward certificates against backdoor attacks. In autonomous driving~\cite{chen2022interpretable}, clean reference data should include normal road signs, traffic signals, vehicle states, and driving trajectories. Clean states and trajectories from normal journeys provide a benign reference for purifying potentially triggered observations, identifying trigger-induced abnormal driving behavior, and restoring normal driving decisions, thereby supporting certification of cumulative-reward degradation over an entire journey~\cite{bharti2022provable,yuan2024shine}. Practical deployment therefore requires collecting, screening, and maintaining uncontaminated data covering diverse traffic, weather, and road conditions. If the clean data are contaminated or fail to cover actual driving states, the system may be unable to purify triggered observations or identify abnormal driving behavior accurately. Consequently, a triggered roadside sign may still cause unsafe acceleration, and the resulting cumulative-reward certificate may not reflect actual driving safety.
\end{itemize}

\item \textbf{Reward and trajectory perturbations.}
We discuss these perturbations together because both corrupt the offline data used to train an agent but operate at different granularities: reward perturbations modify reward signals, whereas trajectory perturbations modify, insert, or remove complete interaction sequences~\cite{banihashem2023defense,wu2022copa}. For example, an autonomous-driving policy may be trained on logged journeys in which an attacker modifies collision penalties or inserts and removes entire driving trajectories. The resulting policy may assign high values to unsafe behavior and make dangerous decisions after deployment~\cite{banihashem2023defense,wu2022copa}. Existing methods provide action and cumulative reward certificates against these threats~\cite{banihashem2023defense,wu2022copa}: action certificates guarantee that, when the number of poisoned trajectories is bounded, a driving decision remains unchanged or belongs to a certified action set~\cite{wu2022copa}; cumulative-reward certificates bound the expected return or its degradation under reward or trajectory poisoning~\cite{banihashem2023defense,wu2022copa}. The practical application of these certificates primarily depends on two conditions: whether an explicit and tractable environment model is available and whether multiple independent sub-policies can be trained and deployed. We therefore consider the following two scenarios:

\begin{itemize}
    \item \textbf{Scenario one: A known and tractable environment model.}
    As shown in Tabs.~\ref{tab:approach_comparison_perpaper} and~\ref{tab:approach_comparison_perpaper_cont}, one surveyed method~\cite{banihashem2023defense} requires a known finite MDP to certify cumulative reward against reward poisoning. Consider traffic-signal control at an isolated intersection~\cite{wei2018intellilight}, where states describe vehicle queues and signal phases, actions maintain or switch the current phase, and rewards penalize delays, congestion, and unsafe switching. Manipulating these rewards during training may cause inefficient or unsafe signal control. Given explicit transition and reward functions, the method evaluates the worst-case effect of reward poisoning and provides a lower bound on long-term traffic performance~\cite{banihashem2023defense}. More generally, deployment requires a finite and tractable representation of the state and action spaces, transition probabilities, reward function, and poisoning model. The method is therefore more suitable for small and stable environments that can be discretely modeled; in high-dimensional, continuous, or changing environments, model construction and optimization become difficult, and model mismatch may make the certificate inapplicable.

   \item \textbf{Scenario two: Multiple independently trainable subpolicies.}
   As shown in Tabs.~\ref{tab:approach_comparison_perpaper} and~\ref{tab:approach_comparison_perpaper_cont}, one surveyed method ~\cite{wu2022copa} constructs certificates against trajectory poisoning by aggregating independently trained subpolicies. In a DRL-based recommender system~\cite{liu2020state}, each user session forms a trajectory containing recommended items and user feedback, such as clicks, viewing time, or purchases. Logged sessions can be partitioned into disjoint subsets, with one subpolicy trained on each subset. During deployment, aggregating the outputs of these subpolicies makes it possible to certify that the selected item remains unchanged and that the cumulative return derived from subsequent clicks, viewing time, or purchases remains above a certified lower bound when the number of poisoned sessions is bounded~\cite{wu2022copa}. Practical deployment therefore requires sufficient offline interaction data and resources for training, storing, and evaluating multiple subpolicies. Aggregating their outputs may also introduce decision latency as the number and size of the subpolicies increase.
\end{itemize}

\item \textbf{Message perturbations.}
Message perturbations occur when information exchanged among agents is corrupted, spoofed, or lost, potentially resulting in unsafe coordination~\cite{sun2023certifiably}. For example, in a cooperative drone search, an attacker may falsify one drone's position or flight direction, causing other drones to adjust their routes incorrectly, reduce search coverage, disrupt the formation, or even collide. To address this threat, the existing method provides action certificates under a prescribed message-corruption budget, guaranteeing that the resulting action remains within an action set or bound supported by benign message subsets~\cite{sun2023certifiably}. Constructing these certificates requires evaluating and aggregating multiple message subsets, leading to the following deployment scenario:

\begin{itemize}
    \item \textbf{Scenario: Combinatorial message-subset evaluation.}
    As shown in Tabs.~\ref{tab:approach_comparison_perpaper} and~\ref{tab:approach_comparison_perpaper_cont}, one surveyed method~\cite{sun2023certifiably} constructs action certificates against message perturbations by evaluating different subsets of received messages. Consider a robot swarm performing cooperative search, where each robot exchanges messages about its position, motion direction, and target information with neighboring robots to coordinate movement~\cite{huttenrauch2018local}. Since corrupted messages cannot be identified in advance, each robot must evaluate its policy on multiple message subsets and aggregate the resulting actions. As the number of robots increases, the number of message subsets requiring evaluation grows combinatorially; moreover, the aggregated action can be certified only when sufficiently many message subsets remain benign~\cite{sun2023certifiably}. Practical deployment therefore requires onboard parallel-computing resources capable of completing these evaluations within each control cycle. Insufficient computing capacity may delay formation or collision-avoidance actions, limiting applicability to large robot swarms.
\end{itemize}

\end{itemize}

\section{Empirical Evaluation for DRL Certified Robustness}
\label{sec:metrics}

This section reviews the empirical evaluation of certified robustness in DRL from four aspects. We first summarize commonly used evaluation metrics and experimental environments, and then analyze the underlying DRL models used as certification targets or reference baselines. Finally, we discuss the limitations of experiments in certified robustness DRL.

\subsection{Evaluation Metrics}

To evaluate certified robustness in DRL, we summarize seven commonly used metrics ($e_1$-$e_7$) from the surveyed studies in Tab.~\ref{tab:benchmark-summary}. These metrics are grouped into three categories: reward-related metrics ($e_1$ to $e_3$), radius-related metrics ($e_4$ and $e_5$), and environment-related metrics ($e_6$ and $e_7$). 

\begin{itemize}
    \item \textbf{Reward-related metrics ($e_1$ to $e_3$).}
    These metrics evaluate policy performance using rewards at the episode or step level. Average reward ($e_1$) is broadly applicable, whereas the certified reward lower bound ($e_2$) and reward per step ($e_3$) are used in more specialized settings.
    
    \begin{itemize}
        \item \textbf{$e_1$: Average reward.}
        This metric measures the average natural or perturbed reward achieved by the evaluated policy~\cite{mu2023certified,kumar2022policy,mu2024reward,wu2022crop,wang2025camp,sun2024breaking,liu2025multilevel,nie2024improve,wu2025robust,bukharin2023robust,pedley2025pruning,bharti2022provable,yang2024certifiably,zhang2020robust,sun2022romax,lutjens2020certified,banihashem2023defense,sun2024beliefenriched,wu2022copa,sun2023certifiably,yuan2024shine}. As shown in Tab.~\ref{tab:benchmark-summary}, it is reported by all surveyed studies because reward is the standard performance objective in DRL, can be computed directly from evaluation trajectories, and supports comparisons across different environments and certificate forms.
        
        \item \textbf{$e_2$: Average certified reward lower bound.}
        This metric evaluates the average certified lower bound on rewards under noise and is reported only by Yang et al.~\cite{yang2024certifiably}. Evaluating this metric requires estimating worst-case rewards over possible perturbations and trajectory realizations. Yang et al.~\cite{yang2024certifiably} estimate it using finite samples, which may not exactly reproduce the population-level theoretical lower bound. These computational requirements limit its broader adoption.
        
        \item \textbf{$e_3$: Reward per step.}
        This metric records the reward obtained at each time step and is reported only by Sun et al.~\cite{sun2022romax}. It is designed for mixed cooperative-competitive multi-agent settings, in which agents and adversaries receive separate step-wise rewards and the final score is obtained by summing these rewards. The dependence on this specific environment structure limits its applicability to other DRL settings.
    \end{itemize}
    
    \item \textbf{Radius-related metrics ($e_4$ and $e_5$).}
    The two metrics evaluate the size or practical coverage of certified perturbation bounds. The certified ratio ($e_4$) measures how frequently a required radius is achieved, whereas the certified radius ($e_5$) directly reports the maximum certifiable perturbation magnitude.
    
    \begin{itemize}
        \item \textbf{$e_4$: Certified ratio of actions.}
        The certified ratio $\zeta_\rho$ is the percentage of time steps for which the certified radius $\rho_t$ is at least a specified threshold $c$~\cite{wu2022crop,liu2025multilevel,wu2022copa}, i.e.,
        $
        \zeta_\rho =
        \frac{1}{H}
        \sum_{t=0}^{H-1}
        \mathbbm{1}\{\rho_t \geq c\}.
        $
        This metric is also referred to as the stability ratio in some studies. In offline settings, the radius may instead represent the certified number of perturbed trajectories or transitions. The certified ratio is reported by three studies~\cite{wu2022crop,liu2025multilevel,wu2022copa}, accounting for half of the six studies that provide hard per-state action criteria~\cite{wu2022crop,sun2024breaking,nie2024improve,mu2023certified,wu2022copa,liu2025multilevel}. It is therefore relatively commonly used to evaluate per-state action certificates in discrete-action settings.
        
        \item \textbf{$e_5$: Certified radius of state perturbations.}
        This metric directly reports the maximum perturbation magnitude within which a desired property, such as action invariance, is guaranteed~\cite{mu2023certified}. It is reported only by Mu et al.~\cite{mu2023certified}, who analyze how parameters such as the smoothing variance affect the certified radius. However, the radius alone does not indicate how frequently the actual perturbation falls within the certified range. In comparison, the certified ratio ($e_4$) directly reports the proportion of time steps for which the required guarantee holds, making $e_5$ less actionable when reported alone.
    \end{itemize}
    
    \item \textbf{Environment-related metrics ($e_6$ and $e_7$).}
    The two metrics evaluate outcomes defined by the corresponding environment. The number of unacceptable failures ($e_6$) captures safety-critical events, whereas win rate ($e_7$) captures episodic success in game environments.
    
    \begin{itemize}
        \item \textbf{$e_6$: Number of unacceptable failures of evaluated agent.}
        This metric counts explicitly defined safety-critical outcomes, such as collisions~\cite{lutjens2020certified}. It is reported only by L\"utjens et al.~\cite{lutjens2020certified}. Since its use requires the environment to provide a clear definition of unacceptable failure, it is highly task-specific and is not directly applicable to many DRL environments.
        
        \item \textbf{$e_7$: Win rate of the evaluated agent.}
        Win rate is defined as the proportion of wins over the total number of evaluated episodes~\cite{kumar2022policy,wang2025camp,yuan2024shine}. Since each game episode produces a success or failure outcome, win rate provides a natural environment-level metric for these settings.
    \end{itemize}
\end{itemize}

\subsection{Experimental Environments}
Having fixed the evaluation metrics, we next turn to the environments in which robustness is tested. The `Environments' column of Tab.~\ref{tab:benchmark-summary} summarizes the experimental environments used in the surveyed studies. Based on their adoption frequencies, we divide these environments into two categories: widely adopted environments (used in over four of the 21 papers) and less frequently adopted environments (used in four or fewer papers). Atari games, Classic Control, and MuJoCo, all provided through OpenAI Gym~\cite{brockman2016openai}, constitute the first category, while the remaining environments constitute the second category.

The widespread adoption of Atari games, Classic Control, and MuJoCo can be attributed to their standardized OpenAI Gym~\cite{brockman2016openai} implementations, complementary action spaces, and different levels of task complexity. Atari games provide diverse discrete-action tasks, whereas MuJoCo provides physics-based continuous-control tasks. Classic Control contains relatively simple and low-dimensional tasks, reducing the computational cost of generating and evaluating robustness certificates. Together, these environments cover both discrete and continuous action spaces and support the evaluation of cumulative-reward, per-state action, and action-value certificates~\cite{kumar2022policy,yang2024certifiably,wu2022crop,sun2024breaking,sun2024beliefenriched}. Their standardized interfaces also facilitate reproducible evaluation and comparison across certified robustness methods.

The environments in the second category are less frequently adopted mainly because of their narrower task coverage, specialized modeling requirements, or focus on multi-agent problems. Highway~\cite{highway-env} and Collision Avoidance~\cite{lutjens2020certified} target specific autonomous-driving or navigation tasks; compared with environment families containing multiple standardized tasks, such as Atari games and MuJoCo~\cite{brockman2016openai}, they provide less task diversity. Navigation and Grid World~\cite{banihashem2023defense} are small finite MDPs used to evaluate certification against reward poisoning; their explicit transition and reward models enable tractable optimization but limit their use in large-scale or continuous environments. Multi-Agent Particle~\cite{lowe2017multi}, Traffic Light Control~\cite{bukharin2023robust}, and Food Collector and Inventory Manager~\cite{sun2023certifiably} primarily evaluate coordination or communication among multiple agents. Their adoption remains limited because certified robustness in multi-agent DRL has been studied less extensively than in single-agent settings.

\subsection{Commonly Used Underlying DRL Models} 
The evaluation of certified robustness in DRL depends not only on the selected metrics and environments but also on the DRL baseline models. As shown in the `Baseline Models' column of Tab.~\ref{tab:benchmark-summary}, the underlying DRL models serve two roles, namely certification target models and reference models.
First, every surveyed study in Tab.~\ref{tab:benchmark-summary} uses one or more DRL models on which its certification method is implemented; we refer to these DRL models as certification target models. Second, some studies~\cite{mu2023certified,mu2024reward,wang2025camp,sun2024breaking,nie2024improve,bukharin2023robust,yang2024certifiably,sun2024beliefenriched,yuan2024shine} additionally introduce existing DRL models or methods as references for cross-method comparison; and we refer to these DRL models as reference models. We discuss two types of DRL models separately below.

For certification target models, we analyze their adoption frequencies and model types. Regarding adoption frequencies, as shown in Tab.~\ref{tab:benchmark-summary}, DQN~\cite{mnih2013playing} and PPO~\cite{schulman2017proximal} are frequently adopted, appearing in twelve and eight out of the twenty-one surveyed studies, respectively. Both are fundamental DRL models and are together sufficiently representative to serve as testbeds for validating the proposed certificates, as certified robustness aims to formally bound changes in the decisions or performance of existing policies between clean and perturbed conditions rather than develop new underlying DRL algorithms~\cite{wu2022crop,sun2024breaking}.
Other certification target models in Tab.~\ref{tab:benchmark-summary} are less frequently adopted, as they are used in settings that have been investigated by fewer certified robustness studies, including multi-agent systems using VDN~\cite{sunehag2018value}, QMIX~\cite{rashid2020monotonic}, COMA~\cite{foerster2018counterfactual}, and MADDPG~\cite{lowe2017multi}; offline-policy certification against data poisoning using IQL~\cite{kostrikov2022offline}, C51~\cite{bellemare2017distributional}, and QR-DQN~\cite{dabney2018distributional}; and model-based cumulative-reward certification using MBPO~\cite{janner2019trust}.
Additionally, the certification target models in Tab.~\ref{tab:benchmark-summary} are grouped based on their robustness characteristics: no explicit robustness enhancement (natural DRL models), empirically demonstrated robustness under adversarial attacks (empirically robust DRL models), or formal robustness guarantees (certified robust DRL models). Natural DRL models (superscript $^1$ in Tab.~\ref{tab:benchmark-summary}), such as DQN~\cite{mnih2013playing} and PPO~\cite{schulman2017proximal}, provide standard policies on which the proposed certification methods directly establish formal guarantees. Empirically robust DRL models (superscript $^2$ in Tab.~\ref{tab:benchmark-summary}), including GaussAug~\cite{kos2017delving}, AdvTrain~\cite{behzadan2017whatever}, Grad-DQN~\cite{DBLP:conf/atal/PattanaikTLBC18}, RADIALRL~\cite{oikarinen2021robust}, and M3DDPG~\cite{li2019robust}, are used to examine whether robustness observed under tested attacks can be reflected in formal certificates. Certified robust DRL models (superscript $^3$ in Tab.~\ref{tab:benchmark-summary}), including SA-DQN~\cite{zhang2020robust} and CARRL~\cite{lutjens2020certified}, are used to test whether newly proposed certification methods can certify additional robustness criteria for policies already supported by formal guarantees.

For reference models, as shown in Tab.~\ref{tab:benchmark-summary}, some studies~\cite{mu2023certified,mu2024reward,wang2025camp,sun2024breaking,nie2024improve,bukharin2023robust,yang2024certifiably,sun2024beliefenriched,yuan2024shine} introduce models or methods for cross-method comparison. The reference models also fall into three categories. Natural DRL models (superscript $^1$ in Tab.~\ref{tab:benchmark-summary}), such as NoisyNet~\cite{fortunato2018noisy} and QCOMBO~\cite{zhang2020integrating}, and empirically robust models (superscript $^2$ in Tab.~\ref{tab:benchmark-summary}), such as RADIALRL~\cite{oikarinen2021robust}, WocaRRL~\cite{liang2022efficient}, and M3DDPG~\cite{li2019robust}, are both used to compare performance under tested attacks; the former provide non-robust references, whereas the latter represent existing empirical defenses. Certified robust DRL models (superscript $^3$ in Tab.~\ref{tab:benchmark-summary}), such as CROP~\cite{wu2022crop}, SA-DQN, and SA-PPO~\cite{zhang2020robust}, are used not only to compare performance under attacks but also to compare formal robustness guarantees, such as certified radii or cumulative reward bounds.

\begin{table*}[!tb]
\centering
\scriptsize
\setlength{\tabcolsep}{1.5pt}
\renewcommand{\arraystretch}{1.05}
\caption{Summary of benchmark metrics, environments, and baseline models.
A solid circle (\protect\CIRCLE) indicates that the corresponding metric is reported,
whereas a dash (-) indicates that it is not reported.
T and R denote certification target and reference models, respectively;
superscripts $^1$, $^2$, and $^3$ denote natural, empirically robust,
and certified robust DRL models.}
\begin{tabularx}{\textwidth}{
@{}c|
ccc|
cc|
cc|
>{\raggedright\arraybackslash}p{2.45cm}|
>{\raggedright\arraybackslash}X@{}}
\toprule
\multirow{2}{*}{\textbf{Ref.}}
& \multicolumn{3}{c|}{\makecell{\textbf{Reward-}\\\textbf{related}}}
& \multicolumn{2}{c|}{\makecell{\textbf{Radius-}\\\textbf{related}}}
& \multicolumn{2}{c|}{\makecell{\textbf{Env-}\\\textbf{related}}}
& \multirow{2}{*}{\textbf{Environments}}
& \multirow{2}{*}{\textbf{Baseline Models (T:Certification Target Models/R:Reference Models)}} \\
\cline{2-8}
& $e_1$ & $e_2$ & $e_3$
& $e_4$ & $e_5$
& $e_6$ & $e_7$
& & \\
\midrule

\cite{mu2023certified}
& \CIRCLE & - & - & - & \CIRCLE & - & -
& Atari games
& \textit{T:} SA-DQN$^{3}$ (PGD/CVX)~\cite{zhang2020robust},
VDN$^{1}$~\cite{sunehag2018value},
QMIX$^{1}$~\cite{rashid2020monotonic};
\textit{R:} CROP$^{3}$~\cite{wu2022crop} \\
\hline

\cite{kumar2022policy}
& \CIRCLE & - & - & - & - & - & \CIRCLE
& Atari games, Classic Control
& \textit{T:} DQN$^{1}$~\cite{mnih2013playing},
DDPG$^{1}$~\cite{lillicrap2016continuous} \\
\hline

\cite{mu2024reward}
& \CIRCLE & - & - & - & - & - & -
& Atari games, Classic Control
& \textit{T:} DQN$^{1}$~\cite{mnih2013playing},
DDPG$^{1}$~\cite{lillicrap2016continuous};
\textit{R:} CROP$^{3}$~\cite{wu2022crop} \\
\hline

\cite{wu2022crop}
& \CIRCLE & - & - & \CIRCLE & - & - & -
& Atari games, Highway, Classic Control
& \textit{T:} DQN$^{1}$~\cite{mnih2013playing},
GaussAug$^{2}$~\cite{kos2017delving},
AdvTrain$^{2}$~\cite{behzadan2017whatever},
NoisyNet$^{1}$~\cite{fortunato2018noisy},
Grad-DQN$^{2}$~\cite{DBLP:conf/atal/PattanaikTLBC18},
SA-DQN$^{3}$~\cite{zhang2020robust},
RADIALRL$^{2}$~\cite{oikarinen2021robust},
CARRL$^{3}$~\cite{lutjens2020certified} \\
\hline

\cite{wang2025camp}
& \CIRCLE & - & - & - & - & - & \CIRCLE
& Classic Control, Atari games
& \textit{T:} DQN$^{1}$~\cite{mnih2013playing};
\textit{R:} GaussAug$^{2}$~\cite{kos2017delving},
NoisyNet$^{1}$~\cite{fortunato2018noisy} \\
\hline

\cite{sun2024breaking}
& \CIRCLE & - & - & - & - & - & -
& Atari games, MuJoCo
& \textit{T:} DQN$^{1}$~\cite{mnih2013playing},
PPO$^{1}$~\cite{schulman2017proximal};
\textit{R:} WocaRRL$^{2}$~\cite{liang2022efficient},
PA-ATLA$^{2}$~\cite{sun2022who},
RADIALRL$^{2}$~\cite{oikarinen2021robust},
ATLA$^{2}$~\cite{zhang2021atla},
SA-DQN$^{3}$~\cite{zhang2020robust} \\
\hline

\cite{liu2025multilevel}
& \CIRCLE & - & - & \CIRCLE & - & - & -
& Atari games
& \textit{T:} DQN$^{1}$~\cite{mnih2013playing},
IQL$^{1}$~\cite{kostrikov2022offline},
C51$^{1}$~\cite{bellemare2017distributional} \\
\hline

\cite{nie2024improve}
& \CIRCLE & - & - & - & - & - & -
& Classic Control, Atari games
& \textit{T:} PPO$^{1}$~\cite{schulman2017proximal},
DQN$^{1}$~\cite{mnih2013playing},
A3C$^{1}$~\cite{mnih2016asynchronous};
\textit{R:} RS-DQN$^{2}$~\cite{fischer2019online},
CROP$^{3}$~\cite{wu2022crop},
SA-DQN$^{3}$~\cite{zhang2020robust},
WocaRRL$^{2}$~\cite{liang2022efficient},
RADIALRL$^{2}$~\cite{oikarinen2021robust} \\
\hline

\cite{wu2025robust}
& \CIRCLE & - & - & - & - & - & -
& Classic Control, MuJoCo
& \textit{T:} PPO$^{1}$~\cite{schulman2017proximal},
TD3$^{1}$~\cite{fujimoto2018addressing} \\
\hline

\cite{bukharin2023robust}
& \CIRCLE & - & - & - & - & - & -
& Multi-agent particle, Traffic Light Control
& \textit{T:} COMA$^{1}$~\cite{foerster2018counterfactual},
MADDPG$^{1}$~\cite{lowe2017multi},
Mean-field MADDPG$^{1}$~\cite{li2021permutation};
\textit{R:} QCOMBO$^{1}$~\cite{zhang2020integrating},
M3DDPG$^{2}$~\cite{li2019robust},
Baseline-Gaussian$^{2}$,
RMA3C$^{2}$~\cite{han2024what} \\
\hline

\cite{pedley2025pruning}
& \CIRCLE & - & - & - & - & - & -
& MuJoCo
& \textit{T:} PPO$^{1}$~\cite{schulman2017proximal} \\
\hline

\cite{bharti2022provable}
& \CIRCLE & - & - & - & - & - & -
& Atari games
& \textit{T:} PPO$^{1}$~\cite{schulman2017proximal} \\
\hline

\cite{yang2024certifiably}
& \CIRCLE & \CIRCLE & - & - & - & - & -
& MuJoCo
& \textit{T:} MBPO$^{1}$~\cite{janner2019trust};
\textit{R:} SA-PPO$^{3}$~\cite{zhang2020robust},
RADIAL-PPO$^{2}$~\cite{oikarinen2021robust} \\
\hline

\cite{zhang2020robust}
& \CIRCLE & - & - & - & - & - & -
& MuJoCo
& \textit{T:} PPO$^{1}$~\cite{engstrom2020implementation},
DDPG$^{1}$~\cite{lillicrap2016continuous},
Double DQN$^{1}$~\cite{van2016deep} \\
\hline

\cite{sun2022romax}
& \CIRCLE & - & \CIRCLE & - & - & - & -
& Multi-Agent Particle
& \textit{T:} MADDPG$^{1}$~\cite{lowe2017multi},
M3DDPG$^{2}$~\cite{li2019robust} \\
\hline

\cite{lutjens2020certified}
& \CIRCLE & - & - & - & - & \CIRCLE & -
& Collision Avoidance
& \textit{T:} DQN$^{1}$~\cite{mnih2015human} \\
\hline

\cite{banihashem2023defense}
& \CIRCLE & - & - & - & - & - & -
& Navigation, Grid World
& \textit{T:} DQN$^{1}$~\cite{mnih2013playing} \\
\hline

\cite{sun2024beliefenriched}
& \CIRCLE & - & - & - & - & - & -
& Atari games
& \textit{T:} DQN$^{1}$~\cite{mnih2013playing};
\textit{R:} SA-DQN$^{3}$~\cite{zhang2020robust},
WocaRRL$^{2}$~\cite{liang2022efficient},
RADIALRL$^{2}$~\cite{oikarinen2021robust} \\
\hline

\cite{wu2022copa}
& \CIRCLE & - & - & \CIRCLE & - & - & -
& Atari games, Highway
& \textit{T:} DQN$^{1}$~\cite{mnih2013playing},
QR-DQN$^{1}$~\cite{dabney2018distributional},
C51$^{1}$~\cite{bellemare2017distributional} \\
\hline

\cite{sun2023certifiably}
& \CIRCLE & - & - & - & - & - & -
& Food Collector, Inventory Manager
& \textit{T:} PPO$^{1}$~\cite{engstrom2020implementation},
QMIX$^{1}$~\cite{rashid2020monotonic} \\
\hline

\cite{yuan2024shine}
& \CIRCLE & - & - & - & - & - & \CIRCLE
& Atari games
& \textit{T:} PPO$^{1}$~\cite{schulman2017proximal},
DQN$^{1}$~\cite{mnih2013playing},
A3C$^{1}$~\cite{mnih2016asynchronous},
QMIX$^{1}$~\cite{rashid2020monotonic},
COMA$^{1}$~\cite{foerster2018counterfactual};
\textit{R:} STRIP$^{2}$~\cite{gao2019strip},
NC$^{2}$~\cite{wang2019neural},
FeatureRE$^{2}$~\cite{wang2022rethinking} \\
\bottomrule
\end{tabularx}
\label{tab:benchmark-summary}
\end{table*}

\subsection{Discussion on Current Experimental Setups}

Despite the increasing diversity of benchmark environments, current evaluations remain limited in terms of benchmark scale, certification overhead, and fair comparison across methods. Specifically, we first discuss the unique limitations of discrete- and continuous-action settings, and then discuss the limitations common to both settings.

For discrete action DRL, existing evaluations~\cite{mu2023certified,kumar2022policy,mu2024reward,wu2022crop,wang2025camp,sun2024breaking,liu2025multilevel,nie2024improve,bharti2022provable,banihashem2023defense,sun2024beliefenriched,wu2022copa,yuan2024shine} are commonly conducted on Atari games, Classic Control, Grid World, and Highway. These environments usually have relatively small action spaces and often allow efficient action enumeration or trajectory search, which facilitates action certification~\cite{zhang2020robust,wu2022crop,banihashem2023defense}. However, they provide limited evidence of scalability to tasks with large discrete action spaces, long decision horizons, or complex transition structures. Although Atari introduces high-dimensional visual observations, its dynamics are fixed and its action spaces remain relatively small~\cite{mnih2015human,wu2022crop,sun2024breaking}.

For continuous action DRL, current experimental setups~\cite{kumar2022policy,mu2024reward,sun2024breaking,wu2025robust,bukharin2023robust,pedley2025pruning,yang2024certifiably,zhang2020robust,sun2022romax,sun2023certifiably} provide only limited evidence of scalability and practical applicability. Existing evaluations are dominated by MuJoCo locomotion tasks, whose state and action dimensions remain moderate and whose observations are typically low-dimensional vectors~\cite{sun2024breaking,wu2025robust,pedley2025pruning,yang2024certifiably,zhang2020robust}. In addition, although action-level robustness is sometimes formulated through certified action sets~\cite{zhang2020robust}, these sets are rarely characterized in the main experiments, making it difficult to assess their tightness and practical meaning. Some cumulative reward guarantees also rely on Lipschitz or discrepancy bounds for the policy, reward function, transition dynamics, or learned environment model~\cite{kumar2022policy,mu2024reward,yang2024certifiably}, but such constants are often unavailable or difficult to estimate tightly in complex environments~\cite{mu2024reward,yang2024certifiably}. Consequently, the theoretical lower bounds cannot always be fully instantiated or validated against the true environment dynamics~\cite{yang2024certifiably}.

Another limitation is the insufficient evaluation of certification overhead and scalability. Existing studies~\cite{zhang2020robust,lutjens2020certified,kumar2022policy,wu2022crop,mu2023certified,yang2024certifiably,sun2024breaking,mu2024reward,pedley2025pruning} usually report computational costs only under fixed settings, with limited analysis of how certification cost grows with state and action dimensions, network size, decision horizon, or the number of agents. Since different methods incur increasing costs from repeated sampling~\cite{kumar2022policy,wu2022crop,mu2023certified,mu2024reward,sun2024breaking}, bound propagation~\cite{zhang2020robust,lutjens2020certified,yang2024certifiably}, trajectory search~\cite{wu2022crop,mu2023certified}, or expanding joint action spaces~\cite{mu2023certified,bukharin2023robust,sun2023certifiably}, their practicality in large-scale DRL systems remains unclear.

\section{Works out of the Scope}
\label{sec:out_scope}
Although this survey focuses on certified robustness for DRL under bounded external perturbations, several neighboring lines of research, such as robust MDPs~\cite{mannor2012lightning,nilim2005robust,shi2024distributionally}, and two-player Markov game-based robust DRL~\cite{guo2023patrol,liu2024rethinking} also provide theoretical guarantees related to robustness for DRL models. We discuss these works here to further clarify the scope and boundaries of this survey. In a nutshell, these studies fall outside our scope due to their uncertainty sources, problem formulations, guarantee targets, or methodological assumptions differing from those considered in this survey. Specifically, robust MDP methods~\cite{mannor2012lightning,nilim2005robust,shi2024distributionally} model uncertainty in the transition dynamics, reward function, or other environment parameters through robust MDPs, rather than considering external perturbations acting on an otherwise fixed environment, like the works providing certified robustness for DRL do; game-based DRL methods~\cite{guo2023patrol,liu2024rethinking} formulate robustness as a two-player Markov game in which an explicit strategic adversary is introduced, whereas the works discussed in Sec.~\ref{sec:taxonomy} focus on active defense by proactively accounting for bounded but potentially unforeseen perturbations without assuming an explicit adversarial agent; finally, formal verification~\cite{corsi2020formal,bacci2020probabilistic} assesses whether an already obtained policy or closed-loop system satisfies predefined safety or behavioral properties, whereas certified robustness methods improve and certify the ability to withstand a prescribed class of perturbations. 

\begin{figure}[!tb]
\centering
\Description{DRO}\includegraphics[width=0.7\textwidth]{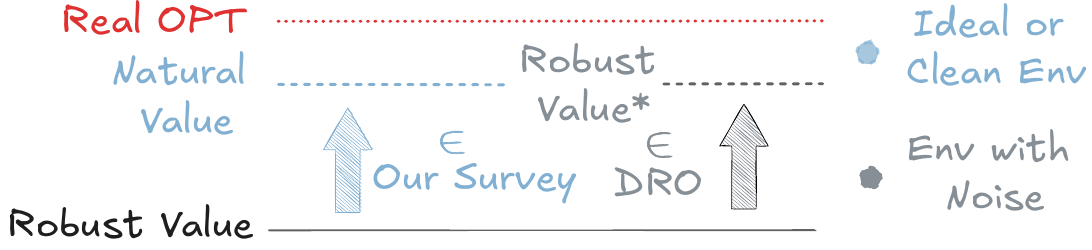}
\caption{Different robustness objectives compared to distributionally robust optimization (DRO) (Note that the value under the clean environment and the optimal robust value are not directly comparable).}
\label{fig:dro}
\end{figure}

\paragraph{Robust MDPs}
Robust MDPs~\cite{wang2024sample,wang2024reliable,mannor2012lightning} model uncertainty in the environment by assuming that components such as the transition dynamics or reward function belong to prescribed uncertainty sets, and seek a policy that performs well on the uncertainty sets. These studies differ from the works surveyed here in two main respects: the problem setting and the comparison target. First, robust MDPs treat the underlying environment model as uncertain. That is, the components of the MDP, such as the transition dynamics or reward function, may be unknown~\cite{mannor2012lightning,nilim2005robust}, estimated from limited offline data~\cite{wang2024sample}, or differ between the training and deployment environments due to model mismatch, system noise, or sim-to-real shifts~\cite{shi2024sample}. In contrast, the papers we surveyed assume a fixed and well-specified MDP and study external perturbations, such as adversarial observation attacks~\cite{zhang2020robust} or noise~\cite{lutjens2020certified}, that affect the information received by the agent. A prominent direction further formulates the problem as a distributionally robust MDP, where the probability distribution governing the uncertain environment model belongs to a prescribed ambiguity set, and Distributionally Robust Optimization (DRO) is used to derive robust policies and corresponding theoretical guarantees~\cite{yang2022toward,zhou2021finite,clavier2024near,kallus2022doubly,nilim2005robust,shi2024distributionally,shi2023curious,yuan2023robust}. Second, as shown in Fig.~\ref{fig:dro}, the comparison target also differs: robust MDPs typically bound the gap between the learned robust solution and the optimal robust solution under environment uncertainty, whereas the certificates considered in our survey characterize changes in policy behavior or performance relative to those achieved in a clean and fixed environment.

\begin{figure}[!tb]
\centering
\Description{Different focuses of our survey}\includegraphics[width=0.7\textwidth]{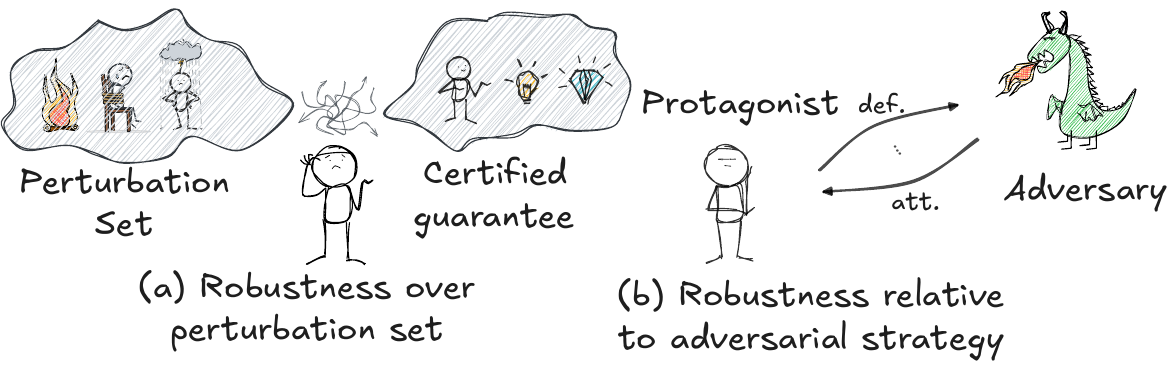}
\caption{Different focuses of our survey (a) and two-player Markov games (b).}
\label{fig:game}
\end{figure}

\paragraph{Robustness via Two-Player Markov Games}
Two-player Markov game-based DRL formulates sequential decision-making as a game between two players whose actions jointly determine state transitions and rewards~\cite{littman1994markov,tessler2019action,guo2023patrol,liu2024rethinking}. 
To improve the robustness of the policy, one player acts as an adversary that seeks to disrupt the other player's decisions or degrade its performance~\cite{tessler2019action,guo2023patrol,liu2024rethinking}. Two-player Markov game-based DRL methods differ from the surveyed certified robustness methods in how robustness is formulated. As shown in Fig.~\ref{fig:game}, the former model the adversary as an explicit player and characterize robustness relative to the adversary's strategy, whereas the latter formulate robustness directly over a prescribed perturbation set. Specifically, studies of two-player game-based DRL~\cite{li2022policy,mcmahan2003planning,tessler2019action,guo2023patrol,liu2024rethinking,nika2024corruption,nika2024defending} generally involve an adversarial player in two forms: an artificial adversarial player introduced into an original single-agent problem, or an adversarial role taken by one of the nominal agents already present in an explicit two-agent problem.
First, for a single-agent setting, to improve the agent's robustness against noise, researchers model the noise as an adversary and assume that the adversary will apply the strongest attacks~\cite{li2022policy,mcmahan2003planning,tessler2019action,yuan2023robust}. For instance, if the agent's weight suddenly increases due to environmental noise, this can be explained as an adversary applying a force in the opposite direction~\cite{bacsar2008h}.
Second, in an explicit two-player DRL setting, one player seeks to maximize the task return, whereas the adversarial player seeks to minimize it~\cite{guo2023patrol,liu2024rethinking,nika2024corruption,nika2024defending,zhang2021multi}, such as playing chess~\cite{littman1994markov} and robotic competition~\cite{al2018continuous}. Thus, two-player Markov game-based DRL defines robustness relative to an adversarial player's strategy, whereas certified robustness defines it over a prescribed perturbation set.

\begin{figure}[!tb]
\centering
\Description{Different focuses of our survey}\includegraphics[width=0.8\textwidth]{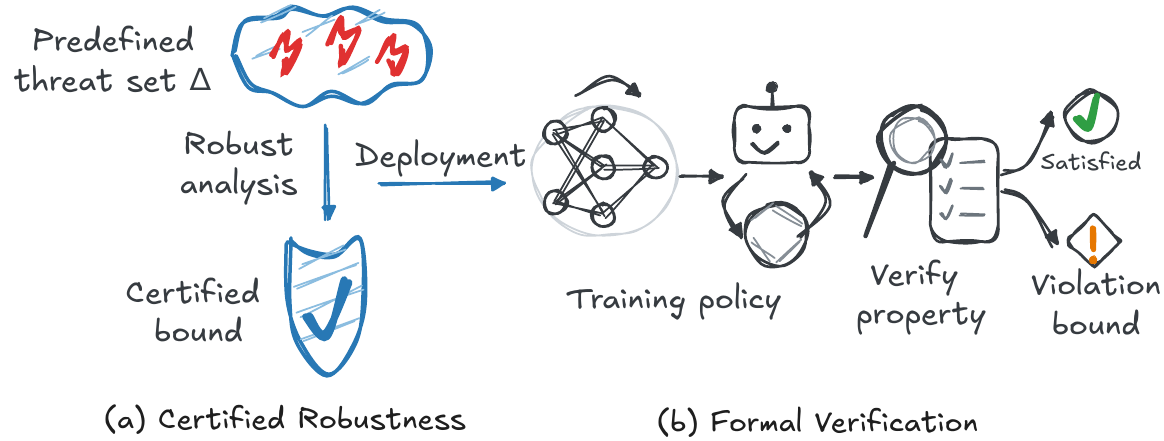}
\caption{Conceptual comparison between certified robustness and formal verification.}
\label{fig:formal-verify}
\end{figure}

\paragraph{Formal Verification}
\label{sec:formal_verification}
Formal verification is another closely related area that provides mathematically rigorous guarantees for DRL policies. As illustrated in Fig.~\ref{fig:formal-verify}, formal verification generally provides post-training verification of a trained policy or closed-loop system against predefined properties~\cite{corsi2020formal,bacci2020probabilistic}, whereas certified robustness derives explicit quantitative robustness bounds against predefined perturbation sets before policy deployment~\cite{zhang2020robust,wu2022crop}. Specifically, formal verification is commonly applied after policy training to determine whether an already obtained policy or its resulting closed-loop system satisfies predefined safety or behavioral properties~\cite{corsi2020formal,bacci2020probabilistic}. For example, Corsi et al.~\cite{corsi2020formal} analyze trained DRL policies and quantify violations of predefined safety properties, while Bacci and Parker~\cite{bacci2020probabilistic} construct formal abstractions of trained controllers to bound the probability of safe operation over a finite time horizon.

\paragraph{Other Related Guarantees}
Other theoretical guarantees~\cite{banihashem2022admissible,gao2024cooperative,han2024what,huai2020malicious,mcmahan2024optimal,regan2010robust,zhang2021robust,liang2022efficient,li2024towards,nakanishi2025offpolicy,ornia2024bounded,nie2025action,yamabe2026robust} under noise also fall outside the scope of this survey because they either establish only existence or convergence results without explicit bounds on solution quality, or focus on fixed or explicitly modeled adversaries and attacker-oriented analyses rather than defender-oriented robustness guarantees. First, some works~\cite{banihashem2022admissible,gao2024cooperative,han2024what,huai2020malicious,mcmahan2024optimal,regan2010robust,liang2022efficient,li2024towards,nakanishi2024robust,ornia2024bounded} establish the existence of optimal policies or convergence properties, but do not provide explicit bounds on the quality of the resulting solution, which limits their direct practical applicability.
Second, some works~\cite{nie2025action,yamabe2026robust} in adversarial RL focus on policy improvement against a fixed or explicitly modeled adversary, or provide theoretical analyses primarily from the attacker's perspective; however, our survey emphasizes robustness guarantees from the defender's perspective against bounded but potentially unforeseen noise and attacks.

\section{Challenges and Future Research Directions}\label{sec:future}
In this section, based on the preceding analysis in Sec.~\ref{sec:taxonomy}, we summarize the key challenges of certified robustness for DRL and outline promising future research directions corresponding to these challenges. 

\paragraph{Challenge 1: Horizon-Dependent Certification under Step-Wise State Perturbations.}
Existing certificates accumulate degradation from step-wise state perturbations, producing factors of $\sqrt{H}$ in finite-horizon settings and $(1-\gamma)^{-2}$ in infinite-horizon settings~\cite{wu2022crop,sun2024breaking,kumar2022policy,bukharin2023robust}, as summarized in Tabs.~\ref{tab:del_cu_soft} and~\ref{tab:del_cu_soft_up}. These factors grow when $H$ is large or $\gamma$ approaches one, making the certificates increasingly conservative. The central challenge is to characterize the joint effects of step-wise perturbations without accumulating their individual performance degradation.

\paragraph{Future Research Direction 1: } Jointly optimize perturbations across time steps under step-wise budget constraints. We discuss the finite and infinite horizon cases separately.
For finite horizons, the worst-case expected return can be recursively formulated as $\underline{V}_t(s_t)=\inf_{\|\delta_t\|_2\leq\epsilon}\mathbb{E}\left[r_t+\gamma\underline{V}_{t+1}(s_{t+1})\right].$ $\underline{V}_{t+1}$ recursively captures the worst-case effects of subsequent perturbations. By recursively incorporating the worst-case effects of future perturbations into $\underline{V}_{t+1}$, this formulation avoids aggregating step-wise perturbation budgets, thereby eliminating the resulting $\sqrt{H}$ factor. For infinite horizons, we suggest representing perturbations across all time steps by a shared function $\delta$~\cite{zhang2020robust} and approximating it using a finite basis expansion~\cite{zoppoli2020neural}, $\delta(s)\approx\sum_{i=1}^{N_{\mathrm{basis}}} \boldsymbol{\omega}_i\phi_i(s)$. This reduces the optimization of infinitely many perturbations to that of finitely many coefficients. Evaluating the resulting return through the Bellman fixed-point equation could directly capture the long-term effects of perturbations, potentially mitigating the $(1-\gamma)^{-2}$ dependence arising from accumulated state distribution discrepancies.

\paragraph{Challenge 2: Limited Exploration of Joint Privacy and Certified Robustness Guarantees in Online DRL.}
As summarized in Tab.~\ref{tab:approach_comparison_perpaper}, Liu et al.~\cite{liu2025multilevel} provide both differential privacy and certified robustness against poisoning attacks, but only for offline DRL with a fixed dataset, leaving online DRL unexplored. In online DRL, continuously changing policies and interaction data make guarantees based on fixed-dataset neighboring relations difficult to apply directly.

\paragraph{Future Research Direction 2:} Jointly guarantee robustness and privacy in online DRL via DP. Inspired by episodic learning~\cite{chen2023regret}, each episode could serve as the basic unit of certification and privacy protection, with two interaction histories defined as neighboring if their inputs differ in a single episode. Following the adaptive composition of R\'enyi differential privacy (RDP)~\cite{mironov2017renyi}, the cumulative privacy loss could be incrementally bounded after each episode as $\epsilon^{(1:t)}_{\mathrm{RDP}}(\alpha) \leq\epsilon^{(1:t-1)}_{\mathrm{RDP}}(\alpha) +\epsilon^{(t)}_{\mathrm{RDP}}(\alpha)$. Based on $\epsilon_{\mathrm{RDP}}^{(1:t)}(\alpha)$, both robustness~\cite{liu2025multilevel} and privacy guarantees could be incrementally updated alongside the policy by injecting calibrated Gaussian noise into clipped gradients.

\paragraph{Challenge 3: Computational Cost of Certificate Updates.}
As summarized in Tab.~\ref{tab:complexity_comparison}, existing certificates usually incur substantial computational overhead and are tied to a fixed policy, dataset, or learned environment model~\cite{mu2024reward,liu2025multilevel,yang2024certifiably}. Changes in deployment conditions may therefore require policy retraining or re-certification, making efficient certificate updates without repeating these procedures a key challenge.

\paragraph{Future Research Direction 3:}
Theoretically characterize how incremental changes in training data affect existing robustness certificates. A natural starting point is a linear Q-function, $Q_\theta(s,a)=\phi(s,a)^\top\theta$, as its parameters $\theta$ can be obtained in closed form under a least-squares formulation~\cite{lagoudakis2003least}. Therefore, we can analytically derive the parameter change $\Delta\theta$ induced by newly arriving data and express the resulting change in the action gap between the originally selected action $a^*$ and a competing action $a$ as $(\phi(s,a^*)-\phi(s,a))^\top\Delta\theta$. By bounding the resulting changes in action gaps and perturbation sensitivity, existing robustness certificates could be incrementally updated without full policy retraining or re-certification from scratch.

\paragraph{Challenge 4: Limited Scalability for Large-Scale DRL Policies.}
As summarized in Tab.~\ref{tab:complexity_comparison}, repeated sampling, bound propagation, and adversarial optimization introduce certification costs that increase with policy-network size, action-space size, or agent number~\cite{kumar2022policy,wu2022crop,zhang2020robust,sun2023certifiably,bukharin2023robust}. Moreover, accumulated relaxation errors may produce loose or vacuous certificates~\cite{yang2024certifiably}. Reducing these costs without sacrificing certificate tightness therefore remains a key challenge.

\paragraph{Future Research Direction 4:}
Partition large policy networks into independently certifiable modules connected by certified interface bounds~\cite{chen2022deepsplit,ivanov2021compositional,wu2024verified}. Inspired by Fischer et al.~\cite{fischer2022shared}, temporal correlations between consecutive states could be exploited to reuse certificates across decision steps. For a fixed deterministic policy $\pi$, let $\mathcal{Z}_\ell(s_{t+1},\epsilon)$ denote an over-approximation of the perturbed features at layer $\ell$ and $\mathcal{T}_\ell(a_t)$ a previously certified feature region guaranteeing action $a_t$. If $\mathcal{Z}_\ell(s_{t+1},\epsilon)\subseteq \mathcal{T}_\ell(a_t)$, the existing certificate remains valid at $s_{t+1}$, requiring bound propagation only up to layer $\ell$.

\paragraph{Challenge 5: Limited Certification for Sparse Mixture-of-Experts (MoE) Systems under Heterogeneous Threats.}
As summarized in Sec.~\ref{sec:cross_paper_comparison}, existing methods primarily certify a single policy model against a single threat. However, real-world DRL systems may combine multiple models, usually implemented through sparse MoE architectures comprising a router and multiple expert models~\cite{huang2024mentor,yao2025mixture}. To certify the robustness of the sparse MoE system, the router and individual expert models may each be certified under different perturbation sets, whereas the robustness of the entire sparse MoE system must account for attacks on both the router and the expert models. Without jointly modeling these heterogeneous perturbations and the routing mechanism, certificates for individual models cannot be combined into a robustness guarantee for the entire sparse MoE system.

\paragraph{Future Research Direction 5:} 
Jointly certify the router and experts by optimizing their combined worst-case effects~\cite{qian2019robust}. For a sparse MoE policy aggregating expert outputs through a weighted sum, let $\mathcal{R}(s)$ contain all admissible routing weight vectors and $B_i(s)$ bound the output deviation of each potentially activated expert $i$ under its own perturbation set. By the triangle inequality, the overall output deviation can be bounded as $ \|\widetilde{F}_{\mathrm{MoE}}(s)-F_{\mathrm{MoE}}(s)\|_2 \leq \sup_{\mathbf{w}\in\mathcal{R}(s)} \left[D_r(s,\mathbf{w})+\sum_i w_i B_i(s)\right], $ where $D_r(s,\mathbf{w})$ denotes the output deviation caused solely by routing changes and $w_i$ denotes the nonnegative routing weight of expert $i$, with zero weights assigned to inactive experts. This bound provides a system-level robustness certificate by limiting the worst-case deviation of the MoE policy output under joint perturbations to the router and experts.

\section{Conclusion}
This survey systematically reviews certified robustness in DRL. We first establish systematic taxonomies of robustness strategies and certification criteria and conduct a cross-method comparison in terms of methodological differences, scalability, certificate tightness, and real-world applications, including applicability, key assumptions, and deployment limitations. We then summarize commonly used evaluation metrics, experimental environments, and DRL baseline models and discuss the limitations of current experimental setups. We further clarify the scope boundaries of this survey by distinguishing certified robustness from neighboring research areas. Finally, we identify five major challenges concerning the theoretical limitations of existing certificates, practical barriers to policy deployment, and insufficient exploration of emerging certification scenarios, and outline five corresponding future research directions, each with a concrete starting point.
\printbibliography
\end{document}